\pdfoutput=1
\documentclass{fairmeta}
\usepackage{lmodern}
\usepackage{amssymb}
\makeatletter
\renewcommand{\title}[1]{\newcommand{\titlelist}{{\LARGE\sffamily\bfseries #1}}}
\makeatother
\makeatletter
\renewcommand\paragraph{\@startsection{paragraph}{4}{\z@}%
  {1.5ex \@plus .5ex \@minus .2ex}{-1em}{\normalfont\normalsize\bfseries}}
\makeatother

\title{Brain Perception Decoder: Reconstructing Long-Form Videos, Sounds and Language from fMRI}

\author[1,*]{Marlène Careil}
\author[1,2,*]{Joséphine Raugel}
\author[1]{Hubert Banville}
\author[1]{Simon Dahan}
\author[1]{Stéphane d'Ascoli}
\author[1]{Julien Gadonneix}
\author[1]{Shubh Khanna}
\author[1,3]{Jarod Lévy}
\author[1]{Jérémy Rapin}
\author[1]{Elisa Cascardi}
\author[2]{Valentin Wyart}
\author[1]{Yohann Benchetrit}
\author[1]{Jean-Rémi King}

\affiliation[1]{Brain \& AI team, Meta FAIR}
\affiliation[2]{Laboratoire de Neurosciences Cognitives et Computationnelles (Inserm U960), École Normale Supérieure, Université PSL}
\affiliation[3]{MIND, Inria, CEA, Université Paris-Saclay}
\contribution[*]{Equal contribution}

\abstract{

How the brain encodes the flow of sensory information through high-dimensional patterns of neural activity remains largely undeciphered. Here, we introduce Brain Perception Decoder, a multimodal architecture that reconstructs continuous videos, sounds and language from up to 30\,s of functional magnetic resonance imaging (fMRI) recorded while participants watch full-length movies. Although imperfect at the level of pixels, waveforms or words, our model often reconstructs the gist of movie scenes for individual participants. It outperforms existing decoders on almost all metrics and enables the automatic discovery of decodable features, such as the number of people on screen, the gender of voices and the topics of dialogue. Although visual, auditory and language representations are best decoded from their expected brain areas, this information is distributed over time and carried by both fine-grained, participant-specific patterns and large-scale patterns that are partly shared across participants. These findings establish generative decoding as a way to decipher what the brain represents of natural scenes, and how this information is organized in neural activity.
}

\metadata[Demo]{\url{https://aidemos.atmeta.com/brain-perception-decoder}}

\begin{document}

\maketitle

\begin{figure}[!b]
\centering
\includegraphics[width=\linewidth,trim=0 4.2 0 4.6,clip]{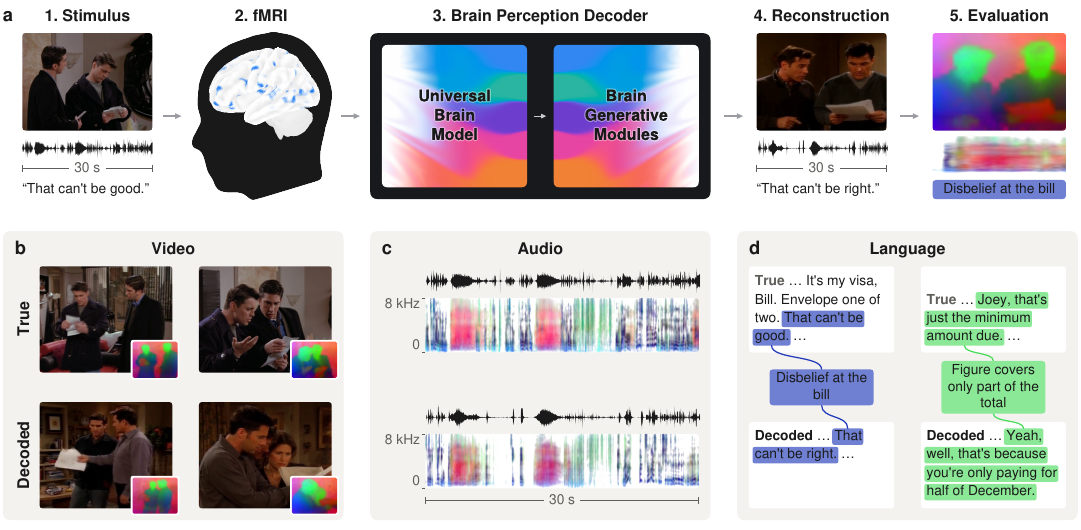}%
\caption{\textbf{Approach. a}. We fine-tune Universal Brain Model to predict, from 30\,s of fMRI, latents that generative modules can render as plausible videos, sounds and language. Reconstructions are compared with the stimulus in the latent spaces of signal processing (e.g. mel spectrogram) or pretrained networks (e.g.\ DINOv3~\citep{simeoni2025dinov3}, PE-A-Frame~\citep{vyas2025pushing}) and through the concepts they share with it. \textbf{b--d}. Example of true and generated stimuli.}
\label{fig:method}
\end{figure}

\section{Introduction}

\paragraph{Perception in natural contexts.} To make sense of a continuously changing environment, the brain must integrate its multiple sensory streams into a coherent neural representation. Controlled experiments have already isolated cortical representations of faces~\citep{kanwisher1997fusiform}, voices~\citep{belin2000voice}, written words~\citep{cohen2000visual} and sentences~\citep{pallier2011cortical} using brief, isolated stimuli. In natural contexts, however, these features intertwine and unfold over long time periods~\citep{hasson2008hierarchy,lerner2011topographic,caucheteux2023evidence,raugel2025scaling}, and evoke responses largely distributed across the cortex~\citep{huth2016natural,raugel2025disentangling}. This dynamic and distributed coding poses a major challenge to understanding what information the brain extracts from continuous, multimodal scenes and how it is encoded.

\paragraph{Decoding distributed representations.} Neural decoding is designed to address this challenge. Unlike \emph{encoding} models, which are optimized to predict each neuron, sensor or voxel separately~\citep{naselaris2011encoding,dascoli2025tribe,dascoli2026tribe,moussa2026rabbit}, multivariate \emph{decoding} combines neurons, voxels and time samples to efficiently uncover distributed representations~\citep{haxby2001distributed,kamitani2005decoding,norman2006beyond}. Still, most decoders either predict pretrained embeddings or retrieve the most likely stimuli from a predefined set~\citep{defossez2023decoding,dahan2025sim,caris2026noema}. In both cases, their outputs are difficult to interpret, as they do not easily reveal which features of the stimulus are represented in brain activity.

\paragraph{Generative decoding.} By contrast, \emph{generative} decoders render neural representations back into images, sounds or words that can thus be directly compared with the original stimulus. Using increasingly complex reconstruction priors, neural decoders have begun to generate plausible images~\citep{miyawaki2008visual,naselaris2009bayesian,shen2019deep,ozcelik2023brain,takagi2023high,banville2025scaling,scotti2024mindeye,scotti2024mindeye2,careil2025dynadiff}, short video clips~\citep{nishimoto2011reconstructing,wen2018neural,wang2022reconstructing,le2022brain2pix,chen2023mindvideo,gong2024neuroclips,fosco2024brainnetflix,lu2024mindanimator,yeung2025brainnrds,wang2025neurons,wei2026cineneuron,yang2026semvideo,gao2026cinebrain,xia2024umbrae,dahan2025sim}, short sound and music excerpts~\citep{pasley2012reconstructing,santoro2017reconstructing,akbari2019towards,bellier2023music,denk2023brain2music,park2025natural,ciferri2025music,ciferri2026maas} and meaningful sentences~\citep{tang2023semantic,xi2023unicorn,zhao2024mapguide,chen2024bpgpt,ye2025generative,tang2025semantic,lu2025cogreader,yin2026predft,horikawa2025mind}. Yet these approaches each target a single modality and, with the exception of language decoders~\citep{tang2023semantic,caris2026noema}, remain limited to brief stimuli.

\paragraph{Open challenges.}
Three main questions thus remain open. First, which attributes of a continuous, multimodal scene can be recovered from functional magnetic resonance imaging (fMRI)? Second, in what format are they represented in the brain, in terms of dimensionality, spatial scale and individual specificity? Third, can the concepts carried by neural activity be discovered automatically, without categories predefined by experimenters?

\paragraph{Approach.} Here, we introduce `Brain Perception Decoder', a nonlinear, generative and multimodal model that reconstructs videos, sounds and language from 30\,s of whole-cortex fMRI (Fig.~\ref{fig:method}a). Building on Universal Brain Model~\citep{banville2026universal}, we train this model on the Courtois NeuroMod dataset~\citep{boyle2023cneuromod}, in which four participants watched episodes of \emph{Friends} and four films (263\,h of fMRI in total). For each TR (repetition time, 1.49\,s), the decoder predicts the latent representations of the videos, sounds and language presented to the participants (V-JEPA~2.1~\citep{murlabadia2026vjepa21} and CLIP~\citep{radford2021learning} for video, CLAP~\citep{wu2023clap} for sound, Muse Glimmer 30B~\citep{muse_glimmer30B} for language), and conditions generative models to render them back into videos, sounds and language (Extended Data Fig.~\ref{fig:architecture}; Methods). We test this approach in two settings: \emph{in distribution}, where whole runs of 10--12\,min are held out of training but contain characters and scenes similar to those of the training set; and on \emph{held-out films}, where an entire film is excluded from training. Finally, we evaluate decoding in three main ways: (1) through latent retrieval, (2) through the (latent) similarities of the true and generated stimuli and (3) through `AI judges'~\citep{zheng2023judging,chen2024mllm} -- a feature-discovery method designed to make explicit the elements shared by the true and decoded stimuli.

\section{Results}

\subsection{Brain activity patterns are distributed across brain areas, time and modalities}

\label{sec:decoding}

\begin{figure}[!t]
\centering
\includegraphics[width=0.93\linewidth]{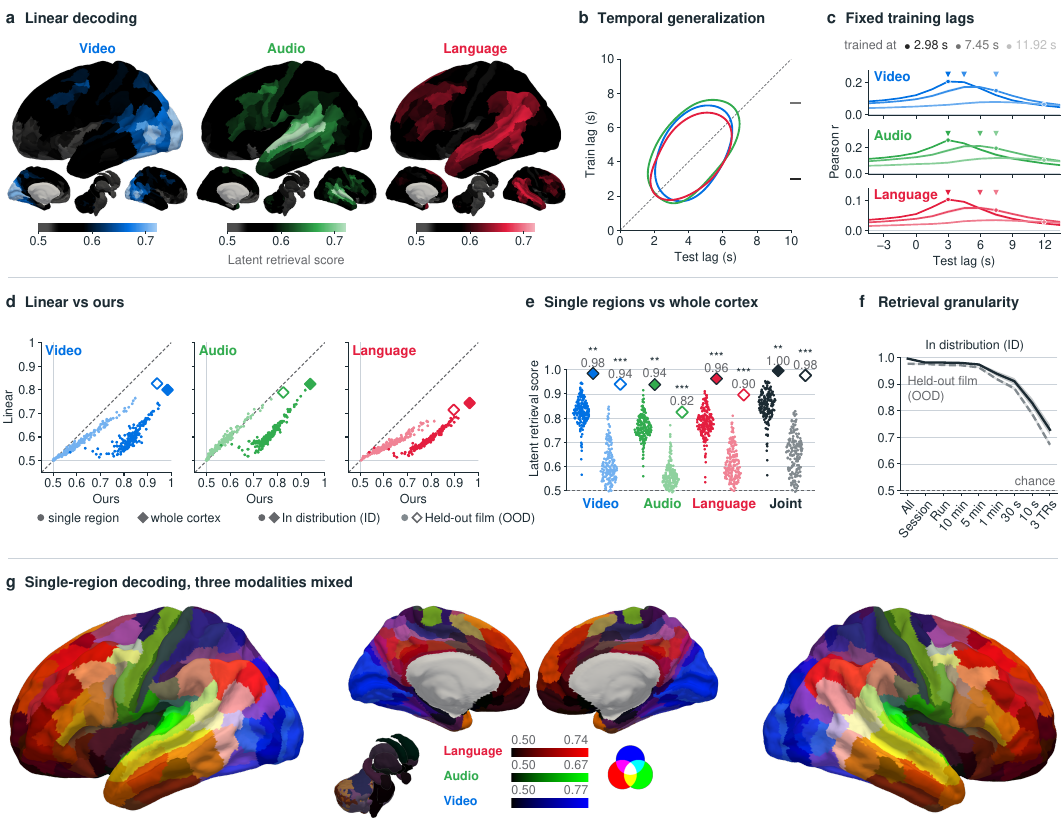}
\caption{\textbf{Decoding is nonlinear and distributed in space and time.}
Latent retrieval scores (0.5, chance), mean over the four participants, each decoded alone, on unseen runs of the training series and films (in distribution, ID) or on a held-out film (OOD; \emph{The Wolf of Wall Street}).
\textbf{a}, Linear (ridge) decoding from each brain region, on the held-out film (insets,
medial view, right hemisphere and subcortex).
\textbf{b}, Temporal generalization on the held-out film: whole-cortex linear decoders
trained at one lag after each TR and tested at every lag; contours, Pearson $r$ between decoded and true latents above 80\% of its diagonal maximum; ticks, training lags of c.
\textbf{c}, Decoders trained at three lags, tested at every lag (Pearson $r$); arrows, each curve's peak test lag.
\textbf{d}, Linear decoders against our model, for each cortical region and for the
whole cortex.
\textbf{e}, Our model trained on single cortical regions or on the whole cortex (value
above), for each modality and for the three latents retrieved jointly. Stars, whole
cortex above every region (all but one for audio in distribution; linear mixed models,
Holm-corrected; *$p<.05$, **$p<.01$, ***$p<.001$).
\textbf{f}, Joint retrieval by the whole-cortex model among candidate TRs ever closer in
time, from all test TRs to the previous, current and next TRs.
\textbf{g}, Single-region scores of our model on the held-out film, modalities as colour channels (red, language; green, audio; blue, video).
Error bars and bands, $\pm$ s.e.m.\ over participants.}
\label{fig:brainmaps}
\end{figure}

\paragraph{Spatial distribution.}
To investigate \emph{where} each modality can be decoded from fMRI, we first fit, for each
participant, a linear decoder (Appendix~\ref{app:space_time}) for each of the
180 bilateral regions of the HCP-MMP1.0 atlas~\citep{glasser2016multi} and for
subcortical structures, and test it on the held-out film (Fig.~\ref{fig:brainmaps}a). As expected, videos, sounds and language are best decoded from the visual cortices (V4,
V3 and V2: $0.764 \pm 0.010$, $0.754 \pm 0.010$ and $0.741 \pm 0.012$; mean $\pm$
s.e.m.\ over participants, $n=4$), the auditory cortices (A4, the parabelt and
A5: $0.761 \pm 0.004$, $0.735 \pm 0.007$ and $0.725 \pm 0.009$), and the language network (STSdp, PGi and TPOJ1: $0.667 \pm 0.011$, $0.667 \pm 0.005$ and $0.665 \pm 0.001$), respectively.
Among subcortical structures, the cerebellum is the most informative for all three
modalities (video, V: 0.61; audio, A: 0.62; language, L: 0.61). These results confirm that watching natural movies can be used to recover the well-characterized brain bases of vision, audition and language.

\paragraph{Temporal distribution.}
To evaluate the temporal evolution of the fMRI patterns, we adapt the temporal generalization analysis to fMRI~\citep{king2014characterizing}, by training a whole-cortex linear decoder to decode the latent embeddings at each lag between stimulus and fMRI, and testing it at every other lag. The results reveal a diagonal structure, indicative of coding patterns that continuously evolve over time (Fig.~\ref{fig:brainmaps}b,c; Appendix~\ref{app:space_time}).

\paragraph{Nonlinear, whole-cortex decoding performs best.}
Trained on the same regions, Brain Perception Decoder outperforms the corresponding linear decoders in distribution (median gain V: 0.23, A: 0.15, L: 0.20; Fig.~\ref{fig:brainmaps}d) and, more modestly and for video and language only, on the held-out film (V: 0.03, A: $-0.01$, L: 0.04). Mapped region by region, it recovers the spatial organization found with linear decoders, with higher peak scores (best regions on the held-out film, V: 0.84 vs 0.76, A: 0.77 vs 0.76, L: 0.81 vs 0.67) and a broad overlap of the regions that carry video, audio and language (Fig.~\ref{fig:brainmaps}g). Trained on the whole cortex, it outperforms both its linear counterpart (in distribution, V: 0.98 vs 0.80, A: 0.94 vs 0.82, L: 0.96 vs 0.74; held-out film, V: 0.94 vs 0.83, A: 0.82 vs 0.79, L: 0.90 vs 0.71) and every single-region decoder, in each of the four participants, for every modality and in both settings (Fig.~\ref{fig:brainmaps}e; best single regions on the held-out film: V4, $0.844 \pm 0.012$; A4, $0.771 \pm 0.007$; PGi, $0.807 \pm 0.005$; mean $\pm$ s.e.m., $n=4$ participants). This advantage is consistent with information distributed beyond the regions that best encode each modality, although part of it may reflect the averaging of noise over more measurements.

\paragraph{Decoding resolves nearby moments.}
Retrieval remains well above chance when the negative candidates are restricted to nearby moments
(Fig.~\ref{fig:brainmaps}f; Appendix~\ref{app:space_time}): with the three latents retrieved jointly, the whole-cortex model scores 0.996 among all test TRs and 0.98 among those of the same run in distribution (held-out film: 0.98 and 0.97), and still 0.73 (held-out film: 0.67) among the immediately preceding and following TRs. Our model can thus distinguish moments only 1.49\,s apart.

\begin{figure}[tbp]
\centering
\includegraphics[width=0.9\linewidth]{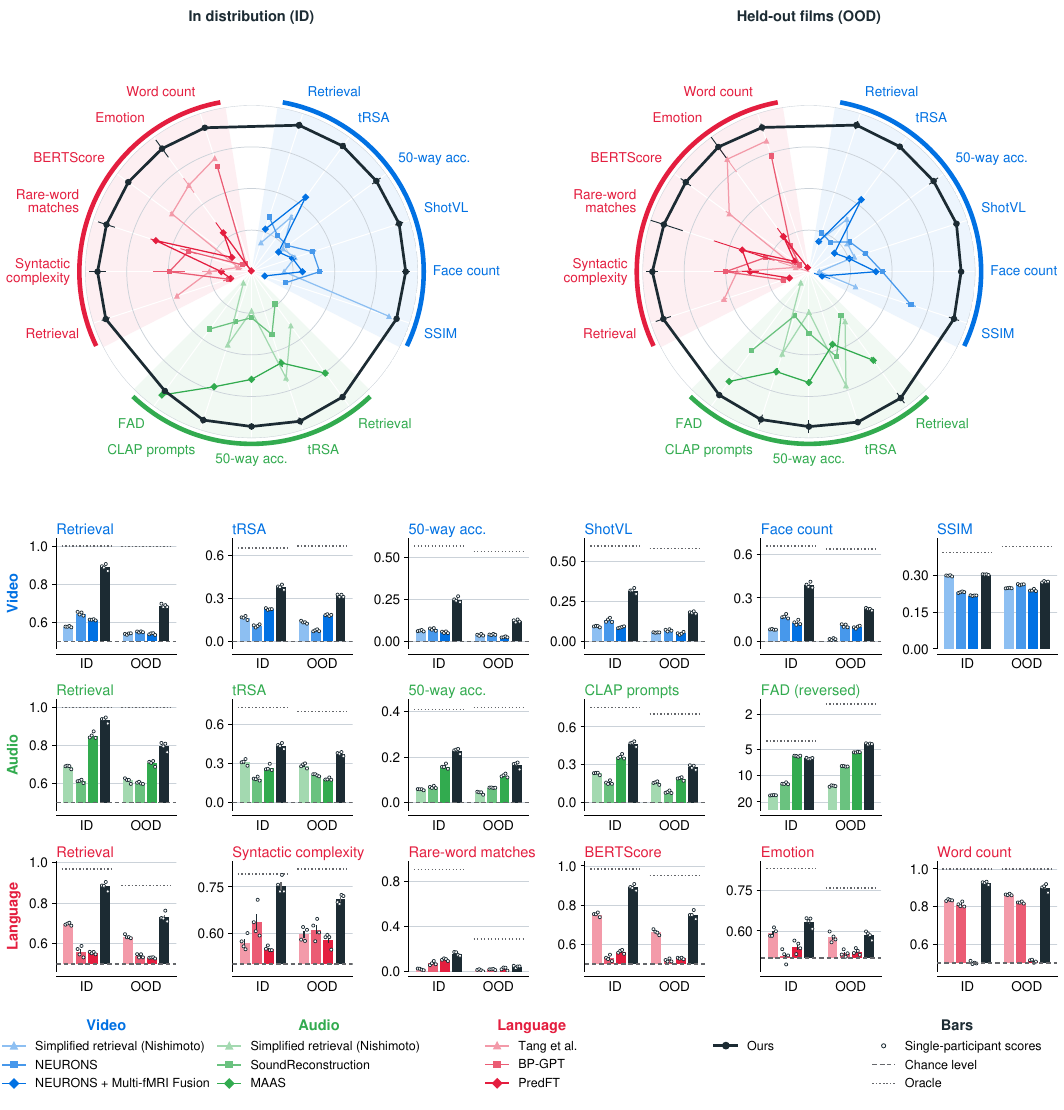}
\caption{\textbf{Long-form reconstruction benchmark.} Top, scores of our 20-TR (29.8\,s)
decoders (black) and of the baselines (shades of each modality's colour) on the same windows, for every
metric, on the four in-distribution splits (left) and the four held-out films
(right). Each radial axis runs from the metric's chance level (SSIM, FAD and rare-word matches have none: 10\% of the methods' range below the worst method) to 10\% of that range above the best method, per group of splits, so the two settings' axes differ in scale; outward is better.
Bottom, the same scores in each metric's units (ID, in distribution; OOD, held-out films): bars, mean $\pm$ s.e.m.\ over
participants ($n=4$), each decoded alone; dots, participants; dashed lines, chance; dotted lines, oracle (true latents passed through our generators).
Baselines: for video, a simplified reconstruction by retrieval adapted from \citet{nishimoto2011reconstructing},
NEURONS~\citep{wang2025neurons} and NEURONS + Multi-fMRI
Fusion~\citep{gong2024neuroclips}. For audio, the same reconstruction by retrieval,
SoundReconstruction~\citep{park2025natural} and MAAS~\citep{ciferri2026maas}. For language, the method of \citeauthor{tang2023semantic}~(\citeyear{tang2023semantic}; each 20-TR window decoded alone, without the context of previous windows), BP-GPT~\citep{chen2024bpgpt} and
PredFT~\citep{yin2026predft}. Ours against each baseline (linear mixed models, Holm-corrected over the modality's baselines): better at
$p<.001$ on every metric and group, except emotion against Tang et al.\ (in distribution, $p=.004$; held-out films, not
significant) and rare-word matches against PredFT (held-out films, $p=.003$); MAAS reaches a lower FAD in
distribution ($p<.001$).}
\label{fig:benchmark}
\end{figure}

\subsection{Brain Perception Decoder outperforms existing models}
\label{sec:reconstruction}

\paragraph{Evaluating generations.}
The above decoding results are based on latent retrieval and are thus difficult to interpret at the single-trial level. We therefore evaluate the stimuli \emph{generated} by Brain Perception Decoder (Extended Data Fig.~\ref{fig:architecture}; Appendix~\ref{sec:methods_generators}). We compare it to several baseline approaches: (i) a simplified reconstruction by retrieval adapted from \citet{nishimoto2011reconstructing}, which renders each TR as the average of the 50 training clips, or soundtracks, whose latents best match the decoded ones;  and (ii) recent state-of-the-art decoders of each modality, retrained on the same data as our model: NEURONS~\citep{wang2025neurons}, alone and combined with the Multi-fMRI Fusion of NeuroClips~\citep{gong2024neuroclips}, for video; SoundReconstruction~\citep{park2025natural} and MAAS~\citep{ciferri2026maas} for audio; and the model of \citet{tang2023semantic}, BP-GPT~\citep{chen2024bpgpt} and PredFT~\citep{yin2026predft} for language. We evaluate all reconstructions at the single-trial level with 17 metrics (Methods): each 20-TR (29.8\,s) window is decoded from one participant's first viewing, without averaging over participants or repetitions.

\paragraph{Brain Perception Decoder outperforms existing decoders.}
In distribution, our reconstructions are significantly better than every baseline on 16 of the 17
metrics (Fig.~\ref{fig:benchmark}); the exception is the Fr\'echet audio distance (FAD), on which the
sounds of MAAS are slightly more realistic. On the modality-shared metric, generation retrieval, our videos,
sounds and language score $0.889 \pm 0.008$, $0.935 \pm 0.007$ and $0.883 \pm 0.010$, against
$0.645 \pm 0.005$, $0.852 \pm 0.008$ and $0.696 \pm 0.003$ for the best baselines (NEURONS, MAAS
and Tang et al., respectively; mean $\pm$ s.e.m., $n=4$ participants). Our model also leads on finer measures. Its videos reach a more than three-fold higher 50-way accuracy than those of NEURONS and better preserve the temporal structure of the scenes (tRSA), its sounds better match the type of sound (speech, music, laughter or silence), and its language better preserves syntactic complexity. Among the video baselines, chaining the clips of NEURONS with the Multi-fMRI Fusion of
NeuroClips doubles its temporal consistency (tRSA, from 0.11 to 0.22 in distribution), yet lowers
its semantic accuracy (generation retrieval, 50-way accuracy) and every other video metric, and its
tRSA remains well below ours (0.38). On the held-out films, generation retrieval drops for every method, ours to
$0.687 \pm 0.004$, $0.796 \pm 0.011$ and $0.731 \pm 0.011$, and that of the best baselines to
$0.549 \pm 0.001$, $0.708 \pm 0.007$ and $0.634 \pm 0.004$. On these films, our model leads on all 17 metrics, including the FAD. The gap between the two settings shows how much the
decoder benefits from knowing the characters, places and voices of the series and films it is tested on, rather than from leaked data. Near-identical footage covers less than 1\% of the in-distribution
test time, and a decoder that has never seen the scanning sessions of the test runs scores almost as
well (Appendices~\ref{app:splits} and~\ref{app:sessionsplit}).

\subsection{Reconstructions keep the gist of scenes}
\label{sec:qualitative}

\begin{figure}[!tbp]
\centering
\includegraphics[width=\linewidth,height=0.80\textheight,keepaspectratio]{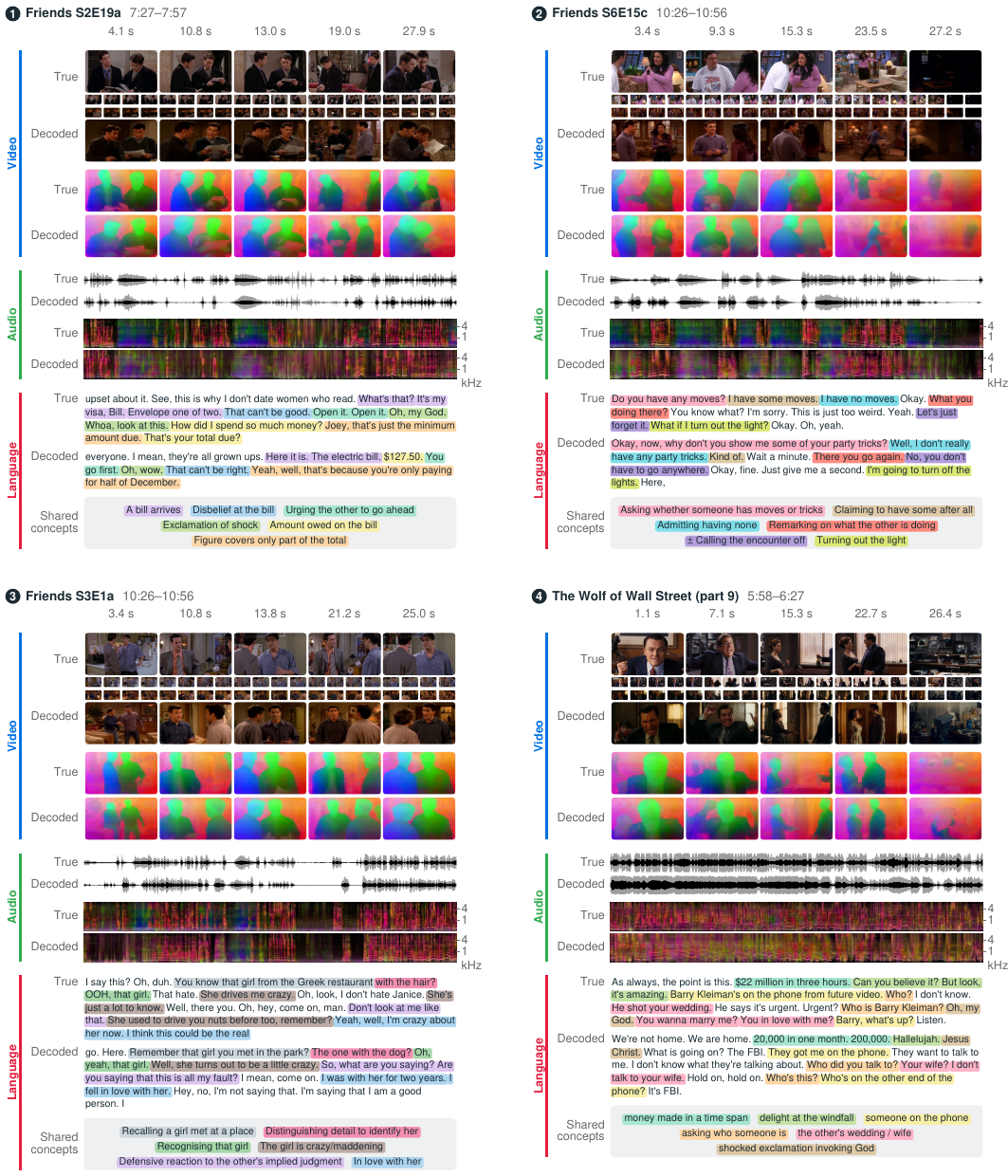}
\caption{\textbf{Reconstructions of video, sound and language.} Four 20-TR (29.8\,s)
in-distribution test windows, decoded from the four participants' averaged brain encodings (group decoding); for each modality, the stimulus (True) above
its reconstruction (Decoded). Video: in each 4-TR (5.96\,s) part of the window, the frame where
the decoded frame best matches the true one in DINOv3~\citep{simeoni2025dinov3} features (times above), one thumbnail per TR (1.49\,s) in between, and DINOv3 patch features as colours
(first three principal components of the true frames' features). Audio: waveform
and mel spectrogram (0--8\,kHz), coloured by the first three principal components of
PE-A-Frame~\citep{vyas2025pushing} features. Language: concepts shared by the heard and decoded language are
highlighted in the same colour and named below each window ($\pm$, opposite stances on the same idea; annotated by a language model for illustration, not tested; Appendix~\ref{sec:methods_concepts}).
Windows manually selected (1 and 4, first split; 2 and 3, second split).}
\label{fig:qualitative}
\end{figure}

\paragraph{Example reconstructions.} Figure~\ref{fig:qualitative} shows the reconstructions of four in-distribution test
windows, decoded from the fMRI of the four participants. The reconstructed videos
reproduce the setting and composition of the scenes, such as two men reading a letter together, two men talking in a living room or a man in a suit giving a speech
in an office, and even a room
going dark when the light is turned off, but not the identity of the characters.
The decoded language rarely recovers the exact words, but it often preserves the topic
and the kind of information exchanged (e.g.\ a bill that cannot be right, a request to
show one's moves before turning off the light, a girl recognized by a distinctive detail who
drives one of the speakers crazy, traders making fast money through phone calls), with different
names and figures. Further examples, including reconstructions of held-out films, are shown in Appendix~\ref{app:examples} and in our online demo (\url{https://aidemos.atmeta.com/brain-perception-decoder}).

\begin{figure}[!tbp]
\centering
\includegraphics[width=\linewidth,height=0.73\textheight,keepaspectratio]{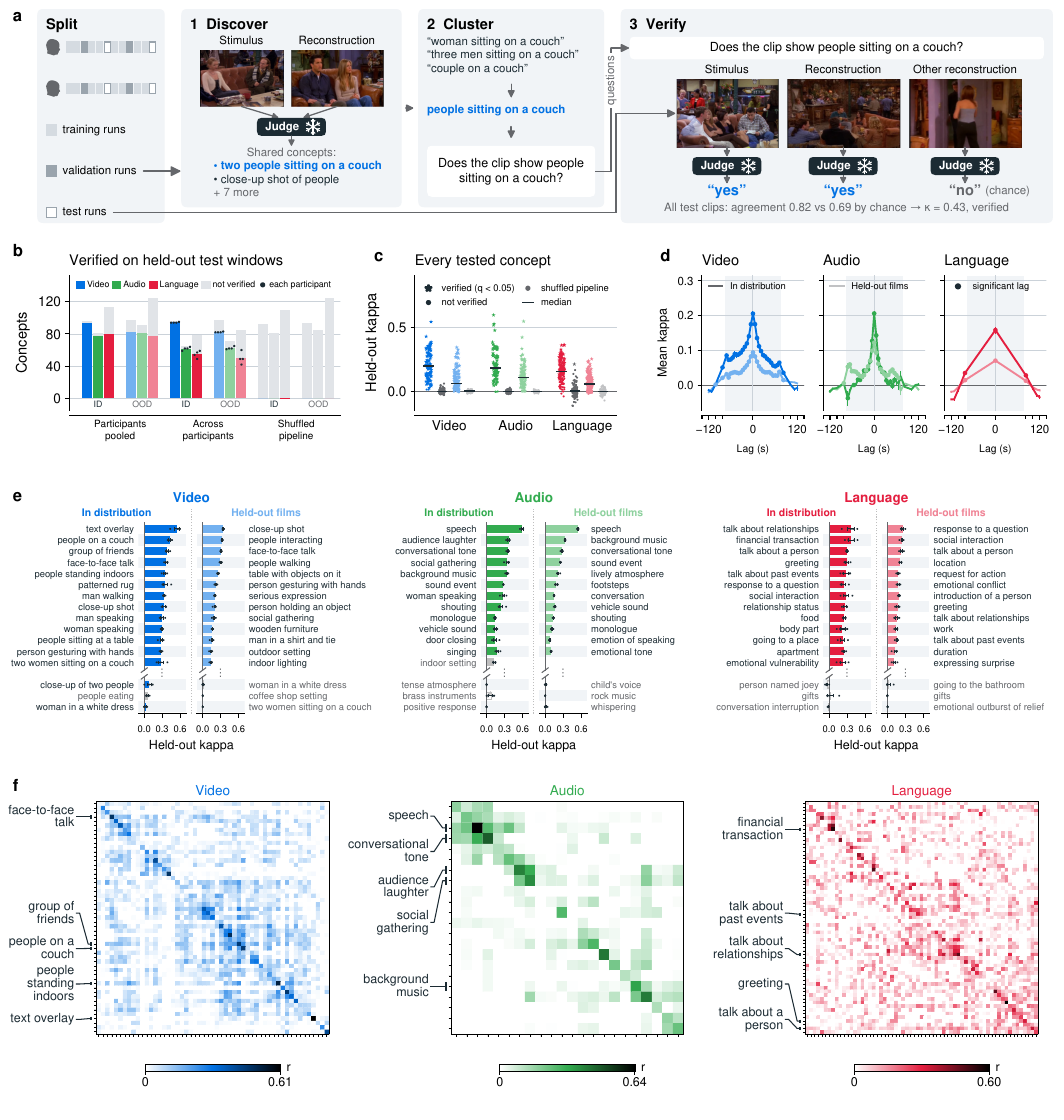}
\caption{\textbf{Shared concepts generalize to held-out windows and films.}
\textbf{a}, Protocol (Appendix~\ref{sec:methods_concepts}): concepts discovered by a multimodal language model on validation windows are verified on test windows when its separate answers for stimulus and reconstruction agree (kappa) beyond
within-chunk window permutations (participants pooled; Benjamini--Hochberg $q<0.05$). Held-out films: the same concepts, from models
trained without the film.
\textbf{b}, Concepts tested (bar height) and verified (coloured), in distribution (ID) and on held-out films (OOD): participants pooled, across participants (discovered on one,
verified on the other three pooled; bars, mean; dots, participants) and shuffled pipeline.
\textbf{c}, Kappa of every tested concept (light, held-out films; grey, shuffled pipeline).
\textbf{d}, Mean kappa between stimulus samples and reconstructions of other 2-s clips of the same 29.8-s window (shaded) or of the same clip in other windows of the chunk (language: windows only); lag axis linear within $\pm$30\,s, logarithmic beyond; dots, significant lags; error bars, $\pm$ s.e.m.\ over participants.
\textbf{e}, Clusters of co-occurring concepts (clustered per column), ranked by the lower 95\% bound of kappa (first 12--13; below the break, last 3): best concept and its kappa; coloured, surviving clusters (reconstruction tracks stimulus beyond the five most co-occurring clusters); grey, non-surviving; hatched, kappa not significant.
\textbf{f}, Correlation between cluster scores on stimuli (rows) and reconstructions (columns), in distribution, group decoding; labelled, the five highest-ranked surviving clusters of each modality in \textbf{e}.}

\label{fig:concepts_judge}
\end{figure}

\paragraph{Concept discovery with AI-as-a-judge.}
While inspecting the reconstructions, we repeatedly noticed surprising similarities with the stimuli, such as a hug, laughter, swimsuits, wind or a room going dark when the light is turned off. Such observations are, however, subjective and prone to selection bias. To systematically identify the aspects of the stimuli that are faithfully decoded, we use multimodal language models as `judges', with Qwen3-VL~\citep{qwen2025qwen3vl} for video and language and Qwen2.5-Omni~\citep{xu2025qwen25omni} to describe the audio clips (Fig.~\ref{fig:concepts_judge}a; Appendix~\ref{sec:methods_concepts}). Specifically, we proceed in three steps. First, on validation windows held out of training, the judge sees a stimulus and its reconstruction side by side and describes what they have in common (e.g.\ ``two people hugging''). Second, we cluster the descriptions that mean the same thing across windows (``a hug'', ``two people embracing'') into one `concept', turn each concept into a yes/no question (``Does the clip show people hugging?'') and freeze this list. Third, on the test windows, the judge answers each question separately for the stimulus and for the reconstruction, without seeing the other; a concept counts as verified when the two answers match more often than when stimuli and reconstructions are paired at random. Because some concepts tend to appear together (a couch and a living room, for example), a concept could also seem decoded only because a related one is. We therefore group the concepts that co-occur in the stimuli into clusters and check that each cluster's presence in the reconstructions still tracks its presence in the stimuli once the five clusters it most often appears with are accounted for (partial correlation; Appendix~\ref{sec:methods_concepts}).

\paragraph{Shared concepts across modalities.}
With the four participants pooled, 94 of the 96 video concepts tested (those present in, and absent from, at least five test clips; Appendix~\ref{sec:methods_concepts}) are verified on the verification windows, which come from test runs never used for discovery or training. Similarly, 77 of 81 audio concepts and 80 of 113 language concepts
are verified in distribution. By comparison, when the whole pipeline is run on shuffled pairs, at most one concept per modality is verified (Fig.~\ref{fig:concepts_judge}b,c). The concepts discovered on one
participant tend to be verified on the three others (of those tested, V: 98\%, A: 94\%, L: 69\%),
and most of the same concepts are verified on the four held-out films, decoded by
models trained without them (V: 83/97, A: 81/91, L: 77/125). Language concepts, mostly about
the gist of the dialogue, such as a request for action, a sum of money or an
emotional conflict, are verified less often than video and audio concepts (lower in each of the four participants decoded alone, by 32--64 percentage points; linear mixed models, all $p<.01$, Holm-corrected).

\paragraph{Concepts stability.}
To investigate the temporal specificity of these decoded concepts, we use a lag analysis: for each concept, we compare the judge's answer about a stimulus clip with its answer about a reconstruction of a nearby moment, either another 2-s clip of the same 29.8-s window or the same clip of another window of the same run (language: whole windows only). We then measure their agreement (kappa) as a function of the lag between the two (Fig.~\ref{fig:concepts_judge}d; Appendix~\ref{sec:methods_concepts}). Video concepts describe both the moment (sharp drop of kappa within 10\,s) and the scene (kappa remains above chance for clips up to 26\,s apart). Audio concepts, by contrast, are largely specific to the matched clip. Across windows 60\,s or more apart, agreement falls to chance in all three modalities
(Fig.~\ref{fig:concepts_judge}d). Decoded concepts thus span momentary events and scene-level context, at timescales below a minute.

\paragraph{Concepts specificity.}
Concepts form clusters that co-occur in the
stimuli, such as people sitting on a couch or speech in a conversation, yet most
clusters remain decodable beyond their five most co-occurring clusters (in
distribution, V: 50/53, A: 18/22, L: 40/63; held-out films, V: 37/57, A: 17/26, L: 35/69;
Fig.~\ref{fig:concepts_judge}e,f and Fig.~\ref{fig:concepts_judge_clusters}).
Reconstructions thus capture many distinct concepts, not just a few correlated scene types.

\begin{figure}[!tbp]
\centering
\includegraphics[width=\linewidth]{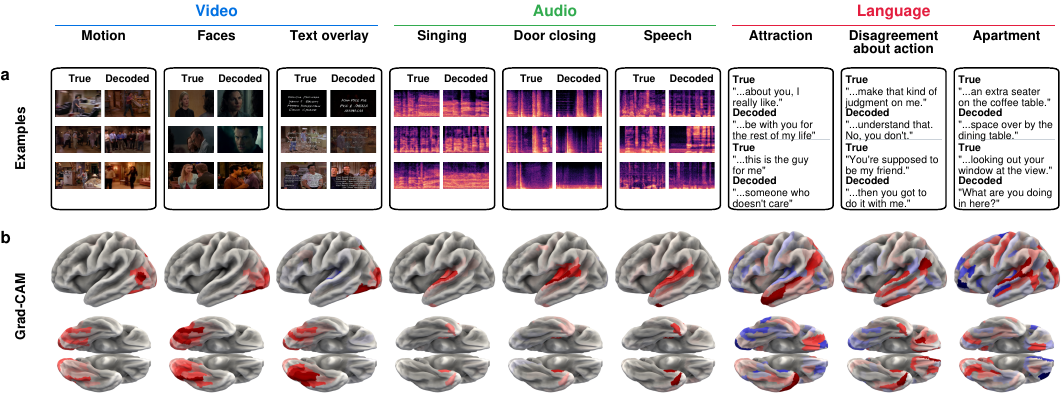}
\caption{\textbf{Identify the locus of each identified `concept'.} \textbf{a}.
Examples of concepts automatically identified and verified by our ai-as-judge methods.
\textbf{b}. Corresponding brain areas associated with each of these identified concepts, using gradient propagation to the brain areas. As expected, motion peaks in the area MT/v5, faces with the fusiform gyri, and words with a left-lateralized areas overlapping the classic visual word form area.  Audio concepts where generally confined to similar regions of the superior temporal lobe. Language concepts appear to be associated with distributed networks across the brain.}
\label{fig:concept_maps}
\end{figure}

\paragraph{Concept maps.} Finally, we sought to identify \emph{where} these automatically-identified concepts may be represented
in the multidimensional fMRI patterns. For each concept, we thus estimate how much
each cortical area contributes to its decoding with Grad-CAM~\citep{selvaraju2017grad}, and contrasting this to cases where the concept was not identified (Fig.~\ref{fig:concept_maps}; Appendix~\ref{app:concept_maps}).
Several well-studied visual concepts were associated with the expected brain regions: faces were associated with the fusiform gyri
bilaterally~\citep{kanwisher1997fusiform}; on-screen text, the left ventral occipito-temporal pathway
typical of the visual word form area~\citep{cohen2000visual}; and motion, most strongly, area
MT/V5~\citep{zeki1991direct}. Similarly, audio concepts such as singing, a door closing and speech relate
to the auditory cortices, although speech remains surprisingly confined to the temporal lobe,
away from the prefrontal and temporo-parietal regions where its meaning is expected~\citep{huth2016natural} --
perhaps because CLAP latents~\citep{wu2023clap} do not capture
semantics ~\citep{liu2023audioldm}. Finally, language concepts, which remain largely unexplored, appear
distributed across the language cortices. Overall, this method demonstrates how generative decoding enable an automatic and intelligible discovery of decodable concepts, while still identifying the anatomical origins of the corresponding multivariate brain patterns.

\subsection{Characterizing the format of brain activity patterns}
\label{sec:ablations}

\begin{figure}[!t]
\centering
\includegraphics[width=0.92\linewidth]{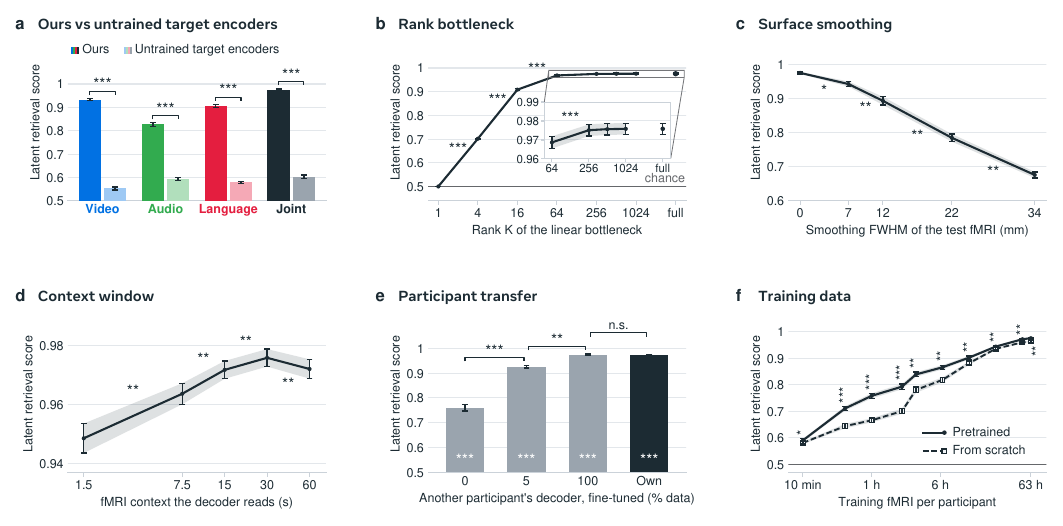}
\caption{\textbf{Decoding relies on fine-grained, slowly unfolding, partly individual patterns.}
\textbf{a--f}, Latent retrieval score of a held-out film (%
for in distribution, see Fig.~\ref{fig:ablations_supp});
\textbf{b--f}, the three modalities retrieved jointly. Chance, 0.5; mean $\pm$ s.e.m.\ over the four participants, each decoded alone. Stars: linear mixed models, Holm-corrected within each panel (*$p<.05$, **$p<.01$, ***$p<.001$; unmarked or n.s., not significant).
\textbf{a}, Ours against the same decoder trained to predict the latents of untrained,
randomly initialized target encoders (light bars); stars, bracketed pairs.
\textbf{b}, The trained decoder, frozen, read through a rank-$K$ linear bottleneck (adapter) after its temporal transformer; inset, $K = 64$ to full on a finer scale; stars, consecutive levels.
\textbf{c}, Test fMRI smoothed over the cortical surface by Gaussian kernels (FWHM, full
width at half maximum); stars, consecutive kernels.
\textbf{d}, Decoders trained and tested on fMRI windows of 1 to 40~TRs (1.49 to 59.6\,s); stars, consecutive windows.
\textbf{e}, Another participant's decoder, applied as is (0\%) or fine-tuned on 5\% or
100\% of the new participant's data, against the participant's own decoder (Own); stars, bracketed pairs; inside the bars, one-sample $t$-tests against chance.
\textbf{f}, Decoders initialized from Universal Brain Model (Pretrained) or from
random weights (From scratch), trained on 10\,min to 63\,h of fMRI per participant; stars, between the two curves.}

\label{fig:ablations}
\end{figure}

The analyses above identify \emph{what} can be decoded from fMRI. We now characterize the \emph{properties} of the brain activity patterns that carry this information. Can they be read out from a few dimensions, or do they require many? Are they fine- or coarse-grained over the cortical surface? Over how long do they unfold, and how specific are they to each individual? To address these questions, we perturb Brain Perception Decoder one factor at a time, on a held-out film (Fig.~\ref{fig:ablations}; in distribution, Fig.~\ref{fig:ablations_supp}; Appendix~\ref{app:ablation_methods}).

\paragraph{Controls.} Brain Perception Decoder is highly nonlinear, and could thus avoid requiring an alignment objective to the latent space of a pretrained model like V-JEPA~2.1 or Muse Glimmer 30B. To test this hypothesis, we compare our model with the same decoder trained to predict the latents of untrained, randomly initialized target encoders. This variant remains above chance but is far less accurate
than our decoder (0.553--0.603 on the held-out film and 0.648--0.774 in distribution,
against 0.827--0.976 and 0.938--0.995 for our model; $p<.001$ for every modality and
jointly; Fig.~\ref{fig:ablations}a and Fig.~\ref{fig:ablations_supp}a). The decoder thus exploits the structure of the pretrained representations, and not only low-level stimulus statistics.

\paragraph{Low-dimensional readout.} To estimate how many dimensions suffice to read out these activity patterns, we read the trained decoder through a linear bottleneck of rank $K$ placed after its temporal transformer. Down to $K=64$, decoding remains similar to our top-line model, lower by at most 0.022 on the held-out film (a small but significant loss from 256 to 64 dimensions, $p<.001$; Fig.~\ref{fig:ablations}b, inset)
and by at most 0.009 in distribution (%
Fig.~\ref{fig:ablations_supp}b).
Nearly all the stimulus information the decoder extracts from fMRI thus fits in fewer than 100 dimensions, as reported for image reconstruction~\citep{mayo2024brainbits}.

\paragraph{Surface smoothing.} How fine-grained are these brain activity patterns? To address this question, we apply different amounts of cortical surface smoothing to the test fMRI. Decoding declines steadily with
the width of the smoothing kernel (Fig.~\ref{fig:ablations}c and
Fig.~\ref{fig:ablations_supp}c). Even a 7-mm kernel (full width at half maximum) lowers
joint retrieval in every participant ($p<.05$ on both splits).
With a 12-mm kernel, the decoder keeps only 72--83\%
of its above-chance score on the held-out film and 66--84\% in distribution. With a 34-mm
kernel, joint retrieval falls to 0.676 on the held-out film and 0.689 in distribution. The decoder therefore relies on
fine-grained cortical patterns, which smoothing over even a few millimetres blurs.

\paragraph{Temporal context.} Over how long do these patterns unfold? Lengthening the fMRI window from 1 to 20~TRs (1.49 to
29.8\,s) improves the decoding of every modality on the held-out film (V: 0.892 to
0.933, A: 0.717 to 0.827, L: 0.874 to 0.906, joint: 0.949 to 0.976;
each lengthening up to 20~TRs improves joint decoding, $p<.01$; Fig.~\ref{fig:ablations}d) and in
distribution (V: 0.970 to 0.983, A: 0.878 to 0.938, L: 0.954 to 0.966, joint: 0.989 to 0.995;
Fig.~\ref{fig:ablations_supp}d), audio gaining the most. In distribution, joint retrieval is close to ceiling (0.989 at 1~TR, 0.995 at 20~TRs), yet each lengthening up to 20~TRs still raises it in all four
participants, although only the step from 1 to 5~TRs (1.49 to 7.45\,s) survives correction ($p<.001$).
Audio, the modality furthest from ceiling, keeps improving up to 20~TRs in distribution (0.919 at
5~TRs, 0.938 at 20~TRs). Every modality peaks at 20~TRs, and doubling the window to 40~TRs (59.6\,s)
slightly lowers decoding (by 0.001--0.011 on the held-out film, joint $p<.01$, and
0.001--0.003 in distribution, n.s.).

\paragraph{Transfer to new participants.} How specific are these patterns to each brain? A decoder applied, without fine-tuning, to an unseen
participant stays above chance (0.638--0.760 on the held-out film,
0.690--0.790 in distribution; joint, $p<.001$) but, on the held-out film, retains only 41--55\% of the
above-chance score of that participant's own decoder (Fig.~\ref{fig:ablations}e), which suggests highly participant-specific brain activity patterns.
Nevertheless, fine-tuning it on only 5\% of the new participant's training data recovers 77--90\% on the held-out film, suggesting that the latent representations are partially shared across participants.
This result is consistent with the impact of pretraining:
initializing the decoder from Universal Brain Model
improves joint decoding at every data size ($p<.05$ at each of the ten sizes on both
splits, Holm-corrected; Fig.~\ref{fig:ablations}f and Fig.~\ref{fig:ablations_supp}f) and helps most when data are scarce, as previously reported~\citep{thomas2022self,caro2024brainlm,dong2024brainjepa,scotti2024mindeye2,wang2026neurostorm}.

\FloatBarrier

\section{Discussion}

\paragraph{Reconstructing perception from fMRI.} From 30\,s of whole-cortex fMRI, our model reconstructs videos, sounds and language that often capture the gist of the movies watched by each participant, including held-out films. While imperfect, this decoding appears surprisingly rich for a signal as slow and indirect as fMRI. The number of faces, shot framing, voice gender, laughter, music, syntactic complexity and emotional tone, all studied in controlled experiments~\citep{kanwisher1997fusiform,belin2000voice,pallier2011cortical,normanhaignere2015distinct}, are often recovered here from naturalistic movie watching.

\paragraph{Generative biases.} Like previous decoders of images~\citep{takagi2023high,scotti2024mindeye}, language~\citep{tang2023semantic,defossez2023decoding,ye2025generative,levy2025brain} and sounds~\citep{denk2023brain2music,park2025natural}, our model aligns brain activity with pretrained visual, audio and language models to condition the generation of a plausible stimulus. This approach thus relies on a prior over natural stimuli~\citep{naselaris2009bayesian,nishimoto2011reconstructing},
and generates \emph{plausible} stimuli rather than what is precisely represented in brain activity (e.g.\ a person sitting may come with a `hallucinated' chair). Consequently, these generations also inherit biases both from the stereotyped settings of the sitcom that dominates our training data and from the generative models themselves~\citep{bianchi2023easily,shirakawa2024spurious}.

\paragraph{Main contributions.} Our approach makes two contributions.
First, it shows how to efficiently pool the information distributed across voxels, time samples and participants.
Second, unlike retrieval-based decoders, our model generates stimuli that experimenters can directly inspect, to identify what is decoded and to formulate hypotheses.
Building on recent work that uses language models to explain and test the selectivity of encoding models~\citep{benara2024crafting,antonello2024generative,luo2024brainscuba}, we use multimodal models as judges~\citep{zheng2023judging,chen2024mllm} to propose candidate decoded concepts, and test these hypotheses in held-out participants and movie clips. Generative decoding thus complements hypothesis-driven approaches in encoding~\citep{tuckute2024driving,dascoli2026tribe} by revealing which information brain activity contains.

\paragraph{Distributed in space and time.} While video, sound and language are best decoded from the expected visual, auditory and language cortices~\citep{grillspector2004human,rauschecker2009maps,huth2016natural,fedorenko2024language}, each remains decodable from most cortical regions,
suggesting that representations are broadcast and distributed across the cortex~\citep{dehaene2011experimental}. The underlying activity patterns also span several spatial scales. Smoothing over only 7\,mm already lowers decoding, which points to fine-grained patterns, whereas the above-chance decoding that persists after heavy smoothing and across participants points to large-scale patterns.
This information is also distributed in time: the brain patterns that carry it change within a few seconds~\citep{king2014characterizing,king2021chronicle,gwilliams2022neural,gwilliams2025hierarchical}, and longer windows of fMRI improve decoding. As in space, fast and slow components coexist, in proportions that differ between modalities: audio concepts are specific to the decoded moment, whereas video concepts also persist across the scene (Fig.~\ref{fig:concepts_judge}d).

\paragraph{Towards a science of brain embeddings.} The decodable information appears to be largely, although not fully, accessible to linear read-outs, consistent with the linear correspondence repeatedly observed between the representations of pretrained models and those of the brain~\citep{naselaris2011encoding,yamins2014performance,kell2018task,huth2016natural,caucheteux2023evidence}. This supports the hypothesis that intelligent systems converge towards similar, `platonic', representations~\citep{caucheteux2022brains,huh2024platonic}. Whether the additional gain of our nonlinear model departs from this hypothesis or merely reflects nonlinearities of the fMRI signal, such as the haemodynamic response or residual head motion, remains to be determined. Either way, fewer than 100 dimensions suffice to read out most of the decodable content of perception. Such a compact readout suggests that brain responses to natural scenes may be summarized by a small set of dimensions, which can be unpacked into interpretable and testable concepts. With decoding scaling with data~\citep[Fig.~\ref{fig:ablations}f;][]{antonello2023scaling,banville2025scaling}, larger datasets should make these embeddings, and the concepts they reveal, ever more precise.

\paragraph{Limitations.} Our study has three main limitations. First, fMRI is a macroscopic and slow measure of neural activity, which gives little access to the fast dynamics of the neural code. Reconstructions nonetheless contain fast-changing details, such as voices and movements, presumably because their latent variables (e.g.\ speaker identity or action category) change slowly. Second, our model was trained and tested on only four participants, each recorded for tens of hours, an exceptional sampling for fMRI. Nevertheless, larger cohorts will be needed to test the generality of our findings and to explore individual differences. Third, no single metric captures the fidelity of a reconstruction: low-level metrics favour blurry averages, generative priors add plausible but spurious details~\citep{shirakawa2024spurious,mayo2024brainbits}, and retrieval does not always predict the quality of generations. Our benchmark starts to formalize what constitutes a good reconstruction, and will likely be extended as generative models improve.

\paragraph{Ethical considerations.} Decoding performance exceeded our expectations, which raises the question of potential misuse~\citep{yuste2017four}. At present, this risk is limited less by the complexity of the neural code, which AI models are increasingly able to learn from data, than by the physics of brain recordings. Non-invasive signals have a low signal-to-noise ratio: they must be collected for hours in a multi-ton scanner and, because decoders transfer relatively poorly across individuals, with the person's knowledge, consent and active cooperation~\citep{tang2023semantic}. Moreover, the decoders recover only publicly available information, namely the movies that participants watch, rather than what they privately think, intend or recall, which is known to be considerably harder to decode with fMRI~\citep{reddy2010reading,horikawa2017generic,tang2023semantic,horikawa2025mind}. Nevertheless, we believe that transparent reporting remains the best way for the scientific community and the public to weigh both the risks and the benefits of such methods. Indeed, decoding perception without any overt response could help identify unresponsive but conscious patients~\citep{owen2006detecting,monti2010willful,claassen2019detection,bodien2024cognitive}.

\paragraph{Conclusion.}
More generally, this study highlights the increasing importance of AI in neuroscience~\citep{wang2023scientific}: from identifying the structure of latent representations to generating interpretable stimuli and automating hypothesis testing. As these approaches advance, a key challenge will be to move beyond characterizing \emph{what} the brain represents and \emph{how} these representations are organized, towards understanding \emph{why} they emerge in the forms they do -- building, in sum, a theory of the structure of neural representations.

\section{Methods}

\subsection{Approach overview}

We aim to reconstruct the video, soundtrack and spoken language of films from fMRI recordings acquired while participants watched them. Our reconstruction pipeline has two steps (Fig.~\ref{fig:method}a). First, Brain Perception Decoder predicts latent representations
for the three modalities from fMRI. These latent representations are extracted from pretrained encoders: V-JEPA~2.1~\citep{murlabadia2026vjepa21} for video,
CLIP~\citep{radford2021learning} for images, CLAP~\citep{wu2023clap} for sound and
Muse Glimmer 30B~\citep{muse_glimmer30B} for language. Then, the decoder turns the predicted latents into video, sound and language using dedicated generators.

\paragraph{Generator adaptation.} Before training Brain Perception Decoder, we
adapted the three generators to be conditioned on these latents, using stimulus data
only and no fMRI: LTX-Video~\citep{hacohen2024ltx} on video clips of YT-Temporal-1B~\citep{zellers2022merlotreserve}, AudioLDM~\citep{liu2023audioldm} on
Kinetics-700 soundtracks, and Muse Glimmer 30B on text, through low-rank adapters
(LoRA~\citep{hu2022lora}; Appendix~\ref{sec:methods_generators}).

\paragraph{Decoding.} Brain Perception Decoder takes a window of 20~TRs (29.8\,s) of cortical fMRI from four participants who watched the same stimulus. Each TR is
encoded by Universal Brain Model~\citep{banville2026universal}, fine-tuned, and by
participant-specific layers; a shared temporal transformer combines information across the whole window. Output heads then predict the video, image and audio latents of each TR, and three language latents per TR, which form the prompt of the language generator. During training, each window is decoded, with equal probability, from one
participant or from the average of the four participants' encodings; at test, each
participant is decoded alone, from single trials, unless stated otherwise. The predicted latents then condition the generators: the adapted LTX-Video generates one clip per
TR, and distilled LTX-2.5 refines the 20 clips into a single 20-TR (29.8\,s) video; the adapted AudioLDM
generates the 20-TR soundtrack; and Muse Glimmer 30B, whose adapters are trained jointly
with the decoder, generates a transcript of the spoken language. The LTX video generators and AudioLDM stay frozen. See Appendix~\ref{sec:methods_decoding} for more details.

\subsection{Data and preprocessing}

\paragraph{Dataset.}
We used the Friends and Movie10 datasets from the Courtois NeuroMod
collection~\citep{boyle2023cneuromod}, restricting our analyses to the
subset released for the Algonauts 2025 challenge.
This subset includes four healthy participants (sub-01, sub-02,
sub-03 and sub-05), who watched seasons 1--6 of the television series
\emph{Friends}, three feature films (\emph{The Bourne Supremacy},
\emph{The Wolf of Wall Street} and \emph{Hidden Figures}), and approximately 50\,min from the BBC nature documentary series \emph{Life}. All stimuli were
presented in English.
\emph{Hidden Figures} and \emph{Life} were each
presented twice. Episodes and films were divided into chunks
presented in separate scanning runs, lasting 11.7\,min
for \emph{Friends} and 10.1\,min for Movie10 on average. fMRI was acquired on a 3\,T
Siemens MAGNETOM Prisma Fit scanner with a repetition time (TR) of
1.49\,s and 2-mm isotropic voxels. Further acquisition details are
provided in the dataset documentation~\citep{cneuromod_documentation}. The selected data comprise
262.5\,h of fMRI across participants (65.6\,h per participant on
average), corresponding to more than 60\,h of audiovisual stimuli containing
66{,}256 sentences.
We excluded season~7 of \emph{Friends}, for which the corresponding
fMRI responses were withheld from the challenge release.
The original data collection was approved by the Comit\'e d'\'ethique de la recherche---Vieillissement et neuroimagerie of the CIUSSS du Centre-Sud-de-l'\^Ile-de-Montr\'eal (project CER VN 18-19-22), and participants provided written informed consent, including to the open sharing of their data. This study reanalyses these previously collected, publicly released data.

\paragraph{fMRI preprocessing.}
The fMRI data were preprocessed into fsLR and CIFTI grayordinates
using fMRIPrep~\citep{esteban2019fmriprep}.
Our decoder reads the cortical grayordinates, grouped into the 360 areas of the HCP-MMP1.0
parcellation~\citep{glasser2016multi}; the subcortical voxels are only used for the subcortical
analyses (Fig.~\ref{fig:brainmaps}a,g).
We linearly detrended
each run and scaled it to zero mean and unit variance over time using
nilearn~\citep{abraham2014machine}, without additional temporal
filtering. Detrending prevents a model with a long temporal context from exploiting slow signal drifts~\citep{dascoli2026tribe}. To account
for the haemodynamic delay, we paired each stimulus time point
with the fMRI sample acquired 3~TRs (4.47\,s) later.

\subsection{Latent representations of the stimuli}
Latent representations of the stimulus were computed by frozen pretrained encoders. Data loading, the alignment of stimuli with fMRI and the extraction of these representations used NeuralSet~\citep{king2026neuralset}.

\paragraph{Video.} Motion and scene dynamics were represented by V-JEPA~2.1~\citep{murlabadia2026vjepa21} (ViT-L/16): for each TR, 16 frames were sampled evenly over its 1.49\,s, and each frame was resized to $384\times384$ pixels. V-JEPA~2.1 divides this clip into small blocks of two consecutive frames and $16\times16$ pixels, and its last layer describes each block with a 1,024-dimensional vector. We averaged these vectors over space, which leaves eight tokens of size 1,024 per TR. Visual semantics were represented by the CLIP ViT-L/14 image encoder~\citep{radford2021learning}, computed on the first frame of each TR. Each CLIP latent has 257 tokens of size 768.

\paragraph{Audio.} The soundtrack was represented by the CLAP audio
encoder~\citep{wu2023clap} of AudioLDM~\citep{liu2023audioldm}. CLAP
takes a fixed 10-s input at 48\,kHz (mono). For each TR, the 1.49\,s
of soundtrack it spans was therefore repeated end to end until it
filled the 10-s input, rather than padded with silence, and encoded
into one 512-dimensional vector, which was then L2-normalized.
This gives one audio latent per TR.

\paragraph{Language.} Each word of the transcript was embedded by the language model Muse Glimmer 30B~\citep{muse_glimmer30B}, given up to 100 preceding words of the same run as context. We kept its hidden states at three relative depths of the network, 0 (the input word embeddings), 0.5 and 0.71, each averaged over the word's tokens. These word vectors were summed within bins of 0.5\,s (2\,Hz), and TRs without words were set to zero.

\subsection{Training and evaluation design}

\paragraph{Data splits.} We test in two settings, with four splits each: \emph{in distribution}, where the test chunks come from the series and films seen in training, and on a \emph{held-out film}, an entire film excluded from training.
Each split assigns whole chunks of stimulus (one chunk is one fMRI run of 10--12\,min) to training or testing, so that a test chunk is never seen in training, by any participant (Fig.~\ref{fig:splits}; Appendix~\ref{app:splits}).

\begin{itemize}
    \item \textit{In-distribution splits.} Each split holds out 10 test
chunks: one from each of the six \emph{Friends} seasons and one from each of
the four films. All remaining chunks are used for training, except as follows.
To prevent scenes from the
test set reappearing in training, we define two exclusion rules: (i) the two clip-show episodes%
, made
mostly of scenes from earlier episodes, are excluded from both training and
testing; (ii) four chunks that replay each other's scenes across season
boundaries
are never tested and
always used for training.

\item \textit{Held-out-film splits.} Each split holds out one entire film
for testing: \emph{The Bourne Supremacy}, \emph{The Wolf of Wall Street}, \emph{Life} or
\emph{Hidden Figures}. All remaining chunks, from \emph{Friends} and the three other
films, are used for training.

\end{itemize}

Except for the benchmark (Fig.~\ref{fig:benchmark}), which averages the four splits of each setting, and the verification of shared concepts on the four held-out films (Fig.~\ref{fig:concepts_judge}), the analyses use one split per setting: the first in-distribution split (seed 0) and the held-out-film split of \emph{The Wolf of Wall Street}.

\paragraph{Windows.} Each data sample is a window of 20 consecutive
TRs (29.8\,s) of fMRI, paired with the stimulus features of the
20 TRs that start 3~TRs (4.47\,s) earlier, so that the fMRI lags the
stimulus by the haemodynamic delay. Training windows start every 7~TRs (10.4\,s) and thus
overlap; test windows do not overlap. Windows with fewer than three
words, or lacking any stimulus feature, are discarded, so that the
three modalities are evaluated on the same windows. Unless stated otherwise, all evaluations are single-trial and use individual decoding (each participant decoded alone). For chunks presented twice (\emph{Hidden Figures} and \emph{Life}), we use both viewings for training but test them only on their first viewing.

\paragraph{Validation and model selection.} In every split, we held out
10\% of the training chunks of each \emph{Friends} season and of each film (at
least one) as validation chunks, drawn at random with a fixed seed.
Validation chunks were held out whole, for every participant and
viewing, and were never used for training. We used them to tune the
hyperparameters, which were then kept identical for all eight splits,
and to discover shared concepts (Appendix~\ref{sec:methods_concepts}). Every model was trained for 50 epochs without early
stopping and tested at its last checkpoint.

\subsection{Baselines}
No existing decoder reconstructs video, sound and language together, or whole films. We
therefore compared our reconstructions of each modality with the most recent state-of-the-art decoders of that modality, either ran from their authors' code or re-implemented from their paper when the code was not released. They reconstruct naturalistic stimuli (natural videos, sounds or language) and,
together, span the main decoding strategies (Appendix~\ref{app:baselines}).

\paragraph{Reconstruction by retrieval.} For video and audio, we included a simplified
version of reconstruction by retrieval~\citep{nishimoto2011reconstructing}, a seminal approach and
one of the first reconstructions of videos from fMRI, which we adapted to sound: each TR is reconstructed as
the average of the training clips, or soundtracks, whose latents best match those decoded
by our model. Unlike the original, it uses no encoding model and no external library of
clips (Appendix~\ref{app:retrieval}). As it reads our decoder's output without a generator, it also isolates what
our generators add.

\paragraph{Video.} Generative video decoders reconstruct isolated clips of 2 to 6\,s from
fMRI~\citep{wang2022reconstructing,chen2023mindvideo,fosco2024brainnetflix,gong2024neuroclips,lu2024mindanimator,yeung2025brainnrds,wang2025neurons,wei2026cineneuron,yang2026semvideo,gao2026cinebrain};
none reconstructs a continuous video as long as our 20-TR (29.8\,s) windows. Earlier decoders
did reconstruct entire movies, but one frame or one second at a time, as independent blurry
estimates~\citep{nishimoto2011reconstructing,wen2018neural}. We
therefore used NEURONS~\citep{wang2025neurons}, a recent state-of-the-art short-form
video decoder with released code, designed for 2-s clips: it
conditions a video diffusion model on signals decoded from fMRI. We decoded consecutive
short clips with it and concatenated them. NeuroClips~\citep{gong2024neuroclips} made, to
our knowledge, the first attempt at combining such short clips into longer videos (up to 6\,s): its
Multi-fMRI Fusion makes consecutive clips of the same scene continuous. We applied it to
NEURONS (NEURONS + Multi-fMRI Fusion).

\paragraph{Audio.} Audio reconstruction from fMRI is likewise limited to isolated sounds or music excerpts of 1 to
15\,s~\citep{santoro2017reconstructing,denk2023brain2music,park2025natural,ciferri2025music,ciferri2026maas}. We
therefore used MAAS~\citep{ciferri2026maas}, the most recent state-of-the-art audio decoder,
which conditions a pretrained audio diffusion transformer directly on fMRI, and
SoundReconstruction~\citep{park2025natural}, which decodes the features of a deep audio
network linearly and renders them with a pretrained generator. As for video, we decoded
consecutive short sounds with each and concatenated them.

\paragraph{Language.} The decoder of \citet{tang2023semantic}, the reference for continuous
language from fMRI, searches the continuations of a language model with an encoding model;
BP-GPT~\citep{chen2024bpgpt} prompts a pretrained language model with fMRI, as BrainLLM~\citep{ye2025generative} and our language generator do; and PredFT~\citep{yin2026predft} trains a decoder from scratch, with an
auxiliary prediction of upcoming words.

\paragraph{Protocol.} The published decoders were run with their authors' settings, adapted to our data only where needed: fMRI on the fsLR cortical surface at the native TR of 1.49\,s, input and output windows matched to our 20-TR test windows, and NeuroClips' scene classifier, whose training is not described, replaced by similarity-based scene cuts. Each was trained on the training chunks of each of the eight splits, separately for each participant except MAAS, which, as in the original, was shared by the four participants; each participant was decoded alone. Reconstructions were assembled onto our 20-TR (29.8\,s) test windows and scored with the same metrics.

\subsection{Evaluation metrics}
We evaluated decoding at two levels: the latents decoded from fMRI, and the stimuli generated from them.
\paragraph{Latent retrieval score.} The latent decoded from fMRI was compared
by cosine similarity with the true latents of all test samples, and we report one minus the
normalized rank of its own true latent, averaged over the test set: 1 is perfect and 0.5 is chance. Joint retrieval uses the three modalities together, their L2-normalized latents concatenated so that each weighs the same.

\paragraph{Generation retrieval score.} The same score, computed on the generated stimuli: each
generated window and every stimulus window were embedded by a frozen network
(VideoMAE~\citep{tong2022videomae} for video, CLAP~\citep{wu2023clap} for audio and Muse
Glimmer 30B~\citep{muse_glimmer30B} for language), and each generated window's own stimulus window was ranked among all
test windows.

\paragraph{Complementary metrics.} Each modality was also scored on aspects that retrieval
does not isolate. For video and audio, we measured semantic content
(50-way identification of action or sound classes) and temporal
structure within each window (temporal representational similarity analysis, tRSA: the concordance~\citep{lin1989concordance} of the
TR-by-TR similarity matrices of generated and stimulus windows). For video, we also measured
low-level fidelity (structural similarity index, SSIM;~\citealp{wang2004image}), the number of faces and cinematography
(ShotVL~\citep{liu2025shotbench}); for audio, the Fr\'echet audio
distance~\citep[FAD;][]{kilgour2019frechet} and the presence of laughter, speech, silence and music.
Generated texts were scored by a second retrieval score, based on
BERTScore~\citep{zhang2020bertscore}, and by whether they match the reference in emotion,
syntactic complexity, word count and rare words. We also computed BLEU-1, the overlap of single words with the reference. It did not appear informative, probably because matching isolated words mostly rewards frequent words: a noise control~\citep{jo2025evaluating}, our decoder trained and tested on Gaussian noise in place of fMRI, which carries no brain signal, reaches 0.185, against 0.247 for our decoder (in distribution). For completeness, we report it in Appendix~\ref{app:bleu} (Fig.~\ref{fig:supp_text_generation}). Appendix~\ref{app:metrics} gives the detailed definition of each metric.

\bibliographystyle{assets/plainnat}
\bibliography{references}

\begin{thebibliography}{143}
\providecommand{\natexlab}[1]{#1}
\providecommand{\url}[1]{\texttt{#1}}
\expandafter\ifx\csname urlstyle\endcsname\relax
  \providecommand{\doi}[1]{doi: #1}\else
  \providecommand{\doi}{doi: \begingroup \urlstyle{rm}\Url}\fi

\bibitem[Abraham et~al.(2014)Abraham, Pedregosa, Eickenberg, Gervais, Mueller,
  Kossaifi, Gramfort, Thirion, and Varoquaux]{abraham2014machine}
Alexandre Abraham et~al.
\newblock Machine learning for neuroimaging with scikit-learn.
\newblock \emph{Frontiers in Neuroinformatics}, 8:\penalty0 14, 2014.

\bibitem[Abtahizadeh et~al.(2026)Abtahizadeh, Aghamelu, Ahmed, Acuna,
  Audran-Reiss, Avrahamy, Bachrach, Balioglu, Budhiraja, Çelebi, Chaurasia,
  Chen, Cherif, Cipolina-Kun, Cohen, Darcet, de~Paola, Desai, Devlin, Dunfield,
  Evtimov, Fazel-Zarandi, Fergus, Gagnon-Audet, Gardner, Gauri, Giampouras,
  Gonugondla, Grosnit, Han, Hassid, Islam, Sabet, Jia, Kokhlikyan, Kurtsman,
  Lefdal, Leow, Levi, Lewis, Lotfi, Luo, Magka, Mahloujifar, Mangaokar,
  Mediratta, Miller, Momand, Nazir, Niu, Opper, Pathak, Pepe, Pintz, Plekhanov,
  Potu, Protopopov, Qian, Rajput, Rocca, Roy, Sbordone, Shakeri, Shavrina,
  Shvartsman, Silva, Sims, Smith, Touvron, Ubong, Urrego, Xiang, Yao, Yarmula,
  Ye, Yu, Zettlemoyer, Zharmagambetov, Ahlijah, Ahmed, Alfonseca, Bashiri,
  Bashlykov, Benhalloum, Berman, Bhatia, Bhattacharya, Bhende, Bi, Bi, Blanc,
  Bolourchi, Simon-Bubalo, Cabot, Caciolai, Cai, Cao, Cao, Caples, Chang, Chen,
  Chen, Chen, Chen, Chen, Chen, Chen, Cheng, Chikulaev, Chou, Choudhury,
  Clerkin, Costa-jussà, Dai, Davis, Deng, Deng, Ding, Ding, Ding, Dodge,
  Domond, Doshi, Eghtesadi, Eischen, Eleti, Armengol-Estape, Fabbri, Fang,
  Farani, Farooq, Feher, Feichtenhofer, Felix, Froger, Fu, Gahagan, Gao, Gat,
  Gladrow, Goel, Goldstand, He, Heineman, Herman, Hjelt, Hjelt, Holz, Hou, Hu,
  Hu, Huang, Huang, Huang, Hunter, Iyer, Jain, Jia, Jiang, Jiang, Jiang, Jin,
  Kahn, Kambadur, Kang, Kao, Kasriel, Kavianihamedani, Khabsa, Khandekar,
  Khare, Kohavi, Kopparapu, Krishnan, Kuchibhotla, Kumar, Lan, Lanchantin,
  Lang, Laptev, Li, Li, Liaqat, Lin, Lin, Lin, Lindsay, Lipman, Liu, Liu, Liu,
  Lu, Lu, Luc, Ma, Ma, Ma, Ma, Ma, Maksyutov, Malone, Manchanda, Mann, Marathe,
  Mathur, Maura-Rivero, Mavlyutov, Mesnard, Mialon, Michael, Miglani, Mihaylov,
  Mitha, Mitra, Mok, Murray, Muthuraman, Nachin, Nalci, Narayan, Newcomb, Ney,
  Ng, Norder, Nye, Oak, Ohlsen, Pagnoni, Pan, Pandey, Pang, Pang, Pasupuleti,
  Patel, Patel, Petrovic, Pierre, Ponte, Qian, Qin, Rae, Raghavendra, Ramirez,
  Ravi, Ren, Riandy, Rudolph, Saladi, Sánchez, Sankararaman, Schelten,
  Scialom, Shankar, Shenoy, Shine, Shojanazeri, Singh, Sisodiya, Sol, Sootla,
  Su, Subramanian, Sun, Sun, Sun, Supper, Talpalar, Tan, Tan, Tekin, Testud,
  Thakkar, Tighe, Toledano, Tse, Tufanov, Vaughan, Walters, Wang, Wang, Wang,
  Wang, Wang, Wang, Wang, Wang, Wasti, Wellens, Wen, Williamson, Wu, Xia, Xie,
  Xing, Xu, Xu, Xu, Xu, Yan, Yang, Yang, Yannopoulos, Yao, Yasunaga, You, You,
  Yu, Yu, Yu, Yue, Yue, Zeng, Zha, Zhang, Zhang, Zhang, Zhang, Zhang, Zhang,
  Zhang, Zhao, Zhou, Zhou, Zhou, Zhou, Zhou, Zhu, Zhu, and
  Zhu]{muse_glimmer30B}
Arash~Ebrahim Abtahizadeh et~al.
\newblock {Muse Glimmer 30B}: An on-device agentic model, 2026.
\newblock \url{https://arxiv.org/abs/2610.24628}.

\bibitem[Akbari et~al.(2019)Akbari, Khalighinejad, Herrero, Mehta, and
  Mesgarani]{akbari2019towards}
Hassan Akbari, Bahar Khalighinejad, Jose~L. Herrero, Ashesh~D. Mehta, and Nima
  Mesgarani.
\newblock Towards reconstructing intelligible speech from the human auditory
  cortex.
\newblock \emph{Scientific Reports}, 9:\penalty0 874, 2019.

\bibitem[Antonello et~al.(2024)Antonello, Singh, Jain, Hsu, Gao, Yu, and
  Huth]{antonello2024generative}
Richard Antonello et~al.
\newblock Generative causal testing to bridge data-driven models and scientific
  theories in language neuroscience.
\newblock \emph{arXiv preprint arXiv:2410.00812}, 2024.

\bibitem[Antonello et~al.(2023)Antonello, Vaidya, and
  Huth]{antonello2023scaling}
Richard~J. Antonello, Aditya~R. Vaidya, and Alexander~G. Huth.
\newblock Scaling laws for language encoding models in {fMRI}.
\newblock In \emph{Advances in Neural Information Processing Systems
  (NeurIPS)}, volume~36, 2023.

\bibitem[Banville et~al.(2025)Banville, Benchetrit, d'Ascoli, Rapin, and
  King]{banville2025scaling}
Hubert Banville, Yohann Benchetrit, St{\'e}phane d'Ascoli, J{\'e}r{\'e}my
  Rapin, and Jean-R{\'e}mi King.
\newblock Scaling laws for decoding images from brain activity.
\newblock \emph{arXiv preprint arXiv:2501.15322}, 2025.

\bibitem[Banville et~al.(2026)Banville, d'Ascoli, Dahan, Gadonneix,
  Aristimunha, Benchetrit, Guetschel, Rapin, Careil, L{\'e}vy, Panchavati,
  Ratouchniak, Evanson, Zhang, Cascardi, Begany, Brooks, Raugel, Houhamdi, Bel,
  Santos~Revilla, Rommel, Kowshik, Cobos~{\'A}lvarez, Trinh~Manh, Nguyen,
  Bonnaire, Bourdillon, Pallier, Moreau, Delorme, and
  King]{banville2026universal}
Hubert Banville et~al.
\newblock {Universal Brain Model}: A unified architecture to scale with human
  brain activity, 2026.
\newblock \url{https://aidemos.atmeta.com/universal-brain/}.

\bibitem[Belin et~al.(2000)Belin, Zatorre, Lafaille, Ahad, and
  Pike]{belin2000voice}
Pascal Belin, Robert~J. Zatorre, Philippe Lafaille, Pierre Ahad, and Bruce
  Pike.
\newblock Voice-selective areas in human auditory cortex.
\newblock \emph{Nature}, 403\penalty0 (6767):\penalty0 309--312, 2000.

\bibitem[Bellier et~al.(2023)Bellier, Llorens, Marciano, Gunduz, Schalk,
  Brunner, and Knight]{bellier2023music}
Ludovic Bellier et~al.
\newblock Music can be reconstructed from human auditory cortex activity using
  nonlinear decoding models.
\newblock \emph{PLoS Biology}, 21\penalty0 (8):\penalty0 e3002176, 2023.
\newblock \doi{10.1371/journal.pbio.3002176}.

\bibitem[Benara et~al.(2024)Benara, Singh, Morris, Antonello, Stoica, Huth, and
  Gao]{benara2024crafting}
Vinamra Benara et~al.
\newblock Crafting interpretable embeddings for language neuroscience by asking
  {LLMs} questions.
\newblock In \emph{Advances in Neural Information Processing Systems},
  volume~37, pages 124137--124162, 2024.

\bibitem[Bianchi et~al.(2023)Bianchi, Kalluri, Durmus, Ladhak, Cheng, Nozza,
  Hashimoto, Jurafsky, Zou, and Caliskan]{bianchi2023easily}
Federico Bianchi et~al.
\newblock Easily accessible text-to-image generation amplifies demographic
  stereotypes at large scale.
\newblock In \emph{Proceedings of the 2023 ACM Conference on Fairness,
  Accountability, and Transparency (FAccT)}, pages 1493--1504, 2023.

\bibitem[Bodien et~al.(2024)Bodien, Allanson, Cardone,
  et~al.]{bodien2024cognitive}
Yelena~G. Bodien et~al.
\newblock Cognitive motor dissociation in disorders of consciousness.
\newblock \emph{New England Journal of Medicine}, 391\penalty0 (7):\penalty0
  598--608, 2024.

\bibitem[Bolya et~al.(2025)]{bolya2025perception}
Daniel Bolya et~al.
\newblock {Perception Encoder}: The best visual embeddings are not at the
  output of the network.
\newblock In \emph{Advances in Neural Information Processing Systems
  (NeurIPS)}, 2025.

\bibitem[Boyle et~al.(2023)Boyle, Pinsard, Borghesani, Paugam, DuPre, and
  Bellec]{boyle2023cneuromod}
Julie Boyle et~al.
\newblock The {Courtois NeuroMod} project: quality assessment of the initial
  data release (2020).
\newblock In \emph{Conference on Cognitive Computational Neuroscience (CCN)},
  2023.

\bibitem[Careil et~al.(2025)Careil, Benchetrit, and King]{careil2025dynadiff}
M.~Careil, Y.~Benchetrit, and J.-R. King.
\newblock {Dynadiff}: Single-stage decoding of images from continuously
  evolving {fMRI}.
\newblock \emph{arXiv preprint arXiv:2505.14556}, 2025.

\bibitem[Caris et~al.(2026)Caris, Jalouzot, Rajabi, Ilinca, Hassayoune,
  Muminov, Delebarre, Fonteneau, Maussion, Thirion, Thual, and
  Collas]{caris2026noema}
Corentin Caris et~al.
\newblock Decoding naturalistic speech from f{MRI} with temporal modeling and
  multimodal alignment.
\newblock \emph{arXiv preprint arXiv:2610.22049}, 2026.

\bibitem[Carreira et~al.(2019)Carreira, Noland, Hillier, and
  Zisserman]{carreira2019short}
Jo{\~a}o Carreira, Eric Noland, Chloe Hillier, and Andrew Zisserman.
\newblock A short note on the {Kinetics-700} human action dataset.
\newblock \emph{arXiv preprint arXiv:1907.06987}, 2019.

\bibitem[Caucheteux and King(2022)]{caucheteux2022brains}
Charlotte Caucheteux and Jean-R{\'e}mi King.
\newblock Brains and algorithms partially converge in natural language
  processing.
\newblock \emph{Communications Biology}, 5\penalty0 (1):\penalty0 134, 2022.

\bibitem[Caucheteux et~al.(2023)Caucheteux, Gramfort, and
  King]{caucheteux2023evidence}
Charlotte Caucheteux, Alexandre Gramfort, and Jean-R{\'e}mi King.
\newblock Evidence of a predictive coding hierarchy in the human brain
  listening to speech.
\newblock \emph{Nature Human Behaviour}, 7\penalty0 (3):\penalty0 430--441,
  2023.

\bibitem[Chen et~al.(2024)Chen, Chen, Zhang, Wang, Liu, Zhou, Zhang, Wan, Zhou,
  and Sun]{chen2024mllm}
Dongping Chen et~al.
\newblock {MLLM-as-a-Judge}: Assessing multimodal {LLM-as-a-Judge} with
  vision-language benchmark.
\newblock In \emph{Proceedings of the 41st International Conference on Machine
  Learning}, volume 235 of \emph{Proceedings of Machine Learning Research},
  pages 6562--6595. PMLR, 2024.

\bibitem[Chen et~al.(2025)Chen, Du, Liu, Wang, and He]{chen2024bpgpt}
Xiaoyu Chen, Changde Du, Che Liu, Yizhe Wang, and Huiguang He.
\newblock {BP-GPT}: Auditory neural decoding using f{MRI}-prompted {LLM}.
\newblock In \emph{IEEE International Conference on Acoustics, Speech and
  Signal Processing (ICASSP)}, 2025.
\newblock \doi{10.1109/ICASSP49660.2025.10890142}.
\newblock arXiv:2502.15172.

\bibitem[Chen et~al.(2023)Chen, Qing, and Zhou]{chen2023mindvideo}
Zijiao Chen, Jiaxin Qing, and Juan~Helen Zhou.
\newblock {Cinematic Mindscapes: High-quality video reconstruction from brain
  activity}.
\newblock In \emph{NeurIPS}, 2023.
\newblock arXiv:2305.11675.

\bibitem[Ciferri et~al.(2025)Ciferri, Ferrante, and Toschi]{ciferri2025music}
M.~Ciferri, M.~Ferrante, and N.~Toschi.
\newblock Reconstructing music perception from brain activity using a prior
  guided diffusion model.
\newblock \emph{Scientific Reports}, 15:\penalty0 42108, 2025.
\newblock \doi{10.1038/s41598-025-26095-w}.

\bibitem[Ciferri et~al.(2026)Ciferri, Weidler, Ferrante, Toschi, and
  Formisano]{ciferri2026maas}
Matteo Ciferri, Tonio Weidler, Matteo Ferrante, Nicola Toschi, and Elia
  Formisano.
\newblock Direct conditioning of audio diffusion transformers on {fMRI} reveals
  cortical contributions to sound reconstruction.
\newblock In \emph{Advances in Neural Information Processing Systems
  (NeurIPS)}, 2026.
\newblock arXiv:2611.12603.

\bibitem[Claassen et~al.(2019)Claassen, Doyle, Matory,
  et~al.]{claassen2019detection}
Jan Claassen et~al.
\newblock Detection of brain activation in unresponsive patients with acute
  brain injury.
\newblock \emph{New England Journal of Medicine}, 380\penalty0 (26):\penalty0
  2497--2505, 2019.

\bibitem[Cohen et~al.(2000)Cohen, Dehaene, Naccache, Leh{\'e}ricy,
  Dehaene-Lambertz, H{\'e}naff, and Michel]{cohen2000visual}
Laurent Cohen et~al.
\newblock The visual word form area: spatial and temporal characterization of
  an initial stage of reading in normal subjects and posterior split-brain
  patients.
\newblock \emph{Brain}, 123\penalty0 (2):\penalty0 291--307, 2000.

\bibitem[{Courtois NeuroMod}()]{cneuromod_documentation}
{Courtois NeuroMod}.
\newblock {MRI}.
\newblock \url{https://docs.cneuromod.ca/contents/mri.html}.
\newblock Accessed 27 November 2026.

\bibitem[Dahan et~al.(2025)Dahan, B{\'e}n{\'e}dict, Williams, Guo, Rueckert,
  Leech, and Robinson]{dahan2025sim}
Simon Dahan et~al.
\newblock {SIM}: Surface-based {fMRI} analysis for inter-subject multimodal
  decoding from movie-watching experiments.
\newblock In \emph{International Conference on Learning Representations
  (ICLR)}, 2025.

\bibitem[d'Ascoli et~al.(2026{\natexlab{a}})d'Ascoli, Rapin, Benchetrit,
  Brooks, Begany, Raugel, Banville, and King]{dascoli2026tribe}
S.~d'Ascoli et~al.
\newblock {A foundation model of vision, audition, and language for in-silico
  neuroscience}.
\newblock \emph{arXiv preprint arXiv:2605.04326}, 2026{\natexlab{a}}.

\bibitem[d'Ascoli et~al.(2026{\natexlab{b}})d'Ascoli, Rapin, Benchetrit,
  et~al.]{dascoli2025tribe}
St{\'e}phane d'Ascoli et~al.
\newblock {TRIBE}: {TRImodal} brain encoder for whole-brain {fMRI} response
  prediction.
\newblock In \emph{International Conference on Learning Representations
  (ICLR)}, 2026{\natexlab{b}}.
\newblock arXiv:2507.22229.

\bibitem[D{\'e}fossez et~al.(2023)D{\'e}fossez, Caucheteux, Rapin, Kabeli, and
  King]{defossez2023decoding}
Alexandre D{\'e}fossez, Charlotte Caucheteux, J{\'e}r{\'e}my Rapin, Ori Kabeli,
  and Jean-R{\'e}mi King.
\newblock {Decoding speech perception from non-invasive brain recordings}.
\newblock \emph{Nature Machine Intelligence}, 5\penalty0 (10):\penalty0
  1097--1107, 2023.

\bibitem[Dehaene and Changeux(2011)]{dehaene2011experimental}
Stanislas Dehaene and Jean-Pierre Changeux.
\newblock Experimental and theoretical approaches to conscious processing.
\newblock \emph{Neuron}, 70\penalty0 (2):\penalty0 200--227, 2011.

\bibitem[Denk et~al.(2023)Denk, Takagi, Matsuyama, Agostinelli, Nakai, Frank,
  and Nishimoto]{denk2023brain2music}
Timo~I. Denk et~al.
\newblock {Brain2Music}: Reconstructing music from human brain activity.
\newblock \emph{arXiv preprint arXiv:2307.11078}, 2023.

\bibitem[Dong et~al.(2024)Dong, Li, Wu, Nguyen, Chong, Ji, Tong, Chen, and
  Zhou]{dong2024brainjepa}
Zijian Dong et~al.
\newblock {Brain-JEPA}: Brain dynamics foundation model with gradient
  positioning and spatiotemporal masking.
\newblock In \emph{Advances in Neural Information Processing Systems
  (NeurIPS)}, volume~37, 2024.

\bibitem[Esteban et~al.(2019)Esteban, Markiewicz, Blair, Moodie, Isik,
  Erramuzpe, Kent, Goncalves, DuPre, Snyder, et~al.]{esteban2019fmriprep}
Oscar Esteban et~al.
\newblock {fMRIPrep}: a robust preprocessing pipeline for functional {MRI}.
\newblock \emph{Nature Methods}, 16\penalty0 (1):\penalty0 111--116, 2019.

\bibitem[Fedorenko et~al.(2024)Fedorenko, Ivanova, and
  Regev]{fedorenko2024language}
Evelina Fedorenko, Anna~A. Ivanova, and Tamar~I. Regev.
\newblock The language network as a natural kind within the broader landscape
  of the human brain.
\newblock \emph{Nature Reviews Neuroscience}, 25\penalty0 (5):\penalty0
  289--312, 2024.
\newblock \doi{10.1038/s41583-024-00802-4}.

\bibitem[Fischler and Bolles(1981)]{fischler1981random}
Martin~A. Fischler and Robert~C. Bolles.
\newblock Random sample consensus: a paradigm for model fitting with
  applications to image analysis and automated cartography.
\newblock \emph{Communications of the ACM}, 24\penalty0 (6):\penalty0 381--395,
  1981.

\bibitem[Fonseca et~al.(2022)Fonseca, Favory, Pons, Font, and
  Serra]{fonseca2022fsd50k}
Eduardo Fonseca, Xavier Favory, Jordi Pons, Frederic Font, and Xavier Serra.
\newblock {FSD50K}: An open dataset of human-labeled sound events.
\newblock \emph{IEEE/ACM Transactions on Audio, Speech, and Language
  Processing}, 30:\penalty0 829--852, 2022.

\bibitem[Fosco et~al.(2024)Fosco, Lahner, Pan, Andonian, Josephs, Lascelles,
  and Oliva]{fosco2024brainnetflix}
Camilo~L. Fosco et~al.
\newblock Brain {Netflix}: Scaling data to reconstruct videos from brain
  signals.
\newblock In \emph{European Conference on Computer Vision (ECCV)}, 2024.
\newblock \doi{10.1007/978-3-031-73347-5_26}.

\bibitem[Gao et~al.(2026)Gao, Liu, Yang, Feng, and Fu]{gao2026cinebrain}
Jianxiong Gao, Yichang Liu, Baofeng Yang, Jianfeng Feng, and Yanwei Fu.
\newblock {CineBrain}: A large-scale multi-modal brain dataset during
  naturalistic audiovisual narrative processing.
\newblock In \emph{Proceedings of the IEEE/CVF Conference on Computer Vision
  and Pattern Recognition (CVPR)}, 2026.
\newblock arXiv:2503.06940.

\bibitem[Glasser et~al.(2016)]{glasser2016multi}
Matthew~F. Glasser et~al.
\newblock A multi-modal parcellation of human cerebral cortex.
\newblock \emph{Nature}, 536:\penalty0 171--178, 2016.

\bibitem[Gong et~al.(2024)Gong, Bao, Zhang, Wan, Miao, Wang, Zhu, Wang, Xu, Hu,
  Liu, and Zhang]{gong2024neuroclips}
Zixuan Gong et~al.
\newblock {NeuroClips}: Towards high-fidelity and smooth f{MRI}-to-video
  reconstruction.
\newblock In \emph{NeurIPS}, 2024.
\newblock arXiv:2410.19452.

\bibitem[Grill-Spector and Malach(2004)]{grillspector2004human}
Kalanit Grill-Spector and Rafael Malach.
\newblock The human visual cortex.
\newblock \emph{Annual Review of Neuroscience}, 27:\penalty0 649--677, 2004.

\bibitem[Guo et~al.(2022)Guo, Deng, Lattas, and Zafeiriou]{guo2022sample}
Jia Guo, Jiankang Deng, Alexandros Lattas, and Stefanos Zafeiriou.
\newblock Sample and computation redistribution for efficient face detection.
\newblock In \emph{International Conference on Learning Representations
  (ICLR)}, 2022.

\bibitem[Gwilliams et~al.(2022)Gwilliams, King, Marantz, and
  Poeppel]{gwilliams2022neural}
Laura Gwilliams, Jean-R{\'e}mi King, Alec Marantz, and David Poeppel.
\newblock Neural dynamics of phoneme sequences reveal position-invariant code
  for content and order.
\newblock \emph{Nature Communications}, 13:\penalty0 6606, 2022.

\bibitem[Gwilliams et~al.(2025)Gwilliams, Marantz, Poeppel, and
  King]{gwilliams2025hierarchical}
Laura Gwilliams, Alec Marantz, David Poeppel, and Jean-R{\'e}mi King.
\newblock Hierarchical dynamic coding coordinates speech comprehension in the
  human brain.
\newblock \emph{Proceedings of the National Academy of Sciences}, 122\penalty0
  (42):\penalty0 e2422097122, 2025.
\newblock \doi{10.1073/pnas.2422097122}.

\bibitem[HaCohen et~al.(2024)HaCohen, Chiprut, Brazowski, Shalem, Moshe,
  Richardson, Levin, Shiran, Zabari, Gordon, Panet, Weissbuch, Kulikov,
  Bitterman, Melumian, and Bibi]{hacohen2024ltx}
Yoav HaCohen et~al.
\newblock {LTX-Video}: Realtime video latent diffusion.
\newblock \emph{arXiv preprint arXiv:2501.00103}, 2024.

\bibitem[HaCohen et~al.(2026)HaCohen, Brazowski, Chiprut, Bitterman,
  et~al.]{hacohen2026ltx2}
Yoav HaCohen et~al.
\newblock {LTX-2}: Efficient joint audio-visual foundation model.
\newblock \emph{arXiv preprint arXiv:2601.03233}, 2026.

\bibitem[Hasson et~al.(2008)Hasson, Yang, Vallines, Heeger, and
  Rubin]{hasson2008hierarchy}
Uri Hasson, Eunice Yang, Ignacio Vallines, David~J. Heeger, and Nava Rubin.
\newblock {A hierarchy of temporal receptive windows in human cortex}.
\newblock \emph{Journal of Neuroscience}, 28\penalty0 (10):\penalty0
  2539--2550, 2008.

\bibitem[Haxby et~al.(2001)Haxby, Gobbini, Furey, Ishai, Schouten, and
  Pietrini]{haxby2001distributed}
James~V. Haxby et~al.
\newblock Distributed and overlapping representations of faces and objects in
  ventral temporal cortex.
\newblock \emph{Science}, 293\penalty0 (5539):\penalty0 2425--2430, 2001.

\bibitem[Hershey et~al.(2017)Hershey, Chaudhuri, Ellis, Gemmeke, Jansen, Moore,
  Plakal, Platt, Saurous, Seybold, Slaney, Weiss, and Wilson]{hershey2017cnn}
Shawn Hershey et~al.
\newblock {CNN} architectures for large-scale audio classification.
\newblock In \emph{IEEE International Conference on Acoustics, Speech and
  Signal Processing (ICASSP)}, 2017.

\bibitem[Honnibal et~al.(2020)Honnibal, Montani, Van~Landeghem, and
  Boyd]{honnibal2020spacy}
Matthew Honnibal, Ines Montani, Sofie Van~Landeghem, and Adriane Boyd.
\newblock {spaCy}: Industrial-strength natural language processing in {Python},
  2020.

\bibitem[Horikawa(2025)]{horikawa2025mind}
Tomoyasu Horikawa.
\newblock Mind captioning: Evolving descriptive text of mental content from
  human brain activity.
\newblock \emph{Science Advances}, 11\penalty0 (45):\penalty0 eadw1464, 2025.
\newblock \doi{10.1126/sciadv.adw1464}.

\bibitem[Horikawa and Kamitani(2017)]{horikawa2017generic}
Tomoyasu Horikawa and Yukiyasu Kamitani.
\newblock Generic decoding of seen and imagined objects using hierarchical
  visual features.
\newblock \emph{Nature Communications}, 8\penalty0 (1):\penalty0 15037, 2017.

\bibitem[Hu et~al.(2022)Hu, Shen, Wallis, Allen-Zhu, Li, Wang, Wang, and
  Chen]{hu2022lora}
Edward~J. Hu et~al.
\newblock {LoRA}: Low-rank adaptation of large language models.
\newblock In \emph{International Conference on Learning Representations
  (ICLR)}, 2022.

\bibitem[Huh et~al.(2024)Huh, Cheung, Wang, and Isola]{huh2024platonic}
Minyoung Huh, Brian Cheung, Tongzhou Wang, and Phillip Isola.
\newblock The {P}latonic representation hypothesis.
\newblock In \emph{Proceedings of the 41st International Conference on Machine
  Learning (ICML)}, 2024.

\bibitem[Huth et~al.(2016)Huth, de~Heer, Griffiths, Theunissen, and
  Gallant]{huth2016natural}
Alexander~G. Huth, Wendy~A. de~Heer, Thomas~L. Griffiths, Fr{\'e}d{\'e}ric~E.
  Theunissen, and Jack~L. Gallant.
\newblock Natural speech reveals the semantic maps that tile human cerebral
  cortex.
\newblock \emph{Nature}, 532:\penalty0 453--458, 2016.

\bibitem[Jo et~al.(2025)Jo, Yang, Han, Duan, Xiong, and Lee]{jo2025evaluating}
Hyejeong Jo et~al.
\newblock Evaluating {EEG}-to-text models through noise-based performance
  analysis.
\newblock \emph{Scientific Reports}, 16:\penalty0 350, 2025.
\newblock \doi{10.1038/s41598-025-29587-x}.

\bibitem[Kamitani and Tong(2005)]{kamitani2005decoding}
Y.~Kamitani and F.~Tong.
\newblock {Decoding the visual and subjective contents of the human brain}.
\newblock \emph{Nature Neuroscience}, 8\penalty0 (5):\penalty0 679--685, 2005.

\bibitem[Kanwisher et~al.(1997)Kanwisher, McDermott, and
  Chun]{kanwisher1997fusiform}
Nancy Kanwisher, Josh McDermott, and Marvin~M. Chun.
\newblock The fusiform face area: a module in human extrastriate cortex
  specialized for face perception.
\newblock \emph{Journal of Neuroscience}, 17\penalty0 (11):\penalty0
  4302--4311, 1997.

\bibitem[Kay et~al.(2017)Kay, Carreira, Simonyan, Zhang, Hillier,
  Vijayanarasimhan, Viola, Green, Back, Natsev, Suleyman, and
  Zisserman]{kay2017kinetics}
Will Kay et~al.
\newblock The {Kinetics} human action video dataset.
\newblock \emph{arXiv preprint arXiv:1705.06950}, 2017.

\bibitem[Kell et~al.(2018)Kell, Yamins, Shook, Norman-Haignere, and
  McDermott]{kell2018task}
Alexander J.~E. Kell, Daniel L.~K. Yamins, Erica~N. Shook, Sam~V.
  Norman-Haignere, and Josh~H. McDermott.
\newblock A task-optimized neural network replicates human auditory behavior,
  predicts brain responses, and reveals a cortical processing hierarchy.
\newblock \emph{Neuron}, 98\penalty0 (3):\penalty0 630--644, 2018.

\bibitem[Kilgour et~al.(2019)Kilgour, Zuluaga, Roblek, and
  Sharifi]{kilgour2019frechet}
Kevin Kilgour, Mauricio Zuluaga, Dominik Roblek, and Matthew Sharifi.
\newblock Fr{\'e}chet audio distance: A reference-free metric for evaluating
  music enhancement algorithms.
\newblock In \emph{Interspeech}, 2019.

\bibitem[King and Dehaene(2014)]{king2014characterizing}
Jean-R{\'e}mi King and Stanislas Dehaene.
\newblock Characterizing the dynamics of mental representations: the temporal
  generalization method.
\newblock \emph{Trends in Cognitive Sciences}, 18\penalty0 (4):\penalty0
  203--210, 2014.

\bibitem[King and Wyart(2021)]{king2021chronicle}
Jean-R{\'e}mi King and Valentin Wyart.
\newblock The human brain encodes a chronicle of visual events at each instant
  of time through the multiplexing of traveling waves.
\newblock \emph{Journal of Neuroscience}, 41\penalty0 (34):\penalty0
  7224--7233, 2021.

\bibitem[King et~al.(2026)King, Bel, Evanson, Gadonneix, Houhamdi, L{\'e}vy,
  Raugel, Santos~Revilla, Zhang, Bonnaire, Caucheteux, D{\'e}fossez, Desbordes,
  Diego-Sim{\'o}n, Khanna, Millet, Orhan, Panchavati, Ratouchniak, Thual,
  Brooks, Begany, Benchetrit, Careil, Banville, d'Ascoli, Dahan, and
  Rapin]{king2026neuralset}
Jean-R{\'e}mi King et~al.
\newblock {NeuralSet}: A high-performing {P}ython package for neuro-{AI}.
\newblock \emph{arXiv preprint arXiv:2605.03169}, 2026.

\bibitem[Kriegeskorte and Kievit(2013)]{kriegeskorte2013representational}
Nikolaus Kriegeskorte and Rogier~A. Kievit.
\newblock Representational geometry: integrating cognition, computation, and
  the brain.
\newblock \emph{Trends in Cognitive Sciences}, 17\penalty0 (8):\penalty0
  401--412, 2013.

\bibitem[Laurer et~al.(2023)Laurer, van Atteveldt, Casas, and
  Welbers]{laurer2023building}
Moritz Laurer, Wouter van Atteveldt, Andreu Casas, and Kasper Welbers.
\newblock Building efficient universal classifiers with natural language
  inference.
\newblock \emph{arXiv preprint arXiv:2312.17543}, 2023.

\bibitem[Le et~al.(2022)Le, Ambrogioni, Seeliger, G{\"u}{\c{c}}l{\"u}t{\"u}rk,
  van Gerven, and G{\"u}{\c{c}}l{\"u}]{le2022brain2pix}
Lynn Le et~al.
\newblock {Brain2Pix}: Fully convolutional naturalistic video frame
  reconstruction from brain activity.
\newblock \emph{Frontiers in Neuroscience}, 16:\penalty0 940972, 2022.
\newblock \doi{10.3389/fnins.2022.940972}.

\bibitem[Lerner et~al.(2011)Lerner, Honey, Silbert, and
  Hasson]{lerner2011topographic}
Yulia Lerner, Christopher~J. Honey, Lauren~J. Silbert, and Uri Hasson.
\newblock Topographic mapping of a hierarchy of temporal receptive windows
  using a narrated story.
\newblock \emph{Journal of Neuroscience}, 31\penalty0 (8):\penalty0 2906--2915,
  2011.

\bibitem[L{\'e}vy et~al.(2026)L{\'e}vy, Zhang, Pinet, Rapin, Banville,
  d'Ascoli, and King]{levy2025brain}
Jarod L{\'e}vy et~al.
\newblock Noninvasive decoding of typed sentences from human brain activity.
\newblock \emph{Nature Neuroscience}, 2026.
\newblock \doi{10.1038/s41593-026-02303-2}.

\bibitem[Lin(1989)]{lin1989concordance}
Lawrence I-Kuei Lin.
\newblock A concordance correlation coefficient to evaluate reproducibility.
\newblock \emph{Biometrics}, 45\penalty0 (1):\penalty0 255--268, 1989.

\bibitem[Liu et~al.(2023)Liu, Chen, Yuan, Mei, Liu, Mandic, Wang, and
  Plumbley]{liu2023audioldm}
Haohe Liu et~al.
\newblock {AudioLDM}: Text-to-audio generation with latent diffusion models.
\newblock In \emph{International Conference on Machine Learning (ICML)}, 2023.

\bibitem[Liu et~al.(2025)Liu, He, Jin, Zheng, Dong, Zhang, Huang, He, Li, Chen,
  Qiao, Ouyang, Zhao, and Liu]{liu2025shotbench}
Hongbo Liu et~al.
\newblock {ShotBench}: Expert-level cinematic understanding in vision-language
  models.
\newblock In \emph{Advances in Neural Information Processing Systems
  (NeurIPS)}, 2025.

\bibitem[Loshchilov and Hutter(2019)]{loshchilov2019decoupled}
Ilya Loshchilov and Frank Hutter.
\newblock Decoupled weight decay regularization.
\newblock In \emph{International Conference on Learning Representations
  (ICLR)}, 2019.

\bibitem[Lowe(2004)]{lowe2004distinctive}
David~G. Lowe.
\newblock Distinctive image features from scale-invariant keypoints.
\newblock \emph{International Journal of Computer Vision}, 60\penalty0
  (2):\penalty0 91--110, 2004.

\bibitem[Lu et~al.(2025{\natexlab{a}})Lu, Nie, Xue, Cui, Li, Zhang, and
  Wen]{lu2025cogreader}
Wentao Lu et~al.
\newblock Brain-inspired {fMRI}-to-text decoding via incremental and wrap-up
  language modeling.
\newblock In \emph{Advances in Neural Information Processing Systems
  (NeurIPS)}, 2025{\natexlab{a}}.

\bibitem[Lu et~al.(2025{\natexlab{b}})Lu, Du, Wang, Zhu, Jiang, Li, and
  He]{lu2024mindanimator}
Yizhuo Lu et~al.
\newblock {Animate Your Thoughts}: Reconstruction of dynamic natural vision
  from human brain activity.
\newblock In \emph{ICLR}, 2025{\natexlab{b}}.
\newblock arXiv:2405.03280.

\bibitem[Luo et~al.(2024)Luo, Henderson, Tarr, and Wehbe]{luo2024brainscuba}
Andrew~F. Luo, Margaret~M. Henderson, Michael~J. Tarr, and Leila Wehbe.
\newblock {BrainSCUBA}: Fine-grained natural language captions of visual cortex
  selectivity.
\newblock In \emph{International Conference on Learning Representations
  (ICLR)}, 2024.

\bibitem[Mayo et~al.(2024)Mayo, Wang, Harbin, Alabdulkareem, Shaw, Katz, and
  Barbu]{mayo2024brainbits}
David Mayo et~al.
\newblock {BrainBits}: How much of the brain are generative reconstruction
  methods using?
\newblock In \emph{Advances in Neural Information Processing Systems
  (NeurIPS)}, 2024.

\bibitem[Miyawaki et~al.(2008)Miyawaki, Uchida, Yamashita, Sato, Morito,
  Tanabe, Sadato, and Kamitani]{miyawaki2008visual}
Yoichi Miyawaki et~al.
\newblock Visual image reconstruction from human brain activity using a
  combination of multiscale local image decoders.
\newblock \emph{Neuron}, 60\penalty0 (5):\penalty0 915--929, 2008.

\bibitem[Monti et~al.(2010)Monti, Vanhaudenhuyse, Coleman, Boly, Pickard,
  Tshibanda, Owen, and Laureys]{monti2010willful}
Martin~M. Monti et~al.
\newblock Willful modulation of brain activity in disorders of consciousness.
\newblock \emph{New England Journal of Medicine}, 362\penalty0 (7):\penalty0
  579--589, 2010.

\bibitem[Moussa and Toneva(2026)]{moussa2026rabbit}
Omer Moussa and Mariya Toneva.
\newblock {RABBiT}: Rapidly adaptive {BOLD} foundation model via brain-tuning
  for accurate zero-shot and few-shot prediction of speech-elicited responses
  in the brain.
\newblock In \emph{Advances in Neural Information Processing Systems
  (NeurIPS)}, 2026.

\bibitem[Mur-Labadia et~al.(2026)Mur-Labadia, Muckley, Bar,
  et~al.]{murlabadia2026vjepa21}
Lorenzo Mur-Labadia et~al.
\newblock {V-JEPA} 2.1: Unlocking dense features in video self-supervised
  learning.
\newblock \emph{arXiv preprint arXiv:2603.14482}, 2026.

\bibitem[Naselaris et~al.(2009)Naselaris, Prenger, Kay, Oliver, and
  Gallant]{naselaris2009bayesian}
T.~Naselaris, R.~J. Prenger, K.~N. Kay, M.~Oliver, and J.~L. Gallant.
\newblock {Bayesian reconstruction of natural images from human brain
  activity}.
\newblock \emph{Neuron}, 63\penalty0 (6):\penalty0 902--915, 2009.

\bibitem[Naselaris et~al.(2011)Naselaris, Kay, Nishimoto, and
  Gallant]{naselaris2011encoding}
T.~Naselaris, K.~N. Kay, S.~Nishimoto, and J.~L. Gallant.
\newblock {Encoding and decoding in f{MRI}}.
\newblock \emph{NeuroImage}, 56\penalty0 (2):\penalty0 400--410, 2011.

\bibitem[Nishimoto et~al.(2011)Nishimoto, Vu, Naselaris, Benjamini, Yu, and
  Gallant]{nishimoto2011reconstructing}
Shinji Nishimoto et~al.
\newblock {Reconstructing visual experiences from brain activity evoked by
  natural movies}.
\newblock \emph{Current Biology}, 21\penalty0 (19):\penalty0 1641--1646, 2011.

\bibitem[Norman et~al.(2006)Norman, Polyn, Detre, and Haxby]{norman2006beyond}
Kenneth~A. Norman, Sean~M. Polyn, Greg~J. Detre, and James~V. Haxby.
\newblock Beyond mind-reading: multi-voxel pattern analysis of {fMRI} data.
\newblock \emph{Trends in Cognitive Sciences}, 10\penalty0 (9):\penalty0
  424--430, 2006.

\bibitem[Norman-Haignere et~al.(2015)Norman-Haignere, Kanwisher, and
  McDermott]{normanhaignere2015distinct}
Sam Norman-Haignere, Nancy~G. Kanwisher, and Josh~H. McDermott.
\newblock Distinct cortical pathways for music and speech revealed by
  hypothesis-free voxel decomposition.
\newblock \emph{Neuron}, 88\penalty0 (6):\penalty0 1281--1296, 2015.

\bibitem[Oquab et~al.(2023)Oquab, Darcet, Moutakanni, Vo, Szafraniec, Khalidov,
  Fernandez, Haziza, Massa, El-Nouby, et~al.]{oquab2023dinov2}
M.~Oquab et~al.
\newblock {{DINOv2}: Learning robust visual features without supervision}.
\newblock \emph{Transactions on Machine Learning Research}, 2023.

\bibitem[Ortega~Caro et~al.(2024)]{caro2024brainlm}
Josue Ortega~Caro et~al.
\newblock {BrainLM}: A foundation model for brain activity recordings.
\newblock In \emph{International Conference on Learning Representations
  (ICLR)}, 2024.

\bibitem[Owen et~al.(2006)Owen, Coleman, Boly, Davis, Laureys, and
  Pickard]{owen2006detecting}
Adrian~M. Owen et~al.
\newblock Detecting awareness in the vegetative state.
\newblock \emph{Science}, 313\penalty0 (5792):\penalty0 1402, 2006.

\bibitem[Ozcelik and VanRullen(2023)]{ozcelik2023brain}
F.~Ozcelik and R.~VanRullen.
\newblock {Natural scene reconstruction from f{MRI} signals using generative
  latent diffusion}.
\newblock \emph{Scientific Reports}, 13\penalty0 (1):\penalty0 15666, 2023.

\bibitem[Pallier et~al.(2011)Pallier, Devauchelle, and
  Dehaene]{pallier2011cortical}
Christophe Pallier, Anne-Dominique Devauchelle, and Stanislas Dehaene.
\newblock Cortical representation of the constituent structure of sentences.
\newblock \emph{Proceedings of the National Academy of Sciences}, 108\penalty0
  (6):\penalty0 2522--2527, 2011.

\bibitem[Papineni et~al.(2002)Papineni, Roukos, Ward, and
  Zhu]{papineni2002bleu}
Kishore Papineni, Salim Roukos, Todd Ward, and Wei-Jing Zhu.
\newblock {BLEU}: a method for automatic evaluation of machine translation.
\newblock In \emph{Proceedings of the 40th Annual Meeting of the Association
  for Computational Linguistics (ACL)}, pages 311--318, 2002.

\bibitem[Park et~al.(2025)Park, Tsukamoto, Tanaka, and
  Kamitani]{park2025natural}
Jong-Yun Park, Mitsuaki Tsukamoto, Misato Tanaka, and Yukiyasu Kamitani.
\newblock Natural sounds can be reconstructed from human neuroimaging data
  using deep neural network representation.
\newblock \emph{PLoS Biology}, 23\penalty0 (7):\penalty0 e3003293, 2025.
\newblock \doi{10.1371/journal.pbio.3003293}.

\bibitem[Pasley et~al.(2012)Pasley, David, Mesgarani, Flinker, Shamma, Crone,
  Knight, and Chang]{pasley2012reconstructing}
Brian~N. Pasley et~al.
\newblock Reconstructing speech from human auditory cortex.
\newblock \emph{PLoS Biology}, 10\penalty0 (1):\penalty0 e1001251, 2012.

\bibitem[{Qwen Team}(2025)]{qwen2025qwen3vl}
{Qwen Team}.
\newblock {Qwen3-VL} technical report.
\newblock \emph{arXiv preprint arXiv:2511.21631}, 2025.

\bibitem[Radford et~al.(2021)Radford, Kim, Hallacy, Ramesh, Goh, Agarwal,
  Sastry, Askell, Mishkin, Clark, et~al.]{radford2021learning}
A.~Radford et~al.
\newblock {Learning transferable visual models from natural language
  supervision}.
\newblock In \emph{ICML}, 2021.

\bibitem[Raugel et~al.(2025)Raugel, Rapin, d'Ascoli, Wyart, and
  King]{raugel2025scaling}
Jos{\'e}phine Raugel, J{\'e}r{\'e}my Rapin, St{\'e}phane d'Ascoli, Valentin
  Wyart, and Jean-R{\'e}mi King.
\newblock Scaling and context steer {LLMs} along the same computational path as
  the human brain.
\newblock In \emph{Advances in Neural Information Processing Systems}, 2025.

\bibitem[Raugel et~al.(2026)Raugel, Szafraniec, Vo, Couprie, Rapin, d'Ascoli,
  Labatut, Bojanowski, Wyart, and King]{raugel2025disentangling}
Jos{\'e}phine Raugel et~al.
\newblock Disentangling the factors of convergence between brains and {DINOv3}.
\newblock In \emph{International Conference on Learning Representations
  (ICLR)}, 2026.
\newblock arXiv:2508.18226.

\bibitem[Rauschecker and Scott(2009)]{rauschecker2009maps}
Josef~P. Rauschecker and Sophie~K. Scott.
\newblock Maps and streams in the auditory cortex: nonhuman primates illuminate
  human speech processing.
\newblock \emph{Nature Neuroscience}, 12\penalty0 (6):\penalty0 718--724, 2009.

\bibitem[Reddy et~al.(2010)Reddy, Tsuchiya, and Serre]{reddy2010reading}
Leila Reddy, Naotsugu Tsuchiya, and Thomas Serre.
\newblock Reading the mind's eye: decoding category information during mental
  imagery.
\newblock \emph{NeuroImage}, 50\penalty0 (2):\penalty0 818--825, 2010.

\bibitem[Reimers and Gurevych(2019)]{reimers2019sentencebert}
N.~Reimers and I.~Gurevych.
\newblock {Sentence-BERT: Sentence embeddings using Siamese BERT-networks}.
\newblock In \emph{EMNLP-IJCNLP}, 2019.

\bibitem[Santoro et~al.(2017)Santoro, Moerel, De~Martino, Valente, Ugurbil,
  Yacoub, and Formisano]{santoro2017reconstructing}
Roberta Santoro et~al.
\newblock Reconstructing the spectrotemporal modulations of real-life sounds
  from {fMRI} response patterns.
\newblock \emph{Proceedings of the National Academy of Sciences}, 114\penalty0
  (18):\penalty0 4799--4804, 2017.
\newblock \doi{10.1073/pnas.1617622114}.

\bibitem[Scotti et~al.(2023)Scotti, Banerjee, Goode, Shabalin, Nguyen, Cohen,
  Dempster, Verlinde, Yundler, Weisberg, Norman, and
  Abraham]{scotti2024mindeye}
Paul~S. Scotti et~al.
\newblock {Reconstructing the mind's eye: f{MRI}-to-image with contrastive
  learning and diffusion priors}.
\newblock In \emph{Advances in Neural Information Processing Systems},
  volume~36, 2023.

\bibitem[Scotti et~al.(2024)Scotti, Tripathy, Torrico, Kneeland, Chen, Narang,
  Santhirasegaran, Xu, Naselaris, Norman, and Abraham]{scotti2024mindeye2}
Paul~S. Scotti et~al.
\newblock {{MindEye2}: Shared-subject models enable f{MRI}-to-image with 1 hour
  of data}.
\newblock In \emph{ICML}, 2024.

\bibitem[Selvaraju et~al.(2017)Selvaraju, Cogswell, Das, Vedantam, Parikh, and
  Batra]{selvaraju2017grad}
Ramprasaath~R. Selvaraju et~al.
\newblock Grad-{CAM}: Visual explanations from deep networks via gradient-based
  localization.
\newblock In \emph{Proceedings of the IEEE International Conference on Computer
  Vision (ICCV)}, pages 618--626, 2017.

\bibitem[Shen et~al.(2019)Shen, Dwivedi, Majima, Horikawa, and
  Kamitani]{shen2019deep}
G.~Shen, K.~Dwivedi, K.~Majima, T.~Horikawa, and Y.~Kamitani.
\newblock {End-to-end deep image reconstruction from human brain activity}.
\newblock \emph{Frontiers in Computational Neuroscience}, 13:\penalty0 21,
  2019.

\bibitem[Shirakawa et~al.(2025)Shirakawa, Nagano, Tanaka, Aoki, Muraki, Majima,
  and Kamitani]{shirakawa2024spurious}
Ken Shirakawa et~al.
\newblock Spurious reconstruction from brain activity.
\newblock \emph{Neural Networks}, 190:\penalty0 107515, 2025.
\newblock \doi{10.1016/j.neunet.2025.107515}.

\bibitem[Sim{\'e}oni et~al.(2025)Sim{\'e}oni, Vo, Seitzer, Baldassarre, Oquab,
  et~al.]{simeoni2025dinov3}
Oriane Sim{\'e}oni et~al.
\newblock {DINOv3}.
\newblock \emph{arXiv preprint arXiv:2508.10104}, 2025.

\bibitem[Song et~al.(2020)Song, Tan, Qin, Lu, and Liu]{song2020mpnet}
K.~Song, X.~Tan, T.~Qin, J.~Lu, and T.-Y. Liu.
\newblock {MPNet: Masked and permuted pre-training for language understanding}.
\newblock In \emph{NeurIPS}, 2020.

\bibitem[Takagi and Nishimoto(2023)]{takagi2023high}
Yu~Takagi and Shinji Nishimoto.
\newblock {High-resolution image reconstruction with latent diffusion models
  from human brain activity}.
\newblock In \emph{CVPR}, 2023.

\bibitem[Tang et~al.(2023)Tang, LeBel, Jain, and Huth]{tang2023semantic}
J.~Tang, A.~LeBel, S.~Jain, and A.~G. Huth.
\newblock {Semantic reconstruction of continuous language from non-invasive
  brain recordings}.
\newblock \emph{Nature Neuroscience}, 26\penalty0 (5):\penalty0 858--866, 2023.

\bibitem[Tang and Huth(2025)]{tang2025semantic}
Jerry Tang and Alexander~G. Huth.
\newblock Semantic language decoding across participants and stimulus
  modalities.
\newblock \emph{Current Biology}, 35\penalty0 (5):\penalty0 1023--1032.e6,
  2025.
\newblock \doi{10.1016/j.cub.2025.01.024}.

\bibitem[Thomas et~al.(2022)Thomas, R\'{e}, and Poldrack]{thomas2022self}
A.~W. Thomas, C.~R\'{e}, and R.~A. Poldrack.
\newblock {Self-supervised learning of brain dynamics from broad neuroimaging
  data}.
\newblock In \emph{NeurIPS}, 2022.

\bibitem[Tong et~al.(2022)Tong, Song, Wang, and Wang]{tong2022videomae}
Zhan Tong, Yibing Song, Jue Wang, and Limin Wang.
\newblock {VideoMAE}: Masked autoencoders are data-efficient learners for
  self-supervised video pre-training.
\newblock In \emph{NeurIPS}, 2022.
\newblock arXiv:2203.12602.

\bibitem[Tuckute et~al.(2024)Tuckute, Sathe, Srikant, Taliaferro, Wang,
  Schrimpf, Kay, and Fedorenko]{tuckute2024driving}
Greta Tuckute et~al.
\newblock Driving and suppressing the human language network using large
  language models.
\newblock \emph{Nature Human Behaviour}, 8\penalty0 (3):\penalty0 544--561,
  2024.

\bibitem[Van~Essen et~al.(2013)Van~Essen, Smith, Barch, Behrens, Yacoub, and
  Ugurbil]{hcp7tmovies}
David~C. Van~Essen et~al.
\newblock {The WU-Minn Human Connectome Project: An overview}.
\newblock \emph{NeuroImage}, 80:\penalty0 62--79, 2013.

\bibitem[Vyas et~al.(2025)Vyas, Chang, Yang, Huang, Gao, Richter, Chen, Le,
  Doll{\'a}r, Feichtenhofer, Lee, and Hsu]{vyas2025pushing}
Apoorv Vyas et~al.
\newblock Pushing the frontier of audiovisual perception with large-scale
  multimodal correspondence learning.
\newblock \emph{arXiv preprint arXiv:2512.19687}, 2025.

\bibitem[Wang et~al.(2026)Wang, Jiang, Peng, Li, et~al.]{wang2026neurostorm}
Cheng Wang et~al.
\newblock Towards a general-purpose foundation model for functional {MRI}
  analysis.
\newblock \emph{Nature Biomedical Engineering}, 2026.
\newblock \doi{10.1038/s41551-026-01666-y}.

\bibitem[Wang et~al.(2022)Wang, Yan, Huang, Li, Wang, Fan, Sheng, Liu, Li, and
  Chen]{wang2022reconstructing}
Chong Wang et~al.
\newblock Reconstructing rapid natural vision with {fMRI}-conditional video
  generative adversarial network.
\newblock \emph{Cerebral Cortex}, 32\penalty0 (20), 2022.
\newblock \doi{10.1093/cercor/bhab498}.

\bibitem[Wang et~al.(2023)Wang, Fu, Du, et~al.]{wang2023scientific}
Hanchen Wang et~al.
\newblock Scientific discovery in the age of artificial intelligence.
\newblock \emph{Nature}, 620\penalty0 (7972):\penalty0 47--60, 2023.
\newblock \doi{10.1038/s41586-023-06221-2}.

\bibitem[Wang et~al.(2025)Wang, Zhang, Wang, Huang, and Li]{wang2025neurons}
Haonan Wang, Qixiang Zhang, Lehan Wang, Xuanqi Huang, and Xiaomeng Li.
\newblock {NEURONS}: Emulating the human visual cortex improves fidelity and
  interpretability in f{MRI}-to-video reconstruction.
\newblock In \emph{Proceedings of the IEEE/CVF International Conference on
  Computer Vision (ICCV)}, 2025.
\newblock arXiv:2503.11167.

\bibitem[Wang et~al.(2004)Wang, Bovik, Sheikh, and Simoncelli]{wang2004image}
Zhou Wang, Alan~C. Bovik, Hamid~R. Sheikh, and Eero~P. Simoncelli.
\newblock Image quality assessment: from error visibility to structural
  similarity.
\newblock \emph{IEEE Transactions on Image Processing}, 13\penalty0
  (4):\penalty0 600--612, 2004.

\bibitem[Wei et~al.(2026)Wei, Ma, Gao, Wang, Zhang, Gong, Tan, Yuan, and
  Shan]{wei2026cineneuron}
Yujie Wei et~al.
\newblock Bridging brain and semantics: A hierarchical framework for
  semantically enhanced {fMRI}-to-video reconstruction.
\newblock In \emph{IEEE/CVF Conference on Computer Vision and Pattern
  Recognition (CVPR)}, 2026.
\newblock arXiv:2605.14569.

\bibitem[Wen et~al.(2018)Wen, Shi, Zhang, Lu, Cao, and Liu]{wen2018neural}
Haiguang Wen et~al.
\newblock {Neural encoding and decoding with deep learning for dynamic natural
  vision}.
\newblock \emph{Cerebral Cortex}, 28\penalty0 (12):\penalty0 4136--4160, 2018.

\bibitem[Wu et~al.(2023)Wu, Chen, Zhang, Hui, Berg-Kirkpatrick, and
  Dubnov]{wu2023clap}
Yusong Wu et~al.
\newblock Large-scale contrastive language-audio pretraining with feature
  fusion and keyword-to-caption augmentation.
\newblock In \emph{IEEE International Conference on Acoustics, Speech and
  Signal Processing (ICASSP)}, 2023.

\bibitem[Xi et~al.(2023)Xi, Zhao, Wang, Liu, Qin, and Liu]{xi2023unicorn}
Nuwa Xi et~al.
\newblock {UniCoRN}: Unified cognitive signal {ReconstructioN} bridging
  cognitive signals and human language.
\newblock In \emph{Proceedings of the 61st Annual Meeting of the Association
  for Computational Linguistics (ACL)}, 2023.

\bibitem[Xia et~al.(2024)Xia, de~Charette, Oztireli, and Xue]{xia2024umbrae}
Weihao Xia, Raoul de~Charette, Cengiz Oztireli, and Jing-Hao Xue.
\newblock {UMBRAE}: Unified multimodal brain decoding.
\newblock In \emph{European Conference on Computer Vision (ECCV)}, 2024.

\bibitem[Xu et~al.(2025)Xu, Guo, He, Hu, He, Bai, Chen, Wang, Fan, Dang, Zhang,
  Wang, Chu, and Lin]{xu2025qwen25omni}
Jin Xu et~al.
\newblock {Qwen2.5-Omni} technical report.
\newblock \emph{arXiv preprint arXiv:2503.20215}, 2025.

\bibitem[Yamins et~al.(2014)Yamins, Hong, Cadieu, Solomon, Seibert, and
  DiCarlo]{yamins2014performance}
Daniel L.~K. Yamins et~al.
\newblock Performance-optimized hierarchical models predict neural responses in
  higher visual cortex.
\newblock \emph{Proceedings of the National Academy of Sciences}, 111\penalty0
  (23):\penalty0 8619--8624, 2014.

\bibitem[Yang et~al.(2026)Yang, Yang, Li, Zhang, Pang, and
  Song]{yang2026semvideo}
Minghan Yang et~al.
\newblock {SemVideo}: Reconstructs what you watch from brain activity via
  hierarchical semantic guidance.
\newblock In \emph{Proceedings of the IEEE/CVF Conference on Computer Vision
  and Pattern Recognition (CVPR)}, 2026.
\newblock arXiv:2602.21819.

\bibitem[Ye et~al.(2025)Ye, Ai, Liu, de~Rijke, Zhang, Lioma, and
  Ruotsalo]{ye2025generative}
Ziyi Ye et~al.
\newblock Generative language reconstruction from brain recordings.
\newblock \emph{Communications Biology}, 8:\penalty0 346, 2025.
\newblock \doi{10.1038/s42003-025-07731-7}.

\bibitem[Yeung et~al.(2025)Yeung, Luo, Sarch, Henderson, Ramanan, and
  Tarr]{yeung2025brainnrds}
Jacob Yeung et~al.
\newblock Reanimating images using neural representations of dynamic stimuli.
\newblock In \emph{Proceedings of the IEEE/CVF Conference on Computer Vision
  and Pattern Recognition (CVPR)}, 2025.
\newblock arXiv:2406.02659.

\bibitem[Yin et~al.(2026)Yin, Ye, and Li]{yin2026predft}
Congchi Yin, Ziyi Ye, and Piji Li.
\newblock Language reconstruction with brain predictive coding from {fMRI}
  data.
\newblock In \emph{Proceedings of the 64th Annual Meeting of the Association
  for Computational Linguistics (Volume 1: Long Papers)}, 2026.
\newblock \doi{10.18653/v1/2026.acl-long.949}.

\bibitem[Yuste et~al.(2017)Yuste, Goering, et~al.]{yuste2017four}
Rafael Yuste et~al.
\newblock Four ethical priorities for neurotechnologies and {AI}.
\newblock \emph{Nature}, 551:\penalty0 159--163, 2017.

\bibitem[Zeki et~al.(1991)Zeki, Watson, Lueck, Friston, Kennard, and
  Frackowiak]{zeki1991direct}
Semir Zeki et~al.
\newblock A direct demonstration of functional specialization in human visual
  cortex.
\newblock \emph{Journal of Neuroscience}, 11\penalty0 (3):\penalty0 641--649,
  1991.

\bibitem[Zellers et~al.(2022)Zellers, Lu, Lu, Yu, Zhao, Salehi, Kusupati,
  Hessel, Farhadi, and Choi]{zellers2022merlotreserve}
Rowan Zellers et~al.
\newblock {MERLOT Reserve}: Neural script knowledge through vision and language
  and sound.
\newblock In \emph{Proceedings of the IEEE/CVF Conference on Computer Vision
  and Pattern Recognition (CVPR)}, 2022.

\bibitem[Zhai et~al.(2023)Zhai, Mustafa, Kolesnikov, and
  Beyer]{zhai2023sigmoid}
Xiaohua Zhai, Basil Mustafa, Alexander Kolesnikov, and Lucas Beyer.
\newblock Sigmoid loss for language image pre-training.
\newblock In \emph{Proceedings of the IEEE/CVF International Conference on
  Computer Vision (ICCV)}, 2023.

\bibitem[Zhang et~al.(2020)Zhang, Kishore, Wu, Weinberger, and
  Artzi]{zhang2020bertscore}
Tianyi Zhang, Varsha Kishore, Felix Wu, Kilian~Q. Weinberger, and Yoav Artzi.
\newblock {BERTScore}: Evaluating text generation with {BERT}.
\newblock In \emph{International Conference on Learning Representations
  (ICLR)}, 2020.

\bibitem[Zhao et~al.(2024)Zhao, Sun, Wang, Ye, Zhang, and
  Zong]{zhao2024mapguide}
Xinpei Zhao et~al.
\newblock {MapGuide}: A simple yet effective method to reconstruct continuous
  language from brain activities.
\newblock In \emph{Proceedings of NAACL-HLT (Long Papers)}, 2024.

\bibitem[Zheng et~al.(2023)Zheng, Chiang, Sheng, Zhuang, Wu, Zhuang, Lin, Li,
  Li, Xing, Zhang, Gonzalez, and Stoica]{zheng2023judging}
Lianmin Zheng et~al.
\newblock Judging {LLM-as-a-Judge} with {MT-Bench} and {Chatbot Arena}.
\newblock In \emph{Advances in Neural Information Processing Systems (Datasets
  and Benchmarks Track)}, volume~36, 2023.

\end{thebibliography}

\clearpage
\begingroup
\renewcommand{\figurename}{Extended Data Fig.}
\renewcommand{\thefigure}{\arabic{figure}}
\makeatletter\@ifundefined{theHfigure}{}{\renewcommand{\theHfigure}{ED\arabic{figure}}}\makeatother
\setcounter{figure}{0}
\begin{figure}[!htbp]
\centering
\includegraphics[width=\linewidth]{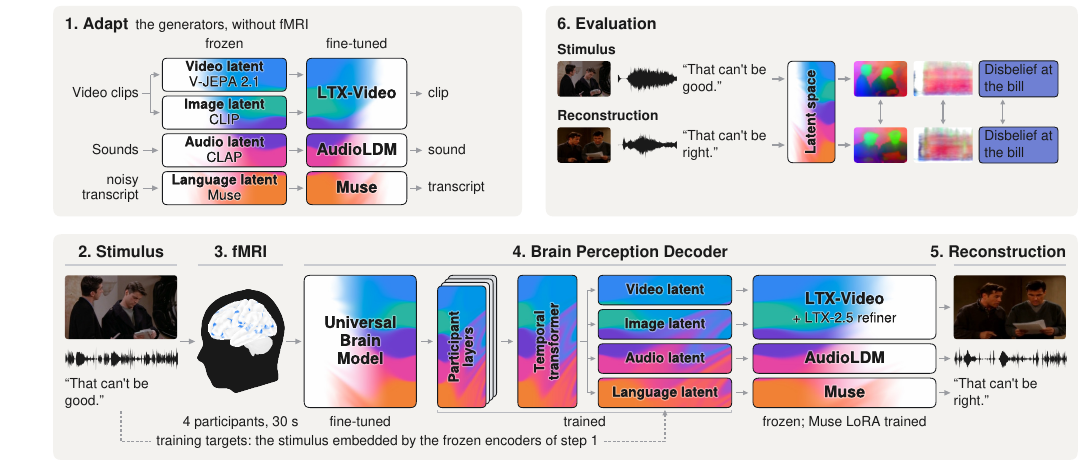}
\caption{\textbf{Architecture of Brain Perception Decoder.} \textbf{1}, Before
decoding, the generators are fine-tuned without fMRI, conditioned on the latent
representations that frozen pretrained encoders compute from video clips (V-JEPA~2.1,
video; CLIP, image), sounds (CLAP) and language (Muse). \textbf{2--5}, A 20-TR (29.8\,s)
window of fMRI (four participants) passes through Universal Brain Model
(fine-tuned), participant-specific layers and a temporal transformer (trained), which
predict the video, image, audio and language latents; these condition LTX-Video (refined by
LTX-2.5), AudioLDM (both frozen) and Muse (LoRA trained with the decoder). Training
targets: the stimulus embedded by the frozen encoders of step 1. \textbf{6}, Stimulus and
reconstruction are compared in the latent spaces of frozen networks: DINOv3 maps of the
frames, PE-A-Frame features of the sound and concepts shared by the true and decoded language. Colours, latent
representations; white, pixels, waveforms and words.}
\label{fig:architecture}
\end{figure}
\clearpage
\endgroup

\clearpage
\beginappendix
\renewcommand{\thefigure}{S\arabic{figure}}
\renewcommand{\thetable}{S\arabic{table}}\setcounter{table}{0}
\makeatletter\@ifundefined{theHfigure}{}{\renewcommand{\theHfigure}{S\arabic{figure}}}\makeatother
\setcounter{figure}{0}

This Appendix complements the Methods and Results of the main text. Its sections are:

\smallskip\noindent\emph{Supplementary Methods}
\begin{description}
\item[\ref{sec:methods_generators}~Generator adaptation.]
\item[\ref{sec:methods_decoding}~Brain Perception Decoder pipeline.]
\item[\ref{app:splits}~Train and test splits.]
\item[\ref{app:baselines}~Baselines.]
\item[\ref{app:metrics}~Evaluation metrics.]
\item[\ref{app:analyses}~Analysis methods.]
\item[\ref{app:statistics}~Statistics and reproducibility.]
\end{description}

\noindent\emph{Supplementary Results}
\begin{description}
\item[\ref{app:retrieval_results}~Reconstruction by retrieval examples.]
\item[\ref{app:clusters}~Organization of decoded latents.]
\item[\ref{app:sessionsplit}~Session-level split.]
\item[\ref{app:bleu}~BLEU-1 metric.]
\item[\ref{app:examples}~Additional reconstruction examples.]
\item[\ref{app:concepts}~All tested concepts.]
\item[\ref{app:ablations}~Ablations in distribution.]
\end{description}

\section*{Supplementary Methods}

\section{Generator adaptation}\label{sec:methods_generators}
Before decoding, the video, audio and language generators were adapted to be conditioned on the latent representations of the stimulus predicted by Brain Perception Decoder. This adaptation used stimulus data only, without fMRI.

\paragraph{Video.} We adapted LTX-Video 2B (v0.9.6-dev)~\citep{hacohen2024ltx} to generate 49-frame
clips at 768$\times$448 conditioned on visual latents instead of text: the V-JEPA~2.1 tokens of
the clip (8 tokens of 1{,}024 dimensions from 16 frames, averaged over space and scaled to zero
mean and unit variance per sample) and the CLIP ViT-L/14 tokens of its first and last frames
(2$\times$257 tokens of 768 dimensions). An attention-free projector mapped these tokens, with
learned position and segment embeddings, to the transformer's 4{,}096-dimensional conditioning
space; only the projector and the cross-attention layers were trained. Training used clips of
YT-Temporal-1B~\citep{zellers2022merlotreserve}, the flow-matching objective with shifted
logit-normal timesteps, 10\% conditioning dropout for classifier-free guidance, and AdamW
(learning rate $10^{-4}$, 500 warm-up steps, bf16); to make the generator robust to decoding
errors, Gaussian noise ($\sigma=0.6$) was added to the conditioning latents for the last 20\% of
steps. We removed from YT-Temporal-1B the 110{,}555 segments (0.05\%) containing excerpts of
\emph{Friends} or of the four films, found by matching stimulus frames to the first frame of
each segment (Perception Encoder~\citep{bolya2025perception} cosine similarity of at least 0.85,
confirmed by at least 25 SIFT keypoint matches~\citep{lowe2004distinctive} under
RANSAC~\citep{fischler1981random}) and stimulus transcripts to YouTube captions (chains of
episode-specific five-word sequences covering at least 30 words).

\paragraph{Audio.} We adapted AudioLDM (\texttt{cvssp/audioldm-s-full-v2})~\citep{liu2023audioldm} to be conditioned on a sequence of CLAP latents, one per TR, instead of a single one: in each residual block of the UNet, the conditioning projection of the CLAP tokens, interpolated in time onto the latent frames, is added to the features. No parameter is added, and the VAE, vocoder and CLAP encoder are frozen. Training used the soundtracks of 30{,}000 Kinetics-700 clips~\citep{carreira2019short}. The UNet (185M parameters) was trained with the noise-prediction loss of AudioLDM, dropping the conditioning sequence for 10\% of the samples, with AdamW, for 5{,}000 updates of 128 samples in bf16.

\paragraph{Language.} We adapted Muse Glimmer 30B to write a transcript from noisy versions of its own hidden states (depths 0, 0.5 and 0.71, summed over the words of each 0.5-s bin), which mimic the
language latents that our decoder predicts from fMRI. To do so, we trained a rank-16 LoRA
adapter~\citep{hu2022lora} of the frozen model on 5{,}000 windows of a text dataset.

\section{Brain Perception Decoder pipeline}\label{sec:methods_decoding}

Brain Perception Decoder predicts the latent representations of the stimulus from a
20-TR (29.8\,s) window of fMRI and renders them with the generators adapted beforehand (Extended
Data Fig.~\ref{fig:architecture}, steps~2--5). We describe its components, its training and the generation of reconstructions.

\paragraph{Architecture.}

Extended Data Fig.~\ref{fig:architecture} details the decoder summarized in
Fig.~\ref{fig:method}a. Its input is a window of
30\,s of cortical fMRI (59{,}412 fsLR grayordinates).

\begin{itemize}
    \item \textbf{Brain Decoder.} The fMRI of each TR is encoded by an fMRI-only version of
Universal Brain Model~\citep{banville2026universal} (base size: a 12-layer transformer of
width 768), pretrained by masked reconstruction (90\% of tokens masked) on resting-state and
task fMRI of the Human Connectome Project~\citep{hcp7tmovies}, shared across participants
and fine-tuned with the decoder. It reads the 59{,}412 cortical grayordinates of the fsLR CIFTI data as 360
tokens, one per area of the HCP-MMP1.0 parcellation~\citep{glasser2016multi}. Its output is then mapped by a participant-specific linear readout to a 1{,}024-dimensional vector.
The encoding of one participant, or the mean of the four participants' encodings, is
then processed by a temporal transformer shared across participants (6 layers),
which outputs one 1{,}024-dimensional vector per TR informed by the whole window.
\item \textbf{Output heads.} For each TR, a linear layer followed by a flow-matching
prior produces the V-JEPA~2.1 latent (8 tokens of 1{,}024 dimensions), the CLIP latent of one frame (257 tokens of 768 dimensions) and the CLAP latent (512
dimensions). For language, a projector produces two soft tokens per second (60 tokens
of 1{,}024 dimensions per window). During training, contrastive heads align
decoded and true latents for V-JEPA~2.1, CLIP, CLAP and language.
\end{itemize}

\paragraph{Training procedure.} During training, each window is decoded, with
probability 0.5, from the encodings of one participant chosen at random, and otherwise
from the average of the encodings of the four participants, who watched the same stimuli
(for chunks presented twice, both viewings were averaged). The flow-matching priors are
trained with the flow-matching loss (weight 30 each), conditioned on the head outputs,
which were dropped for 20\% of the samples to allow classifier-free guidance. The
contrastive heads aligned decoded and true windows with a CLIP loss. The language head losses serve
three purposes. (i) Alignment: the 60 tokens of the language head are matched with the language
latents of their bins at each of the three depths (losses then averaged over depths) by (a) a contrastive loss on averages over chunks of the window, (b) SigLIP losses~\citep{zhai2023sigmoid} pairing each soft token with the language latent of its own 0.5-s bin (weight 2) and (c) a one-layer probe against the input word embeddings (weight 1). (ii) Reconstruction: the reconstruction head
is trained to output these latents (mean-squared error, weight 1). (iii) Generation: Muse
Glimmer 30B is trained to generate the heard words from the prompt (cross-entropy, weight
1; semantic loss on 8-token windows, weight 0.1), with 80\% of the heard tokens at its
input replaced by a learned mask token, so that generation relies on the prompt; only its
low-rank adapters are trained (LoRA~\citep{hu2022lora}; rank 16, $\alpha=8$, dropout 0.3),
initialized from the adapter trained during generator adaptation.

All trainable parameters were trained jointly with AdamW~\citep{loshchilov2019decoupled}, with learning rates of $2\times10^{-4}$ for contrastive heads and priors,
$10^{-4}$ for Universal Brain Model, the participant-specific layers, the temporal transformer and
the language head, and $2\times10^{-5}$ for the adapters of Muse Glimmer 30B; weight decay 0.01
(0.05 for the language head and the adapters; none on biases and normalization layers); a
one-cycle schedule with 10\% warm-up; 50 epochs; bf16 mixed precision. Each model was trained on 8 NVIDIA H100 GPUs in about 15\,h.

\paragraph{Reconstruction.} At test, each participant's fMRI was decoded alone
(individual decoding), from the first viewing of each chunk; where stated, the four
participants' encodings were averaged instead (group decoding). The flow-matching priors were sampled with 20 Euler steps and classifier-free guidance 3.5, and the predicted latents were rendered as follows.
\begin{itemize}
\item \textbf{Video.} For each TR, the adapted LTX-Video generated one 49-frame clip (50
steps, guidance 6) conditioned on the decoded V-JEPA~2.1 latent of that TR and on the
decoded CLIP latents of that TR and of the next one, as first- and last-frame anchors. The 20 clips of a window were then refined into a single 20-TR (29.8\,s) video with distilled LTX-2.5~\citep{hacohen2026ltx2} (8
steps, no guidance), in rolling windows of 8 clips with a stride of 6, each carrying the
generated end of the previous window as context and guided by a caption of its newly
generated clips written by Qwen3-VL-30B-A3B~\citep{qwen2025qwen3vl}. The refinement
therefore never accesses the stimulus.
\item \textbf{Audio.} The adapted AudioLDM generated 16-kHz sound from the 20 decoded
CLAP latents of a window, denoising overlapping 6-TR (8.94\,s) windows (stride of about 5\,s) whose
noise predictions were blended before each shared DDIM step (50 steps, guidance 2.5), so
that each window is generated as one continuous signal.
\item \textbf{Language.} Muse Glimmer 30B generated a transcript of the spoken language from the prompt given by the language head.
Its input consisted of embeddings only, in this order:
the system prompt ``\texttt{You are a brain decoder. Given brain signals, output the words the person heard.}'';
the 60 tokens of the language head, one per 0.5-s bin of the 20-TR (29.8\,s) window;
and the response prefix ``\texttt{The person heard:}''.
No chat template and no special tokens were added.
The low-rank adapters only were active; the base weights were frozen and in bf16.
Text generation used beam search with 4 beams, without sampling.
It blocked any repeated 3-gram and applied no length or repetition penalty.
Generation stopped at the end-of-text token, or after 128 new tokens per window
(4.3 tokens per second of window, rounded to a multiple of 8).
We kept the generated text as is, without post-processing,
and decoded each test window once with the final checkpoint.
\end{itemize}

\section{Train and test splits}\label{app:splits}

This section details the splits summarized in Methods (Training and evaluation design):
how chunks were assigned to training, validation and testing, the session-level control
split, and the checks for overlap between test and training data.

\begin{figure}[!tbp]
\centering
\includegraphics[width=\linewidth]{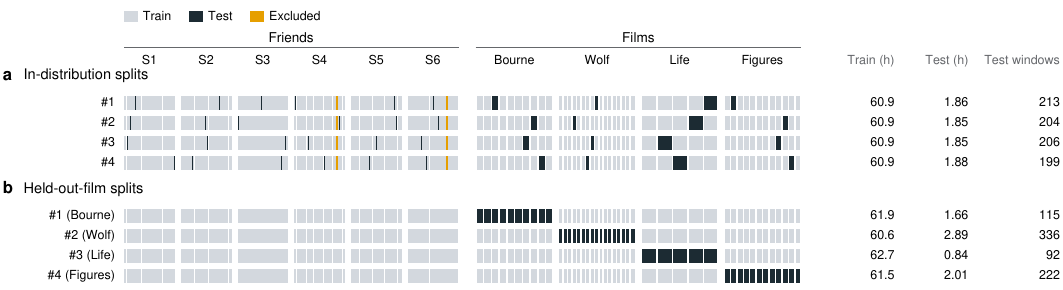}
\caption{\textbf{Train and test splits.} The stimuli are divided into chunks of
10--12\,min, each presented in one fMRI run, drawn in order with widths
proportional to their duration (\emph{Friends}: two to four chunks per episode;
films: 5 to 17 chunks). Each row is a separately trained model. Grey, training
chunks; black, test chunks; orange, chunks excluded from that split.
\textbf{a}, In-distribution splits: each holds out one chunk per \emph{Friends}
season and per film (40 distinct test chunks over the four splits); the two
clip-show episodes, which replay earlier episodes, are excluded.
\textbf{b}, Held-out-film splits: each holds out every chunk of one film
(\emph{The Bourne Supremacy}, \emph{The Wolf of Wall Street}, \emph{Life} and
\emph{Hidden Figures}) and trains on all other chunks. Right, hours of unique
stimuli in the training and test sets, and number of 20-TR (29.8\,s) test windows (windows
with fewer than three words are discarded).}
\label{fig:splits}
\end{figure}

\paragraph{Chunks.} Each stimulus of the Algonauts 2025 subset was cut into chunks, each
presented in a separate fMRI run: 331 chunks in total, two to four per \emph{Friends}
episode and 5 to 17 per film, of about 11\,min on average (Fig.~\ref{fig:splits}). Every split assigned whole
chunks, identically for the four participants, so that no test stimulus was seen in
training through another participant. The two types of splits differ in difficulty: the
in-distribution splits test unseen scenes of the series and films seen in training, the
held-out-film splits an entire film excluded from training. Table~\ref{tab:splits} lists the test chunks of the
eight splits; each split left 61--63\,h of stimuli for training and validation, and 0.8--2.9\,h for testing.

\paragraph{In-distribution splits (Fig.~\ref{fig:splits}a).} In each season of
\emph{Friends} and in each film, the test chunk was the one ranked first by a SHA-256 hash
of a seed and the chunk name. Each split used a different seed (Table~\ref{tab:splits}),
so that the four test sets are disjoint (40 distinct test chunks). Scenes replayed
across episodes were located by matching video frames and comparing episode transcripts
and synopses, and two rules kept them out of the test sets. The two clip-show episodes of
\emph{Friends} (season~4, episode~21, and season~6, episode~20), made mostly of flashbacks
to earlier episodes, were excluded from training and testing (orange in
Fig.~\ref{fig:splits}a). The last chunks of two season finales and the first chunks of the
following premieres, which replay scenes of each other (the season~4 finale, episode~23,
and the season~5 premiere; the season~5 finale, episode~23, and the season~6 premiere),
were never drawn as test chunks and always remained in training.

\begin{table}[!tbp]
\centering
\caption{\textbf{Test chunks of the eight splits.} Each row is a separately trained model.
The train columns count every chunk outside the test set, including the validation chunks
held out of training to monitor it (about 10\%; see Validation chunks). In the in-distribution splits,
the two clip-show episodes of \emph{Friends} (s04e21 and s06e20, two chunks each) were
excluded, and the four chunks that replay each other's scenes (s04e23d, s05e01a, s05e23d
and s06e01a) were never tested. \emph{Friends} chunks are named by season, episode and
part (s01e06a: season~1, episode~6, first part), film chunks by film and part. Hours of
unique stimuli; test windows of 20~TRs (29.8\,s) with at least three words.}
\label{tab:splits}
\small
\begin{tabular}{@{}l p{6.3cm} c c c@{}}
\hline
Split & Test chunks & Chunks & Hours & Test \\
 & & train / test & train / test & windows \\
\hline
\multicolumn{5}{@{}l}{\emph{In distribution: one test chunk per season and per film}} \\
\#1 (seed 0) & s01e06a, s02e19a, s03e12b, s04e02b, s05e21b, s06e13b; Bourne 3, Wolf 9, Life 5, Figures 2 & 317 / 10 & 60.9 / 1.86 & 213 \\
\#2 (seed 1) & s01e03b, s02e12b, s03e01a, s04e22b, s05e22b, s06e15c; Bourne 8, Wolf 4, Life 4, Figures 10 & 317 / 10 & 60.9 / 1.85 & 204 \\
\#3 (seed 7) & s01e02a, s02e13b, s03e24b, s04e08a, s05e12b, s06e08a; Bourne 7, Wolf 8, Life 2, Figures 9 & 317 / 10 & 60.9 / 1.85 & 206 \\
\#4 (seed 15) & s01e24b, s02e06b, s03e22b, s04e15b, s05e09b, s06e10b; Bourne 9, Wolf 7, Life 3, Figures 11 & 317 / 10 & 60.9 / 1.88 & 199 \\
\hline
\multicolumn{5}{@{}l}{\emph{Held-out film: every chunk of one film}} \\
\#1 (Bourne) & \emph{The Bourne Supremacy} 1--10 & 321 / 10 & 61.9 / 1.66 & 115 \\
\#2 (Wolf) & \emph{The Wolf of Wall Street} 1--17 & 314 / 17 & 60.6 / 2.89 & 336 \\
\#3 (Life) & \emph{Life} 1--5 & 326 / 5 & 62.7 / 0.84 & 92 \\
\#4 (Figures) & \emph{Hidden Figures} 1--12 & 319 / 12 & 61.5 / 2.01 & 222 \\
\hline
\end{tabular}
\end{table}

\paragraph{Held-out-film splits (Fig.~\ref{fig:splits}b).} Each split held out every
chunk of one film and trained on all other chunks.

\paragraph{Session-level split.} In the in-distribution splits, test and training chunks
were recorded in different fMRI runs, but possibly in the same scanning session (for
instance, the two halves of an episode), so that session-specific factors such as head
position, scanner state or alertness could be shared between training and test data. A
split by session must keep the same test chunks for every participant, but the
participants watched the chunks in different groupings of sessions, so that no set of test
chunks fills complete sessions for all four. We therefore held out ten test chunks
(episodes 21 and 22 of season~5 and the second half of episode~3 of season~6 of
\emph{Friends}, and parts 13--17 of \emph{The Wolf of Wall Street}; 214 test windows) and
removed from training the fMRI of the 12 runs, 2 to 5 per participant, recorded in the
same session as a test run; their stimuli remained in training through the other
participants. The model was retrained on this split with the same architecture and
hyperparameters (results in Appendix~\ref{app:sessionsplit}).

\paragraph{Validation chunks.} In each split, the validation chunks  were drawn
among the training chunks of each season and film, ranked by a SHA-256 hash: 10\% of them,
at least one and leaving at least one for training (32 to 34 chunks per split, about 730
to 770 validation windows).

\paragraph{Near-identical footage (in-distribution splits).}
Short repetitions of a few seconds remain in the in-distribution splits, where test and
training chunks come from the same series and films: the overlap between consecutive
chunks and stock shots that \emph{Friends} reuses across episodes, most prominently
exterior views of the characters' apartment building that serve as transitions
between scenes. The held-out-film splits are not affected: every chunk of the test
film is held out, so its repetitions stay within the test set. To estimate the share of
repeated footage in the in-distribution test sets, we sampled the video of every chunk at 1 frame per second, embedded each frame with DINOv2 ViT-B/14~\citep{oquab2023dinov2}
and compared all frames over all pairs of \emph{Friends} chunks and all pairs of
film chunks. A test segment was flagged when at least three consecutive frames
matched consecutive frames of a training chunk with a cosine similarity of at
least 0.92, that is, at least 2\,s of near-identical video. The flagged footage
amounts to 0.55, 0.65, 0.98 and 0.56\% of the test duration of in-distribution
splits \#1--\#4.

\section{Baselines}\label{app:baselines}

\paragraph{Reconstruction by retrieval.}\label{app:retrieval} To assess what the generative models add, we compared our model's reconstructions with
a generator-free baseline that reconstructs each TR from the training stimuli alone: an
adapted version of the reconstruction by retrieval of \citet{nishimoto2011reconstructing}.
The original fits a motion-energy encoding model of each voxel, predicts the fMRI evoked by
each clip of an independent library of 18 million seconds of YouTube videos, and averages the
100 clips under which the measured fMRI is most likely. Ours needs neither the encoding model
nor the external library: it ranks the training clips by the similarity of their latents to
those decoded by our model. For each test TR, the clips of
the training stimuli (one per TR: about 144,000 clips, or 60\,h, per split) were ranked
by the cosine similarity between their video latent representations and the one decoded from
fMRI by the decoder's contrastive video head. The
reconstruction is either the best-matching clip (top~1) or the average of the 50 or 100
best-matching clips (Fig.~\ref{fig:benchmark}: 50), weighted by the softmax of their similarities, with the contrast of each frame restored to the mean contrast of the
averaged clips. Sound is retrieved in the same way from the decoded CLAP latent,
by averaging the retrieved soundtracks (Fig.~\ref{fig:benchmark}) or their log-mel
spectrograms (Fig.~\ref{fig:retrieval}).

\paragraph{Video baselines.} NEURONS~\citep{wang2025neurons} was
trained with the authors' code and hyperparameters for each participant. Because NEURONS generates each clip independently, we also
combined it with the Multi-fMRI Fusion of NeuroClips~\citep{gong2024neuroclips}
(NEURONS + Multi-fMRI Fusion). Instead of NeuroClips' scene classifier, whose training is
not described, scene cuts were placed at the 30\% of consecutive keyframe pairs with the
lowest CLIP similarity in each test set and at episode or film boundaries. Within each chain
between cuts, every clip after the first was regenerated from the last frame of the previous
clip instead of its own keyframe.

\paragraph{Audio baselines.} MAAS~\citep{ciferri2026maas} was run with the authors' code: brain tokens
condition the diffusion transformer of Stable Audio Open~1.0 through added cross-attention,
with an empty text prompt, and the transformer's cross-attention layers are fine-tuned with
the adapter (v-prediction loss with min-SNR weighting, $\gamma=3$; brain conditioning dropped
for 5\% of the samples, for classifier-free guidance).  One model per split was trained for 60 epochs on the four participants to generate the
sound of the first TR (1.49\,s). It was evaluated on each participant (100 sampling steps,
guidance 3).
SoundReconstruction~\citep{park2025natural} was run with the
authors' code for each participant and split. Each window was cut into ten 2-TR (2.98\,s) segments; each segment was decoded from the average of
three consecutive fMRI volumes starting 3~TRs (4.47\,s) after its onset, to allow for the
haemodynamic delay, as the original averages three volumes per sound. Ridge regressions
(FastL2LiR; penalty 100, 500 vertices selected per feature) mapped this average to the
conv5\_3 features of SpecVQGAN's VGGish-like network, computed on the 4\,s of sound from
the segment's onset. A sound was then sampled by the authors' SpecVQGAN
transformer conditioned on the decoded features (top-128 sampling), decoded into a mel
spectrogram and converted into 3.9\,s of sound at 22.05\,kHz by a MelGAN vocoder. Each
reconstruction was scored as the two TRs (2.98\,s) it covers, cropped at 16\,kHz.

\paragraph{Language baselines.} Tang et al.\ and BP-GPT were run from the authors' repositories,
unmodified, and PredFT was reimplemented from its paper, with our data exported to the
layout they read (the same fMRI data as our decoder, each participant separately). \citet{tang2023semantic}
fits, on the training chunks, an encoding model from the features of the authors' GPT language model for perceived speech to fMRI (delays of 1--4~TRs) and a word-rate model, and decodes by beam search: the language model proposes continuations, which the encoding model scores against the recorded fMRI. We decoded each
20-TR (29.8\,s) test window alone, from exactly its 20 fMRI volumes and with a new beam, without the
context of previous windows that the original carries over, restricting effectively all methods to 20TR-windows testing. BP-GPT~\citep{chen2024bpgpt} trains an fMRI encoder whose output prompts GPT-2, aligned with text prompts by a
contrastive loss, in two stages (text-to-text, then brain-to-text; 100 epochs each, final
weights); it decodes 10-TR (14.9\,s) windows, which were assigned to our 20-TR (29.8\,s) windows.
PredFT~\citep{yin2026predft} combines an encoder--decoder transformer (4 and 12 layers),
trained from scratch with a word-level vocabulary built from our training transcripts, with
a side network of 6 + 6 layers that predicts upcoming words (loss weight 1, learning rate
$5\times10^{-4}$, 40 epochs, final weights); each test window was decoded with a minimum
length equal to the mean number of words of the training windows.

\paragraph{Oracle.} To bound what the generators can reconstruct, the oracle renders the
true latents of the test windows with the same generators: V-JEPA~2.1 and CLIP through the
adapted LTX-Video and LTX-2.5 refinement; CLAP through the AudioLDM fine-tuned on
Kinetics-700; the language latents through our language generator. It was
computed on the first in-distribution split and on the held-out films (video:
\emph{Hidden Figures} only).

\section{Evaluation metrics}\label{app:metrics}
This section details the metrics summarized in Methods (Evaluation metrics). Each test window
of 20~TRs (29.8\,s) was scored for each participant decoded alone, against the stimulus of
the same window. The baselines' reconstructions were assembled onto the same windows and
scored identically (Appendix~\ref{app:baselines}).

\paragraph{Retrieval scores.} All retrieval scores compare vectors by cosine similarity. The normalized rank of an item is the
fraction of candidates more similar to its prediction than its own target; we report one
minus its mean over items (1, perfect; 0.5, chance).
\begin{itemize}
\item \textbf{Latent retrieval score.} Items are test TRs: the latent that the decoder
predicts for a TR is
compared with the true latents of all test TRs of the split. Language retrieval is restricted
to TRs with words. For joint retrieval, the decoded and true latents of each modality are
L2-normalized and concatenated, so that the joint cosine is the mean of the three
modalities' cosines; only TRs kept by all three modalities are ranked.
\item \textbf{Generation retrieval score.} Items are test windows. For video: each TR of the
generated and of the stimulus window is embedded by VideoMAE (fine-tuned on
Kinetics-400~\citep{tong2022videomae}; pooled encoder output, see below), and the 20
embeddings are averaged. For audio: each TR of the generated sound and of the soundtrack is
embedded by the CLAP audio encoder~\citep{wu2023clap}, averaged
likewise. For language: the generated and reference texts of each window are embedded by Muse
Glimmer 30B.
\end{itemize}

\paragraph{Video.} Each generated window of 20~TRs (29.8\,s) is split into its 20 TRs, each compared with the
same TR of the stimulus on 6 evenly spaced frames resized to $260\times260$ pixels.
\begin{itemize}
\item \textbf{50-way accuracy.} This semantic test, introduced by MinD-Video~\citep{chen2023mindvideo}
and used by later video reconstruction studies~\citep{gong2024neuroclips,wang2025neurons,wei2026cineneuron},
is an $N$-way top-1 classification test with a video classifier: VideoMAE~\citep{tong2022videomae}
fine-tuned on the 400 human action classes of Kinetics-400~\citep{kay2017kinetics}. Each
generated and stimulus TR is classified from its 6 frames. As in MinD-Video, since a clip is
rarely described by a single class, the three most probable classes of the stimulus TR are
its ground-truth classes. In each of 100 trials, $N-1=49$ distractor classes are drawn at
random among the other classes, and the trial succeeds if, for one of the ground-truth
classes, the generated TR's logit is higher than for all 49 distractors; we report the
success rate over trials and TRs. We subtract the success rate
obtained when each generated TR is paired with another random TR of the same participant
(mean over 10 shuffles), so that chance is 0.
\item \textbf{SSIM.} The structural similarity index~\citep{wang2004image}, the pixel-level
metric of video reconstruction studies~\citep{chen2023mindvideo,gong2024neuroclips,wang2025neurons,wei2026cineneuron},
evaluates low-level similarity between frames: it compares the local luminance, contrast and
structure of each generated frame with those of the stimulus frame at the same time. As in
the NeuroClips evaluation~\citep{gong2024neuroclips}, it was computed on greyscale frames with a Gaussian window, and
averaged over the 6 frames of each TR and over TRs.
\item \textbf{Face count.} Faces taller than 5\% of the frame are counted by the SCRFD
detector~\citep{guo2022sample} on the first frame of each TR, in four classes (0, 1, 2, or 3
or more), and we report the Matthews correlation coefficient between generated and stimulus
classes (chance 0).
\item \textbf{ShotVL.} ShotVL-3B~\citep{liu2025shotbench}, a vision-language model fine-tuned
to answer questions about film shots, labels each generated and stimulus TR on eight
dimensions (shot size, framing, camera angle, lens size, lighting type, lighting, composition
and camera movement); we report the Matthews correlation coefficient between generated and
stimulus labels, averaged over dimensions (chance 0).
\item \textbf{tRSA.} Existing video reconstruction metrics score each frame separately
(SSIM, $N$-way accuracy) or the smoothness of the generated video alone (CLIP-pcc, the
similarity of its adjacent frames~\citep{gong2024neuroclips}); none tests whether a long
reconstruction changes when, and as much as, the stimulus does. To measure this temporal
consistency between true and generated videos, we introduce a temporal representational
similarity analysis (tRSA), which applies representational similarity
analysis~\citep{kriegeskorte2013representational} to time. For each window, the Pearson
correlations between the VideoMAE embeddings of every pair of its 20 TRs form a
$20\times20$ similarity matrix, which captures the temporal structure of the window: which
moments resemble each other, and where the content changes, as at a shot cut or a change of
scene. The matrices of the generated and of the stimulus window are compared on their 190
off-diagonal entries by Lin's concordance correlation coefficient~\citep{lin1989concordance}.
Unlike a correlation, it also penalizes differences in level and amplitude, so that a nearly
static reconstruction, whose TRs all resemble each other, scores low even when its small
changes follow those of the stimulus.
\end{itemize}

\paragraph{Audio.} Each generated window was cut into its 20 TRs, each compared at 16\,kHz
with the soundtrack of the same TR.
\begin{itemize}
\item \textbf{50-way accuracy.} As for video, with the zero-shot FSD50K~\citep{fonseca2022fsd50k}
label logits of CLAP.
\item \textbf{tRSA.} As for video, using the CLAP embeddings.
\item \textbf{Fr\'echet audio distance.} Distance between the distributions of the
VGGish~\citep{hershey2017cnn} embeddings of all generated and all stimulus
TRs~\citep{kilgour2019frechet}; lower is better.
\item \textbf{CLAP prompts.} For each of four sound classes, described by a text prompt
(laughter: ``a studio audience laughing out loud''; speech: ``two people talking to each
other''; silence: ``silence, almost no sound at all''; music: ``background music, a musical
theme''), the Pearson correlation across TRs between the cosine similarity of the generated
sound to the prompt and that of the stimulus sound; averaged over the four classes (chance 0).
\end{itemize}

\paragraph{Language.} The generated text of each window was compared with the reference transcript
of the same window.
\begin{itemize}
\item \textbf{BERTScore retrieval.} Rescaled BERTScore-F1~\citep{zhang2020bertscore}
(DeBERTa-xlarge-MNLI, without idf weighting) between each generated text and every reference;
the rank of its own reference among them, identical references excluded, gives a retrieval score as above.
\item \textbf{Emotion.} A zero-shot classifier~\citep{laurer2023building} gives the
probabilities of seven emotions (anger, disgust, fear, joy, neutral, sadness and surprise);
each reference is assigned its most probable emotion, and we report the macro one-vs-rest
ROC AUC of the generated texts' probabilities for that emotion (chance 0.5).
\item \textbf{Syntactic complexity and word count.} References are split at their median
syntactic complexity (the maximum dependency-tree depth of each sentence of more than one
token, from spaCy~\citep{honnibal2020spacy}, averaged over sentences) or word count, and we
report the ROC AUC of the generated text's value for predicting the reference's side (chance
0.5).
\item \textbf{Rare-word matches.} The number of distinct rare content words of the generated
text (nouns, proper nouns, verbs, adjectives and adverbs with an English Zipf frequency of at
most 4.40, the bottom quartile of the references' content words) that appear in the
reference, or share a WordNet synset with one of its words; averaged over windows, without
chance correction.
\end{itemize}

\section{Analysis methods}\label{app:analyses}
This section describes the analyses of the decoder and of its reconstructions: where and
when information is decoded (Fig.~\ref{fig:brainmaps}), which concepts the reconstructions share
with the stimuli (Fig.~\ref{fig:concepts_judge}), the properties of the decoded activity patterns
(Figs.~\ref{fig:ablations} and~\ref{fig:ablations_supp}) and how the decoded latents are
organized (Fig.~\ref{fig:clusters}).

\subsection{Decoding in space and time}\label{app:space_time}
This subsection describes the analyses of Fig.~\ref{fig:brainmaps}.

\paragraph{Region decoders.} To map where each modality can be decoded
(Fig.~\ref{fig:brainmaps}d,e,g), we trained one decoder per brain region, in distribution and
with \emph{The Wolf of Wall Street} held out: the 180 bilateral regions of the HCP-MMP1.0
parcellation~\citep{glasser2016multi}, 10 subcortical structures and the 10 MDTB10 regions of
the cerebellum, in the fsLR grayordinate space. Each region decoder is our model with its
encoder reading only that region's tokens and with contrastive heads only (V-JEPA~2.1, CLIP,
CLAP and Muse at the TR rate), trained with a contrastive loss, with 10\% of each film's
training chunks held out for validation. The whole-cortex decoder of
Fig.~\ref{fig:brainmaps}d,e follows the same recipe on all cortical tokens. Each participant
was tested alone, and region scores are latent retrieval scores (Appendix~\ref{app:metrics}). In Fig.~\ref{fig:brainmaps}g, each region's colour mixes its scores for language,
audio and video as its red, green and blue channels.

\paragraph{Linear decoders.}\label{app:linear} Linear decoders are ridge regressions, fitted for each participant on the same training chunks
as our decoder, that predict the latents of each TR from the five fMRI volumes recorded 2 to
6~TRs (2.98--8.94\,s) after it, to allow for the haemodynamic delay.
Inputs were standardized, the whole cortex and the
largest non-cortical regions were first reduced to their first 2{,}000 principal components,
one penalty per output dimension was chosen among nine values from $10^{-1}$ to $10^{7}$ by
efficient leave-one-out cross-validation, and test predictions were rescaled per dimension to
the mean and standard deviation of the training targets~\citep{ozcelik2023brain}. In
Fig.~\ref{fig:brainmaps}a,d, one decoder per region and one for the whole cortex (fsLR)
predicted V-JEPA~2.1, CLAP and Muse at the TR rate, scored by
latent retrieval.

\paragraph{Temporal generalization.} For Fig.~\ref{fig:brainmaps}b,c, whole-cortex ridge
decoders were trained on the fMRI at a single delay after each
TR's onset, from $-3$ to $9$~TRs ($-4.47$ to $13.41$\,s) in steps of one TR, and each was tested at every delay,
by the Pearson correlation between decoded and true latents over the test windows whose fMRI
covers every delay. Contours (Fig.~\ref{fig:brainmaps}b) enclose the train--test delays at
which this correlation exceeds 80\% of its maximum on the diagonal; Fig.~\ref{fig:brainmaps}c
shows the decoders trained at 2, 5 and 8~TRs (2.98, 7.45 and 11.92\,s).

\paragraph{Temporal specificity.} For Fig.~\ref{fig:brainmaps}f, the three latents decoded for each test TR by the whole-cortex decoder were retrieved jointly among ever smaller sets of
candidate TRs: all test TRs, those of its session, those of its run, those of its run within
600, 300, 60, 30 and 10\,s centred on it, and its previous, current and next TRs.

\subsection{Shared concepts}\label{sec:methods_concepts}

\paragraph{Samples and judges.} Video and audio were judged on 2-s clips, 14 per 20-TR (29.8\,s) window (8 frames per video clip), language on whole windows. Each stimulus sample was paired with its reconstruction by each participant's decoder (first viewing of each chunk) and by group decoding. Video and language were judged by Qwen3-VL-30B-A3B~\citep{qwen2025qwen3vl}. Each audio clip was described alone by Qwen2.5-Omni-7B~\citep{xu2025qwen25omni}; Qwen3-VL-30B-A3B listed the concepts shared by the two descriptions, and Qwen2.5-Omni-7B answered the verification questions about the clips.

\paragraph{Discovery.} Concepts were discovered on the 767 validation windows of the first
in-distribution split (743 for participant 1, who lacks fMRI for one validation chunk;
Fig.~\ref{fig:concepts_judge}a), decoded by the final checkpoint and rendered by the same generators
as the test windows. For each stimulus--reconstruction pair, the judge listed the concepts the two
share, in open vocabulary. The phrases of all discovery pairs were embedded with a sentence encoder
(all-mpnet-base-v2~\citep{reimers2019sentencebert,song2020mpnet}), and each joined the concept whose first phrase was most similar (cosine
$\geq 0.70$; 0.65 for language) or started a new one. A concept was kept when found in at least five
discovery pairs (two for language; for audio and language, from at least two windows) and in at most
20\% of them (more frequent ones being generic), keeping at most 100 video and 150 audio or language concepts.
Each concept, named by its most frequent phrase, became one yes/no question (e.g.\ ``Does the clip
show \ldots?''), and the list was frozen before verification.

\paragraph{Verification.} The frozen concepts were tested on the 213 test windows of the first
in-distribution split and on the test windows of the four held-out films, each reconstructed by the
model trained without that film (673 windows; the five chunks of these films that were validation
chunks, used for discovery, were excluded). For every concept, the judge answered its question about
each test sample alone, stimulus or reconstruction, without seeing its pair. A concept was tested
when the stimulus answers were yes for at least five test samples and no for at least five, and
near-synonyms (stimulus answers correlated at $\varphi \geq 0.9$) were tested once; both choices used
the stimulus answers only. Agreement $a$ is the fraction of test samples whose stimulus and
reconstruction receive the same answer. As two answers can also match by chance, especially for rare
or very common concepts, agreement beyond chance was measured as a kappa, $\kappa = (a - c)/(1 - c)$,
where $c$ is the mean agreement when stimuli and reconstructions are re-paired at random within each
chunk: $\kappa$ is 0 at chance and 1 when all answers match. A concept was verified when its
agreement, pooled over the four participants, was higher than under these re-pairings (10{,}000
permutations, the same for every participant; Benjamini--Hochberg $q < 0.05$ over the modality's
tested concepts; Fig.~\ref{fig:concepts_judge}b,c). In the across-participant test, the concepts
supported by one participant's discovery pairs were verified on the three other participants,
pooled. As a control, the whole pipeline, discovery included, was run again on
stimulus--reconstruction pairs shuffled within each chunk (Fig.~\ref{fig:concepts_judge}b). To compare modalities with the participant as the unit, each participant decoded alone was also verified (same test, Benjamini--Hochberg over the modality's tested concepts), and the fractions of tested concepts verified were compared between language and each of video and audio with the linear mixed models of Appendix~\ref{app:statistics}, Holm-corrected over the four comparisons (two modalities, two settings).

\paragraph{Lags and clusters.} Lag profiles (Fig.~\ref{fig:concepts_judge}d) compare each stimulus sample with the reconstruction of another clip of the same window, or of the same clip in another test window of the same chunk (1{,}000 permutations; Benjamini--Hochberg over lags). Concepts were grouped by average-linkage clustering of the test stimulus answers, centred within each chunk (distance $1 - r$, cut at 0.7; Fig.~\ref{fig:concepts_judge}e,f and Fig.~\ref{fig:concepts_judge_clusters}). A cluster survives when its stimulus score predicts its reconstruction score beyond the reconstruction scores of its five most co-occurring clusters (partial correlation, participants pooled, within-chunk permutations, Benjamini--Hochberg $q < 0.05$).

\subsection{Ablation analyses}\label{app:ablation_methods}
This subsection describes the analyses of Fig.~\ref{fig:ablations} (held-out film, \emph{The Wolf
of Wall Street}) and Fig.~\ref{fig:ablations_supp} (in distribution).

\paragraph{Common setup.} Panels a--f used our model initialized from Universal Brain Model
and shared by the four participants (e: single-participant decoders; f: also initialized from
random weights), with contrastive heads only (V-JEPA~2.1, CLAP and Muse at
the TR rate), trained on 20-TR (29.8\,s) windows
with the contrastive loss. This 20-TR decoder is the reference of panels a--d and f. The metric is the latent retrieval score (Appendix~\ref{app:metrics}); joint retrieval used the three decoded latents,
L2-normalized and concatenated, and language was scored over the TRs with words.

\paragraph{Untrained targets (a).} The same decoder (architecture, initialization, data and
losses) was trained to predict the latents of untrained target encoders: V-JEPA~2.1, CLAP
and Muse Glimmer 30B with randomly initialized weights (one fixed seed), in place of the
pretrained ones.

\paragraph{Rank bottleneck (b).} The decoder was frozen and read through a linear adapter
of rank~$K$ ($1{,}024 \rightarrow K \rightarrow 1{,}024$, no bias) inserted after its temporal
transformer, whose output every head reads ($K$ from 1 to 1{,}024), trained alone with the
decoder's losses.

\paragraph{Surface smoothing (c).} The decoder, trained on unsmoothed fMRI, was tested on
fMRI whose cortex was smoothed over the fsLR surface by kernels of 7, 12, 22 and 34\,mm full
width at half maximum (0\,mm: its own test).

\paragraph{Context window (d).} The decoder was retrained with windows of 1, 5, 10, 20 and
40~TRs (1.49 to 59.6\,s).

\paragraph{Participant transfer (e).} Single-participant decoders were trained on each
participant's full training set, then applied to each other participant as is (0\%) or
fine-tuned on 5\% or 100\% of its training chunks (from the source decoder's weights, with a
new optimizer and schedule), for all 12 source--target pairs. Each participant's score is the
mean over its three source decoders, compared with its own decoder (Own).

\paragraph{Training data (f).} The decoder was retrained on nested subsets of each film's
training chunks, identical across participants, from 10\,min to the full 63\,h of fMRI per
participant, initialized either from Universal Brain Model (Pretrained) or from random
weights (From scratch). Every run took the same number of optimizer steps. Below 5\% of the
training set, the subsets are one chunk of each film or its first minutes (10\,min, 30\,min,
1\,h and 2.2\,h of fMRI per participant), with 16 windows per step instead of 128.

\subsection{Organization of decoded latents}\label{app:clusters_methods}
For each modality, a principal component analysis was fitted on the L2-normalized true latents of
all test TRs (video: V-JEPA~2.1, averaged over its 8 tokens; audio: CLAP; language: the language
latents, averaged over depths and over the 0.5-s bins with words), and the true and decoded latents
were projected onto its first two components (Fig.~\ref{fig:clusters}b,d,f). Each test TR of the
four in-distribution splits and of the four held-out films was decoded from each participant's fMRI
alone (individual decoding, first viewing), giving one true and four decoded points per TR.

\paragraph{Classes.} Each test TR was labelled from its stimulus, the same label
serving its true and decoded latents: shot size (ShotVL~\citep{liu2025shotbench} on its frames:
close-up, medium or wide), sound class (the closest of four CLAP prompts to its true CLAP latent:
laughter, speech, silence or music) and syntactic complexity (tertiles of the mean dependency-tree
depth of the sentences its words belong to, from spaCy~\citep{honnibal2020spacy}). Class regions
hold 50\% of each class's points (Gaussian kernel density estimate). The two TRs of
Fig.~\ref{fig:clusters}a are the in-distribution TRs with words whose four decoded points lie
closest to their true point in their worst modality (distances divided by their median), one for
each of two class profiles: close-up, music and complex; and wide, speech and simple.

\paragraph{Read-outs.} For the class read-out, a linear classifier (shrinkage linear discriminant
analysis) learned each class from the true latents of the test TRs of three splits and was applied,
unchanged, to the decoded latents of the fourth, each split left out in turn (ROC AUC, chance 0.5;
Fig.~\ref{fig:clusters}e,g; black lines, the same classifier applied to the true latents of the
left-out split). For the geometry read-out, the cosine distances between every pair of 1{,}500
random test TRs of a split were computed from their true and from their decoded latents and
correlated (Spearman $r$; Fig.~\ref{fig:clusters}c), leaving out pairs from the same 20-TR
(29.8\,s) window, which the decoder processes at once. For both read-outs, each participant's
scores were averaged over the four splits of a group (in distribution, or held-out films), and we
report the mean $\pm$ s.e.m.\ over the four participants.

\subsection{Concept maps}\label{app:concept_maps}
The maps of Fig.~\ref{fig:concept_maps} attribute the decoding of each concept to the cortical areas
with Grad-CAM~\citep{selvaraju2017grad}. Test units (2-s clips for video and audio, 20-TR windows for
language) were labelled with or without the concept from the judges' answers on the stimuli
(Appendix~\ref{sec:methods_concepts}); the same judges, with the same settings, also labelled each
participant's reconstruction of each unit. The concept's direction is the mean true latent of the units
with the concept minus that of the units without (V-JEPA~2.1 for video, CLAP for audio, the language
latents for language), centred within each chunk and computed from the other chunks.
A unit's concept score is its decoded latent projected on this direction, weighted $+1/N$ over the
correctly decoded units (the concept present in both the stimulus and its reconstruction) and $-1/N$
over the units without the concept. The map is the gradient of this score times the
activation at each of the 360 area tokens of Universal Brain Model, computed for each participant
decoded alone, normalized, and averaged over the four participants and over the in-distribution and
held-out-film test sets, leaving out a test set for a concept when a participant had fewer than five
correctly decoded units in it.

\section{Statistics and reproducibility}\label{app:statistics}
Unless stated otherwise, scores are averaged over the test items of each participant, and
figures show the mean $\pm$ s.e.m.\ over the four participants, each decoded alone. Two
conditions were compared with a linear mixed model of the participants' scores, with the
condition as fixed effect and a random intercept per participant (statsmodels
\texttt{mixedlm}, REML). Each contrast was tested two-sided with Student's $t$ on
$(n-1)(k-1)$ degrees of freedom ($n = 4$ participants, $k$ conditions in the model);
scores against chance (0.5) were tested with a one-sample $t$-test. $p$-values were
Holm-corrected over the comparisons of each panel (Fig.~\ref{fig:benchmark}: over the
baselines of each modality). Stars: *$p<.05$, **$p<.01$, ***$p<.001$.

\section*{Supplementary Results}

\section{Reconstruction by retrieval examples}\label{app:retrieval_results}

\begin{figure}[!tbp]
\centering
\includegraphics[width=\linewidth]{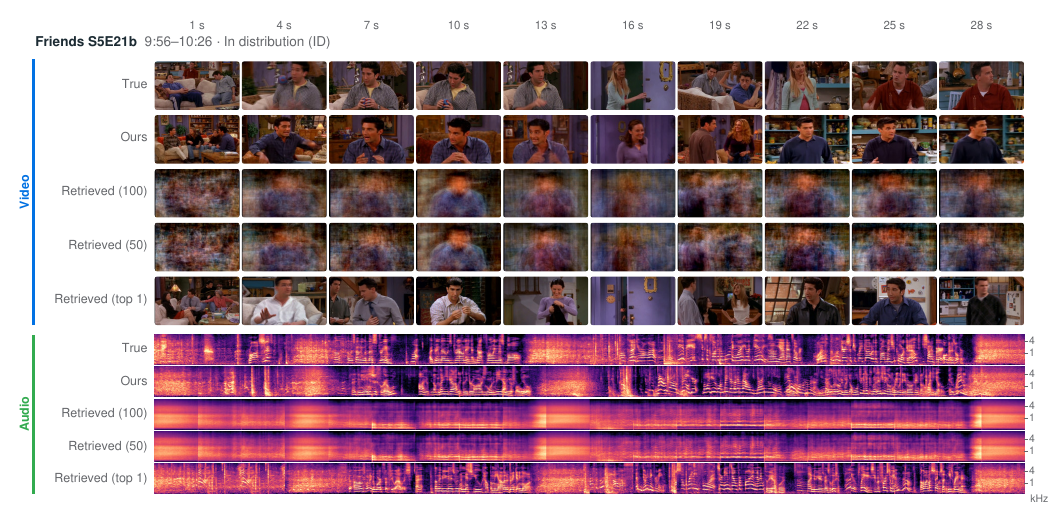}
\caption{\textbf{Reconstruction by retrieval (simplified).} An in-distribution (ID) test window (\emph{Friends} S5E21b, 9:56--10:26), group decoding (the four participants' brain
encodings averaged): the true stimulus, our model's generations, and three reconstructions
from the same decoding using the training stimuli alone (a simplified version of the method
of~\citet{nishimoto2011reconstructing}; Appendix~\ref{app:retrieval}):
the weighted average of the 100 or 50 training clips whose V-JEPA~2.1 (video) or CLAP (audio) latent best matches the one decoded from fMRI (Retrieved (100); Retrieved (50), the
baseline of Fig.~\ref{fig:benchmark}) and the best-matching clip (Retrieved (top~1)). Video,
frames at the middle of every two TRs (2.98\,s); audio, log-mel spectrograms of the soundtrack (for the
averages, the weighted average of the retrieved clips' log-mel spectrograms), each on the
levels of the true one.}
\label{fig:retrieval}
\end{figure}

Figure~\ref{fig:retrieval} shows our simplified reconstruction by retrieval (Appendix~\ref{app:retrieval})
on one in-distribution test window, next to our reconstruction from the same decoding.
Averaging the 100 or 50 training clips whose V-JEPA~2.1 latent best matches the decoded
one gives blurry frames, in which only the overall layout and colours of the scene remain,
such as a blurred face at the centre of the close-ups. Likewise, the average of the
retrieved soundtracks' log-mel spectrograms is smooth: it loses the harmonics of speech
and follows only the loudness of the soundtrack over time. The best-matching clip alone is
sharp and often matches the type of shot and the setting (a group on a couch, a seated
man, a purple door, a kitchen), but it comes from a different scene of the training
episodes at every TR, and its soundtrack is speech from these other scenes. Our generated
video follows the succession of shots of the window and keeps the same character within a
shot, such as the seated man of 4 to 13\,s, and our generated soundtrack keeps the
harmonics of speech. This baseline, averaging 50 clips, is also compared quantitatively
with our reconstructions and the other decoders in Fig.~\ref{fig:benchmark}.

\section{Organization of decoded latents}\label{app:clusters}

\begin{figure}[!tbp]
\centering
\includegraphics[width=\linewidth]{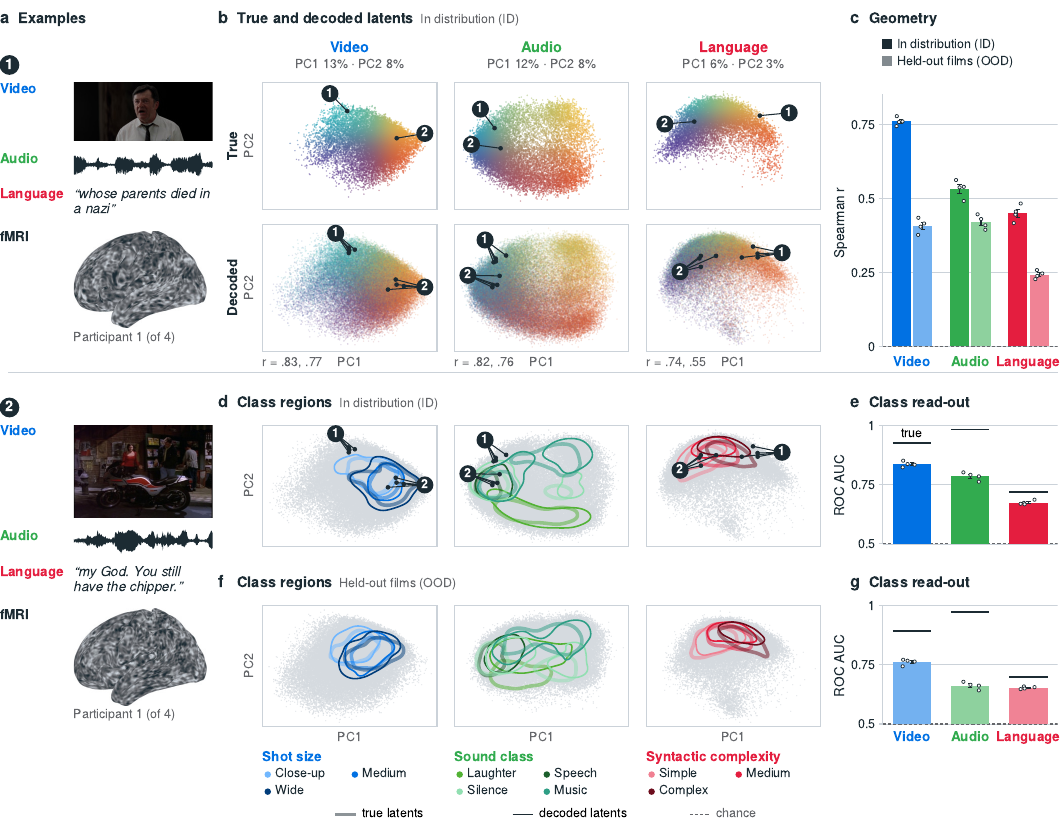}
\caption{\textbf{Decoded latents preserve the organization of each stimulus
space.} Each point is one test TR (1.49\,s): its true video (V-JEPA~2.1), audio
(CLAP) or language (Muse) latent, or the latent decoded from one participant's fMRI,
projected onto the first two principal components of the true latents of all test TRs (one PCA
per modality, shared by true and decoded points). \textbf{a}, Two in-distribution
test TRs (\emph{Hidden Figures}; \emph{Friends}): video frame, waveform, words heard and
the fMRI of participant 1. \textbf{b}, The 16{,}440 in-distribution test TRs
(language: the 11{,}345 with words), true (top) and decoded from each participant's fMRI
(bottom; four points per TR), coloured by the position of their true latent; 1 and 2
mark the TRs of \textbf{a}, linked to each participant's decoded point; $r$, Pearson
correlation between the true and decoded PC1 and PC2 scores, mean over participants.
\textbf{c}, Spearman correlation between the pairwise distances of the
true and of the decoded latents, in distribution (dark) and on the held-out films
(light). \textbf{d,f}, 50\% highest-density region of each class, for the true
(thick) and decoded (thin; the four participants' points pooled) latents, on the four in-distribution splits
(\textbf{d}) and the four held-out films (\textbf{f}): shot size (ShotVL), sound
class (zero-shot CLAP) and syntactic complexity (tertiles of dependency-tree depth).
\textbf{e,g}, ROC AUC of a linear classifier trained on the true latents of the test sets of
three splits and applied to the decoded latents of the test set of the fourth; black
lines, applied to the true latents (high by construction for audio, whose classes
come from CLAP). In \textbf{c,e,g}, scores are averaged over the four splits of a
group; bars, mean $\pm$ s.e.m.\ over the four participants (dots); dashed, chance.}
\label{fig:clusters}
\end{figure}

Latent retrieval scores evaluate each decoded latent in isolation. We asked
whether the decoded latent representations also reproduce the global structure of each
stimulus space (Fig.~\ref{fig:clusters}; Appendix~\ref{app:clusters_methods}). Projected onto the first two
principal components of the true latents, the latents decoded from each participant reproduce the
gradients of the true ones, closely for video and audio and more coarsely for language
(Pearson $r$ between true and decoded positions on the two components, in distribution:
video 0.83 and 0.77, audio 0.82 and 0.76, language 0.74 and 0.55; Fig.~\ref{fig:clusters}b).
Stimulus classes (shot size, sound class and syntactic complexity)
occupy similar regions in the true and decoded spaces, in distribution and on
the four held-out films (Fig.~\ref{fig:clusters}d,f), and a linear classifier trained on true latents
recognizes them from the decoded latents in every modality (ROC AUC, chance 0.5,
mean over the four participants, s.e.m.\ $\le 0.009$; in distribution: video 0.84,
audio 0.78, language 0.67; held-out films: video 0.76, audio 0.66, language 0.65; Fig.~\ref{fig:clusters}e,g). The pairwise distances
between decoded latents also correlate with those between the true ones
(Spearman $r$, s.e.m.\ $\le 0.015$; in distribution: video 0.76, audio 0.53, language 0.45; held-out
films: video 0.41, audio 0.42, language 0.24; Fig.~\ref{fig:clusters}c). The decoders thus recover the structure of each stimulus
space, not only the identity of individual samples.

\section{Session-level split}\label{app:sessionsplit}

The session-level split (Appendix~\ref{app:splits}) estimates how much the
in-distribution scores benefit from test and training runs recorded in the same
scanning session.

\begin{figure}[!tbp]
\centering
\includegraphics[width=\linewidth]{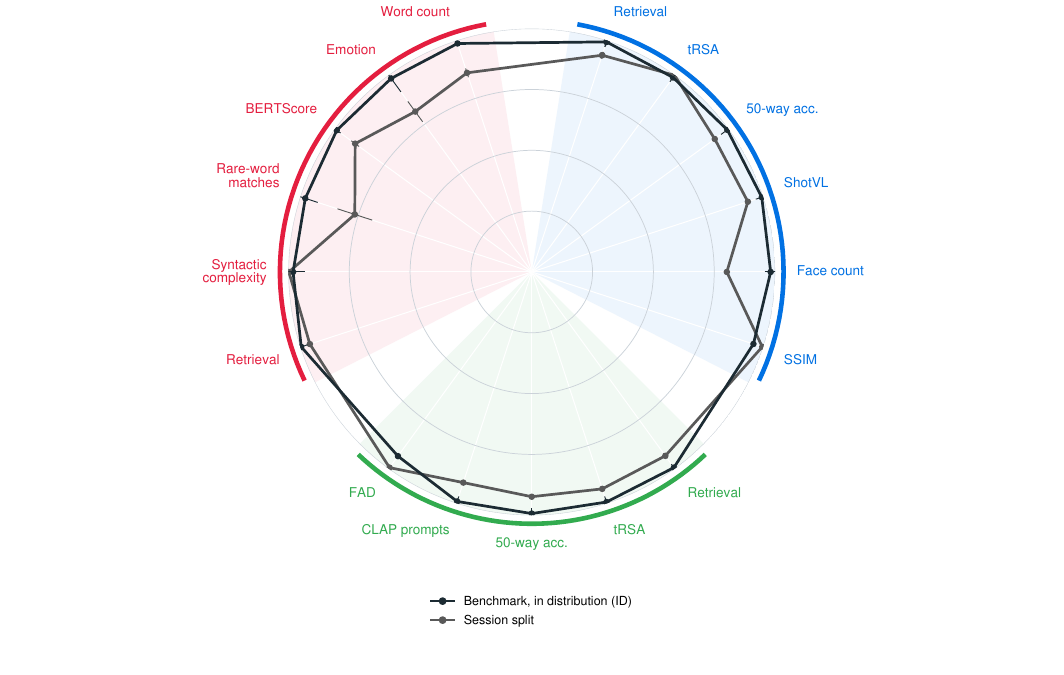}
\caption{\textbf{Decoding with a session-level split.} The benchmark model retrained
on a split in which no training run shares a scanning session with a test run
(session split, grey; 214 test windows), compared with the benchmark model in distribution (ID; black; mean over the four in-distribution splits, as in
Fig.~\ref{fig:benchmark}). The two are trained on about the same amount of fMRI but
differ in their test windows, so they are not directly comparable. As in
Fig.~\ref{fig:benchmark}, each axis runs from the metric's chance level (centre) to the
better of the two plus 10\% of their difference (rim); outward is better (FAD: nominal
centre at 25). Retrieval and BERTScore: one minus the normalized mean rank; 50-way
accuracy, minus its shuffled control. Points, mean $\pm$ s.e.m.\ over the four
participants.}
\label{fig:sessionsplit}
\end{figure}

The session split scores slightly below the benchmark model on most metrics
(Fig.~\ref{fig:sessionsplit}): generation retrieval reaches 0.867, 0.909 and 0.869 for
video, audio and language, against 0.889, 0.935 and 0.883 for the benchmark model in
distribution (mean over the four in-distribution splits, as in
Fig.~\ref{fig:benchmark}). Video tRSA, SSIM and syntactic complexity do not change and FAD is lower (5.2 vs 6.4). The two results are,
however, not directly comparable: the session split is tested on different stimuli, including entirely held-out episodes. Their difference
therefore mixes the effect of shared sessions with that of the test stimuli, and its small size suggests that shared sessions contribute little to the in-distribution
scores.

\section{BLEU-1 metric}\label{app:bleu}

\begin{figure}[!tbp]
\centering
\includegraphics[width=\linewidth]{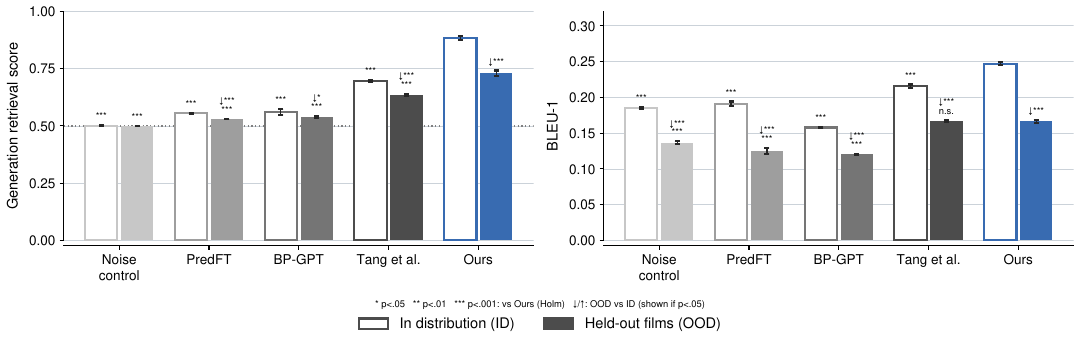}
\caption{\textbf{BLEU-1 metric.} \textbf{Left}, generation
retrieval score of the generated language, as in Fig.~\ref{fig:benchmark}: one minus the
normalized mean rank of each window's reference among all test windows, by Muse Glimmer
30B (chance, 0.5: dotted line). \textbf{Right}, corpus BLEU-1 between the generated and
reference texts (lower-cased, punctuation removed). Outlined bars, in distribution (ID; mean
over the four in-distribution splits); solid bars, held-out films (OOD; mean over \emph{The
Bourne Supremacy}, \emph{The Wolf of Wall Street}, \emph{Life} and \emph{Hidden Figures}).
Noise control: our decoder trained and tested on Gaussian noise in place of fMRI, on the
first in-distribution split and on \emph{Hidden Figures}. Bars, mean $\pm$ s.e.m.\
over participants ($n=4$), each decoded alone. Stars, each method against ours (linear
mixed model, two-sided, Holm-corrected); arrows, held-out films against in distribution
(shown if $p<.05$, with their own stars); *$p<.05$, **$p<.01$, ***$p<.001$; n.s., not significant.}
\label{fig:supp_text_generation}
\end{figure}

Figure~\ref{fig:supp_text_generation} complements the language scores of
Fig.~\ref{fig:benchmark} with BLEU-1~\citep{papineni2002bleu}, the fraction of generated
words found in the reference transcript (corpus BLEU-1, lower-cased, punctuation removed),
on the four in-distribution splits and the four held-out films. Besides the language
baselines, it shows a noise control, whose outputs are written by Muse Glimmer 30B like
ours: our decoder trained and tested on Gaussian noise in place of fMRI, which carries no
information about the stimulus.

On generation retrieval, the noise control is at chance (0.501) and our decoder ranks first
in both settings (0.883 in distribution and 0.731 on the held-out films, against 0.696 and
0.634 for Tang et al.). BLEU-1 separates the methods much less. Our decoder ranks first in
distribution (0.247, against 0.216 for Tang et al.), but on the held-out films it does not
differ from Tang et al.\ (0.166 vs 0.167). Above all, the noise
control reaches 0.185 in distribution, more than BP-GPT (0.158) and close to PredFT
(0.191): matching isolated words mostly rewards frequent words, which any plausible dialogue
contains. Retrieval scores discount such words, since each generated text is compared with
every reference and words common to all references favour none. We therefore report BLEU-1
here only.

\section{Additional reconstruction examples}\label{app:examples}

\begin{figure}[!tbp]
\centering
\includegraphics[width=\linewidth,height=0.85\textheight,keepaspectratio]{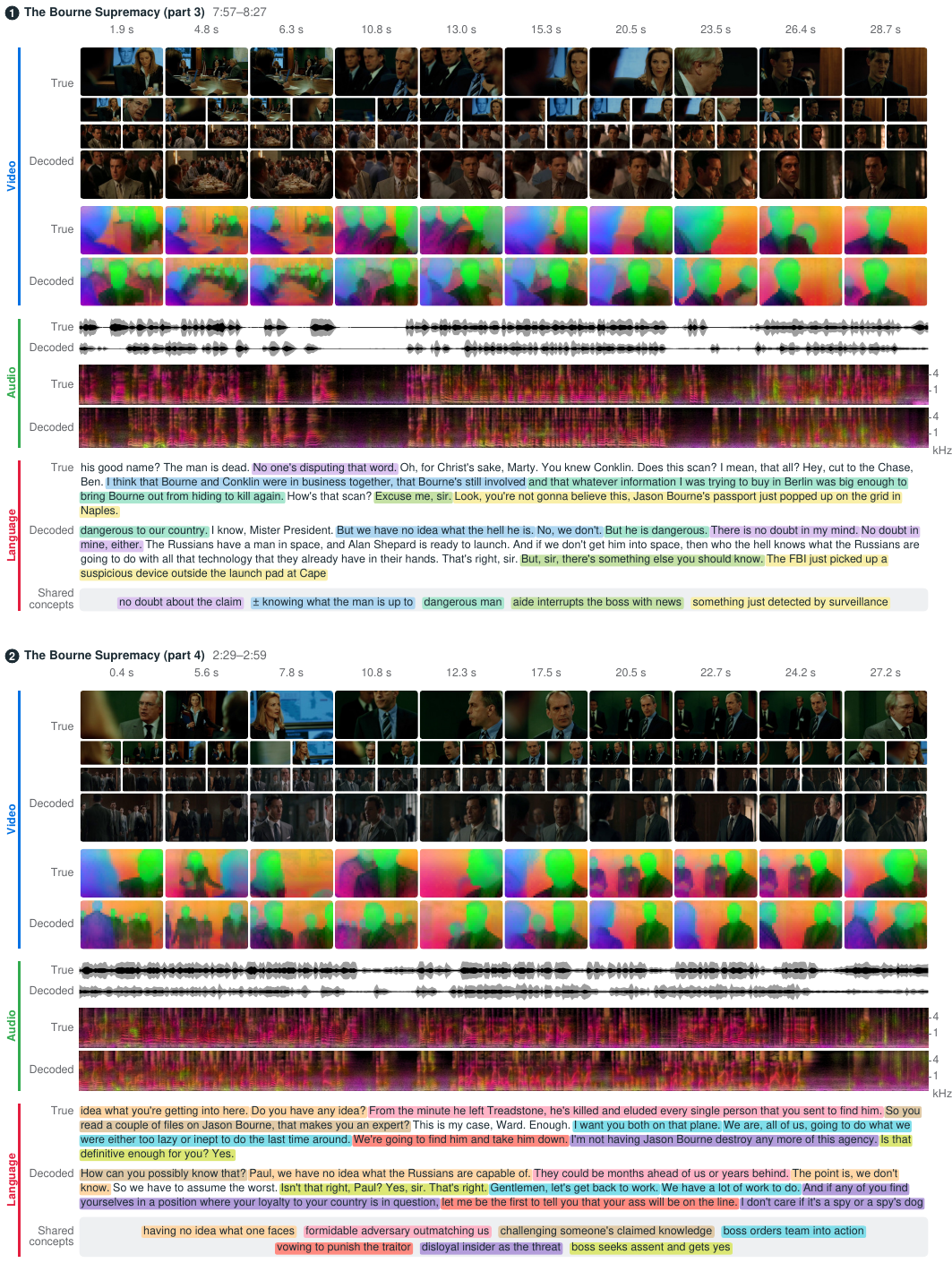}
\caption{\textbf{Additional reconstructions on held-out films (1 of 2).}
Two 20-TR (29.8\,s) test windows of \emph{The Bourne Supremacy}, decoded from the fMRI of the
four participants (group decoding) by the model trained without this film, and shown as in
Fig.~\ref{fig:qualitative}, with one video frame per 2-TR (2.98\,s) part of the window; $\pm$, opposite stances on the same idea.}
\label{fig:examples_overall_1}
\end{figure}

\begin{figure}[!tbp]
\centering
\includegraphics[width=\linewidth,height=0.85\textheight,keepaspectratio]{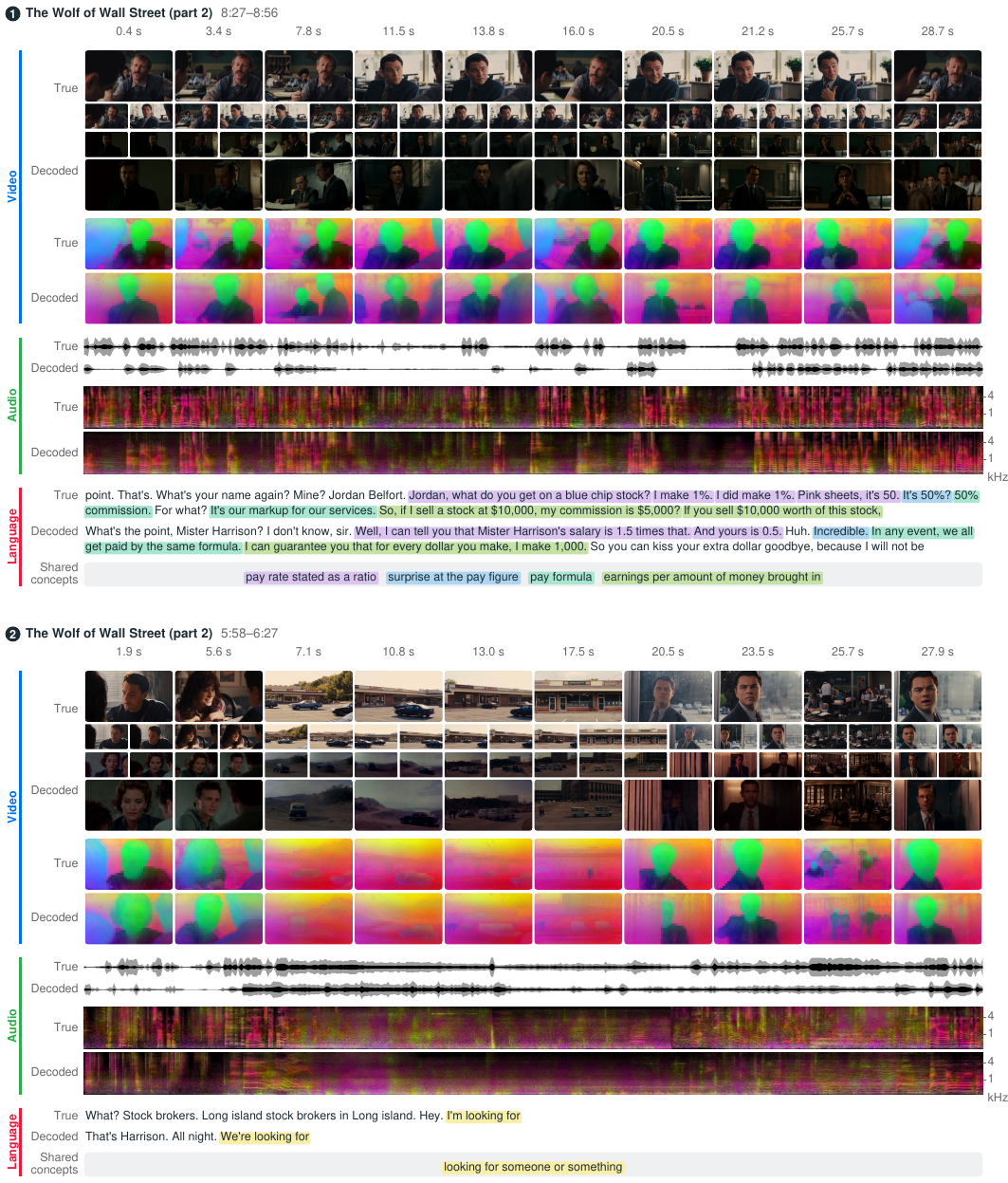}
\caption{\textbf{Additional reconstructions on held-out films (2 of 2).}
As Fig.~\ref{fig:examples_overall_1}, for two windows of \emph{The Wolf of Wall Street}, decoded by
the model trained without this film.}
\label{fig:examples_overall_2}
\end{figure}

\begin{figure}[!tbp]
\centering
\includegraphics[width=\linewidth,height=0.85\textheight,keepaspectratio]{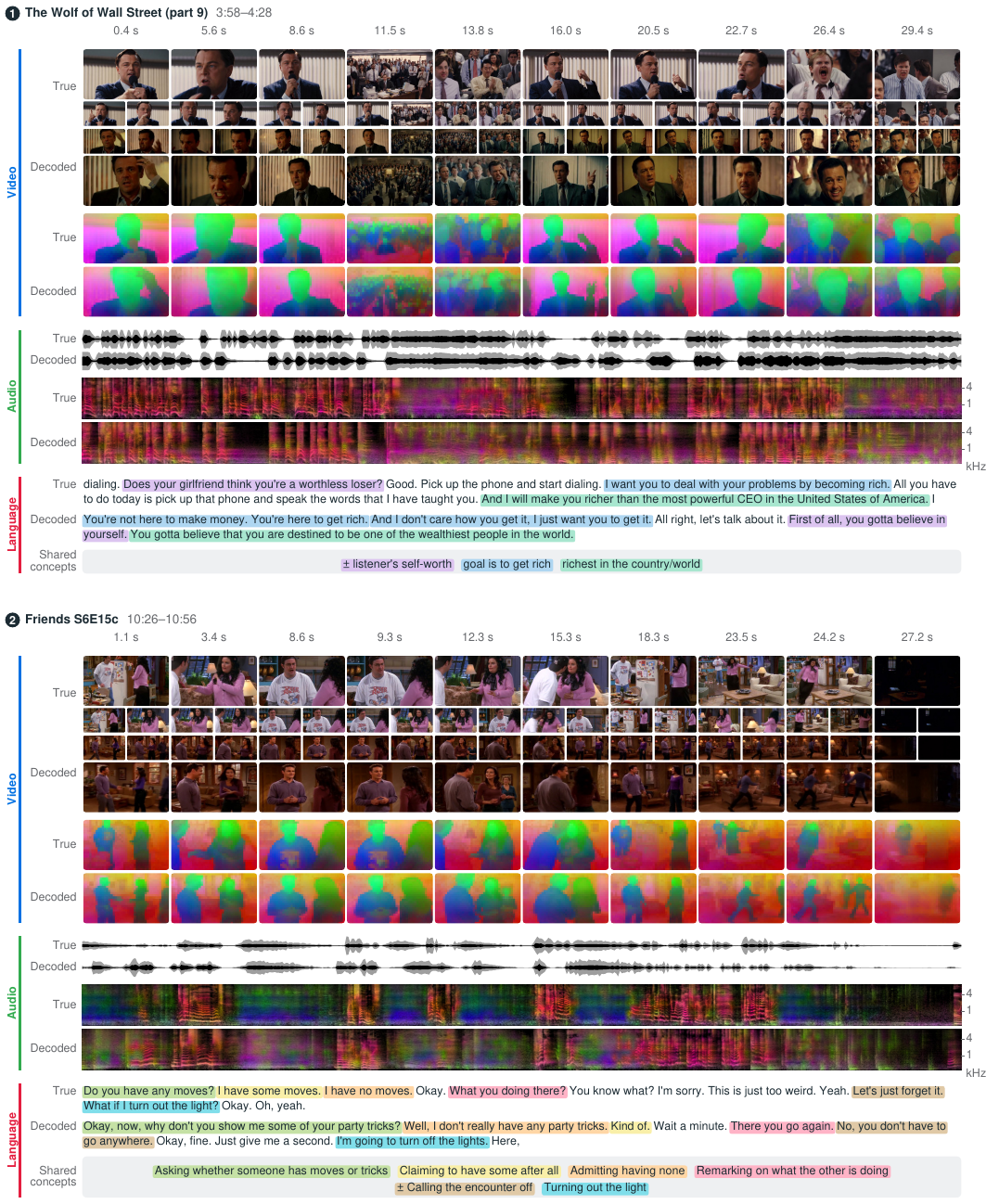}
\caption{\textbf{Additional reconstructions in distribution (1 of 2).}
As Fig.~\ref{fig:examples_overall_1}, for test windows of the first (window 1, \emph{The Wolf of
Wall Street}) and second (window 2, \emph{Friends}) in-distribution splits, each decoded by the
model of its split.}
\label{fig:examples_overall_3}
\end{figure}

\begin{figure}[!tbp]
\centering
\includegraphics[width=\linewidth,height=0.85\textheight,keepaspectratio]{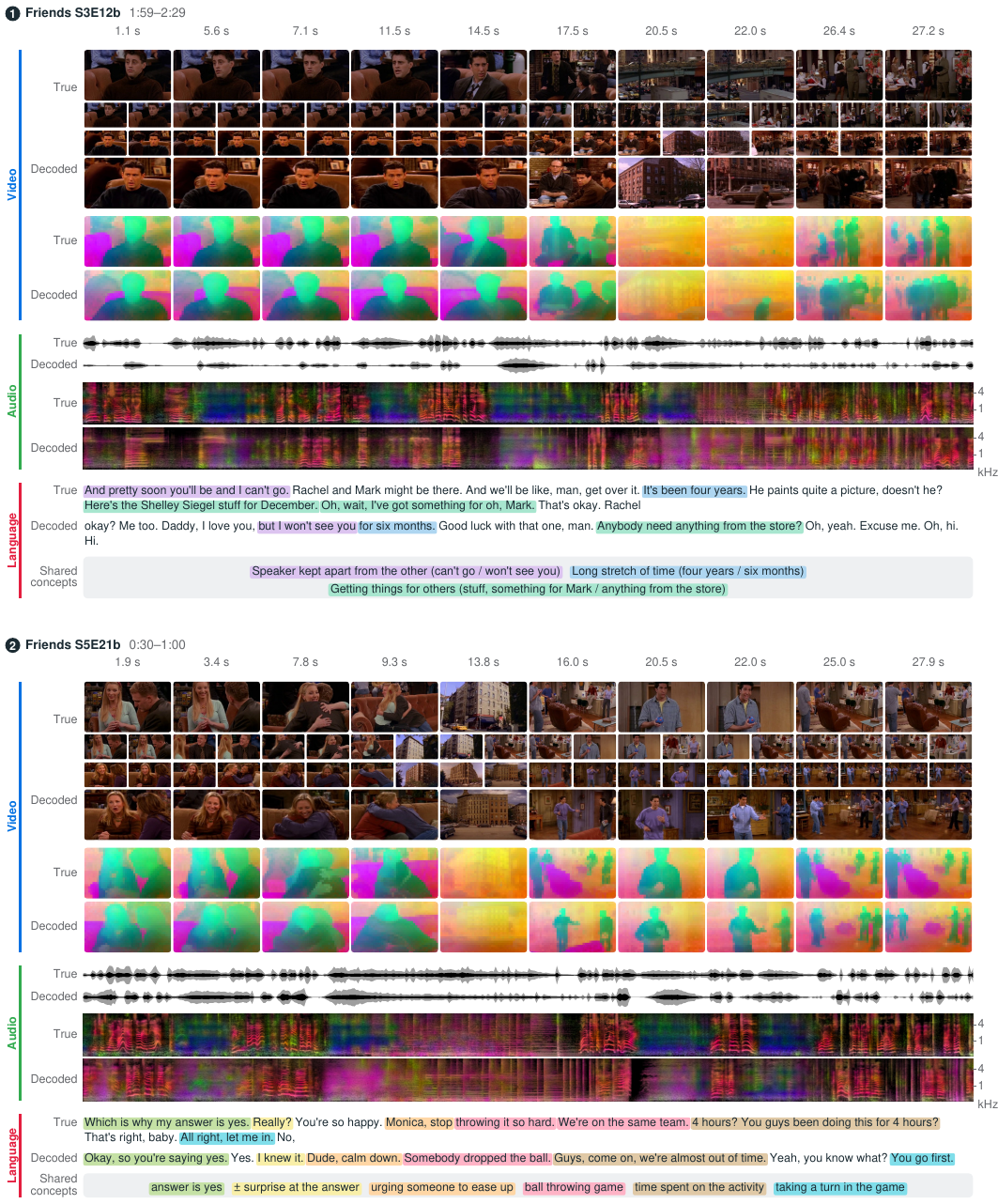}
\caption{\textbf{Additional reconstructions in distribution (2 of 2).}
As Fig.~\ref{fig:examples_overall_1}, for two windows of \emph{Friends} from the first
in-distribution split, decoded by the model of that split.}
\label{fig:examples_overall_4}
\end{figure}

Figures~\ref{fig:examples_overall_1}--\ref{fig:examples_overall_4} show eight test
windows (seven new; window~2 of Fig.~\ref{fig:examples_overall_3} is window~2 of Fig.~\ref{fig:qualitative}), among the best reconstructed in all three modalities (selection described below): two
of \emph{The Bourne Supremacy} (Fig.~\ref{fig:examples_overall_1}) and two of \emph{The Wolf of
Wall Street} (Fig.~\ref{fig:examples_overall_2}), each decoded by the model trained without that
film, and four from the
in-distribution splits (Figs.~\ref{fig:examples_overall_3} and~\ref{fig:examples_overall_4}).
All windows are decoded from the fMRI of the four participants (group decoding).

Examples were chosen by eye among the best test windows of a blind ranking, separately for the in-distribution test sets and the held-out films. Two independent large-language-model readers (Claude Opus 5.5) rated each decoded text against its reference for how clearly it conveys the same content, regardless of length or fluency; their rankings were merged into a top 50. Decoded videos were rated in the same way, from six frames of the reference and decoded clips taken at the same times. Examples shown in all modalities were chosen among the 40 windows with the best combined language and video rating.

\begin{figure}[!t]
\centering
\includegraphics[width=\linewidth,height=0.82\textheight,keepaspectratio]{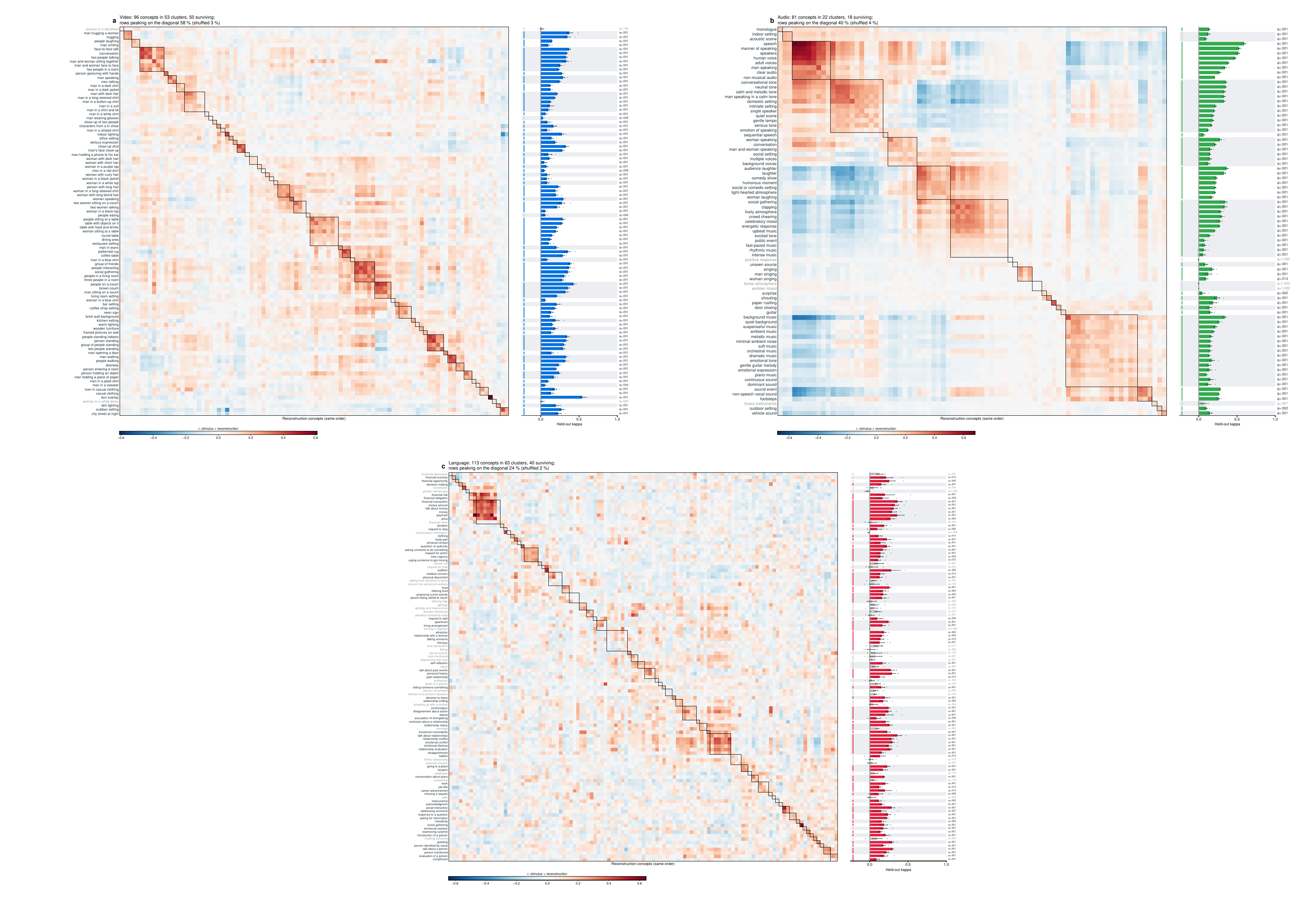}
\caption{\textbf{All tested concepts, grouped by co-occurrence cluster.}
Protocol, judges and statistics as in Fig.~\ref{fig:concepts_judge} and Appendix~\ref{sec:methods_concepts}.
\textbf{a}, Video; \textbf{b}, audio; \textbf{c}, language.
Rows: the tested concepts, i.e.\ those present in and absent from at least five test stimulus samples. Synonyms with $\varphi \geq 0.9$ are merged, so a row can stand for a group of answer-identical concepts, especially for audio. Concepts are grouped by cluster (average linkage of the test stimulus answers centred within each chunk, distance $1 - r$, cut at 0.7; reconstructions not used); clusters follow the dendrogram order, and concepts within a cluster are ordered by the lower bound of the 95\% interval of their kappa. Grey labels: not verified.
Matrix: correlation between each stimulus concept (row) and each reconstruction concept (column, same order) over the test pairs, group decoding; clusters boxed.
Right: bars, kappa between stimulus and reconstruction answers, the four participants' decoders pooled, coloured when verified (permutations of the windows within each chunk, 10,000; Benjamini--Hochberg $q < 0.05$ over the modality's tested concepts); dots, each participant decoded alone (mean $\pm$ s.e.m.); $q$ values of the pooled test.
Vertical lines left of these bars: clusters, coloured when the cluster survives, i.e.\ when its stimulus score correlates with its reconstruction score beyond the reconstruction scores of its five most co-occurring clusters (partial correlation, four participants pooled, within-chunk permutations, Benjamini--Hochberg $q < 0.05$).
Titles: number of concepts, clusters and surviving clusters; fraction of matrix rows whose largest value is on the diagonal (group decoding), and in parentheses its mean over 200 within-chunk shuffles of the reconstructions. Concept labels are shortened for display where needed.}
\label{fig:concepts_judge_clusters}
\end{figure}

\begin{figure}[!t]
\centering
\includegraphics[width=\linewidth,height=0.82\textheight,keepaspectratio]{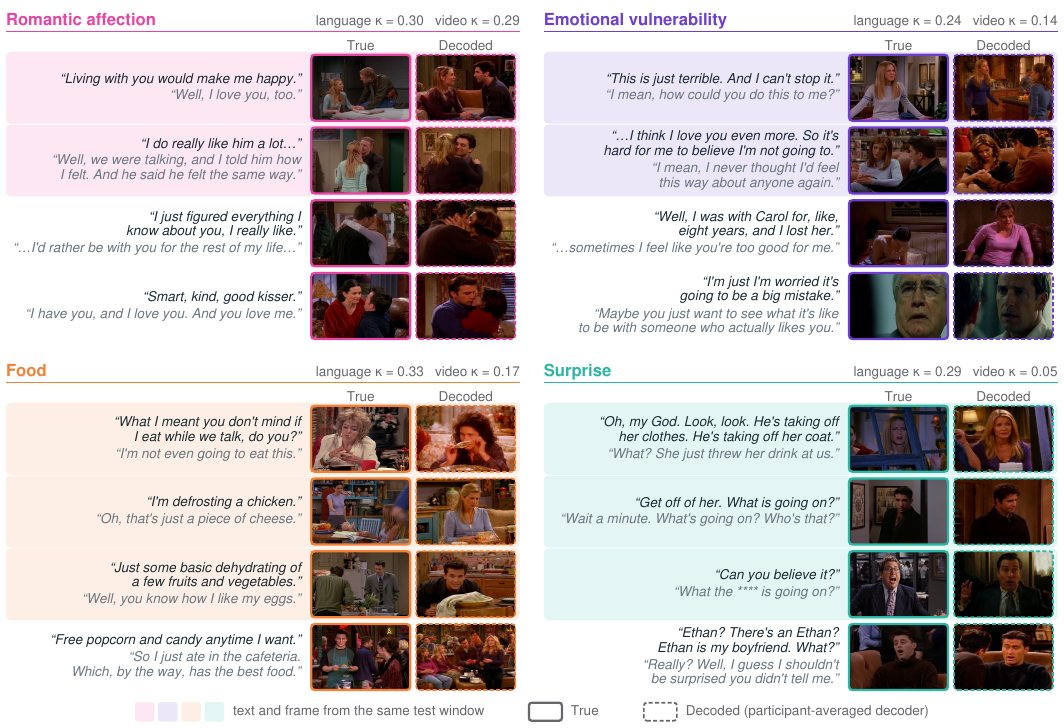}
\caption{\textbf{Same label in language and video.}
The language and video judges (Qwen3-VL-30B-A3B) answered the same yes/no question for each label
(language: ``Does the text express or mention \textit{label}?''; video: ``Does the clip show \textit{label}?'', 8 frames per 2-s clip),
on the true stimuli and on their group decoding (in-distribution test set).
All four labels agree above chance in both modalities ($\kappa$ as in Appendix~\ref{sec:methods_concepts}; permutation test, Benjamini--Hochberg-corrected over 12 labels, $q < 0.01$).
For each label, four test examples labelled in both the true stimulus and its decoding; each row shows the true transcript excerpt above the decoded excerpt (lighter), and a frame of the true clip next to a frame of the decoded clip (solid and dashed border, respectively).
Excerpts and frames were chosen to show the label; the judge labels the whole window or clip.
Shaded rows: text and frame from the same test window.
Decoded videos were generated by LTX-Video from brain-predicted V-JEPA~2.1 and CLIP latents and refined by LTX-2.5, without retrieval.}
\label{fig:samelabel_examples}
\end{figure}

\section{All tested concepts}\label{app:concepts}

Figure~\ref{fig:concepts_judge_clusters} lists every concept tested in distribution, grouped
into clusters of concepts that co-occur in the stimuli. Video concepts describe the people on
screen (their number, clothing and hair), what they do (talking, hugging, eating, walking),
the setting (a living room, a kitchen, a restaurant, a bar, an office, a street at night) and
the shot (close-up, lighting, text overlay). Audio concepts describe speech and its tone,
laughter and applause, singing, music of different styles and isolated sounds such as
footsteps or a closing door. Language concepts describe what the dialogue is about, such as
money, work, food, relationships, requests for action and greetings. Almost all video and
audio concepts are verified (94 of 96 and 77 of 81), against 80 of 113 language concepts. In
the correlation matrices (group decoding), the largest value of a row falls on its own concept
for 58\%, 40\% and 24\% of the video, audio and language concepts, against 3\%, 4\% and 2\%
when the reconstructions are shuffled within each chunk: a reconstruction most often carries
the concept of its stimulus itself, not only concepts that co-occur with it. Off the diagonal,
the matrices reproduce the structure of the stimuli: concepts of a cluster correlate with each
other, and contrasting concepts anticorrelate, such as speech and music for audio.

Figure~\ref{fig:samelabel_examples} asks whether the language and video reconstructions carry
the same abstract labels. Twelve labels, such as romantic affection, friendship, humour or
food, were each asked as one yes/no question about the language and about the video of the
true stimuli and of their group decoding. Nine of the twelve were verified in both modalities
(Benjamini--Hochberg $q < 0.05$ over the twelve labels). The figure shows four of them,
romantic affection, emotional vulnerability, food and surprise (language: $\kappa =
0.24$--$0.33$; video: $\kappa = 0.05$--$0.29$; $q < 0.01$), each in decoded dialogue and in
decoded frames, such as declarations of love and a couple embracing for romantic affection, or
remarks about eating next to a meal for food.

\section{Ablations in distribution}\label{app:ablations}

\begin{figure}[!tbp]
\centering
\includegraphics[width=\linewidth]{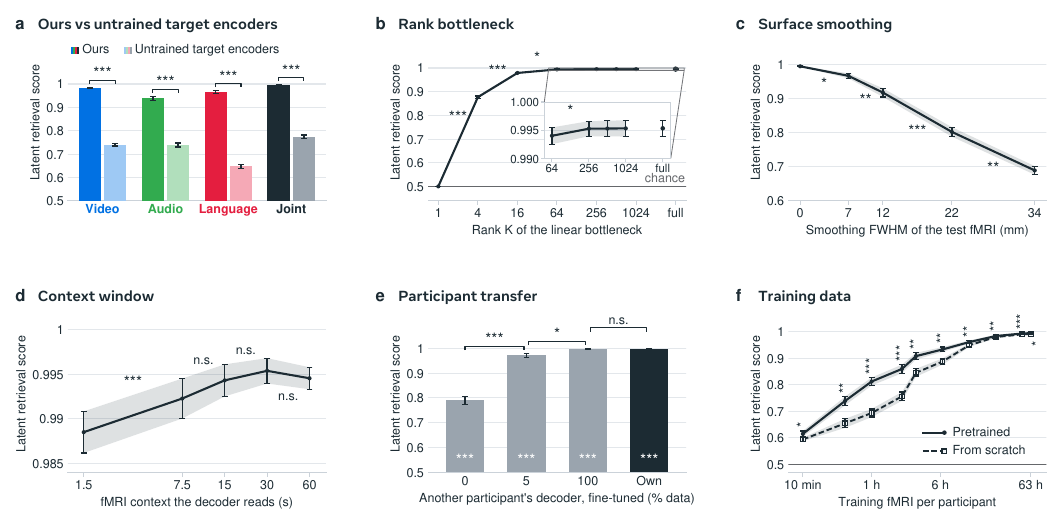}
\caption{\textbf{Properties of the decoded activity patterns, in distribution.} Same
decoders, analyses, layout and statistics as Fig.~\ref{fig:ablations}, scored on in-distribution
test runs of the series and films seen in training instead of a held-out film: \textbf{a--f},
latent retrieval score of each test TR. Mean $\pm$ s.e.m.\ over the
four participants, each decoded alone.}
\label{fig:ablations_supp}
\end{figure}

Figure~\ref{fig:ablations_supp} repeats the analyses of Fig.~\ref{fig:ablations}
(Section~\ref{sec:ablations}) on the in-distribution split (test runs of the series and films seen in training).

\end{document}